\documentclass[11pt,letterpaper]{article}

\usepackage[
    letterpaper,
    top=1in,
    bottom=1in,
    left=1.05in,
    right=1.05in
]{geometry}

\usepackage[T1]{fontenc}
\usepackage{lmodern}
\usepackage{microtype}
\usepackage{xcolor}

\usepackage{amsmath}
\usepackage{amssymb}
\usepackage{amsfonts}
\usepackage{amsthm}
\usepackage{bm}
\usepackage{mathtools}

\usepackage{graphicx}
\usepackage{subcaption}
\usepackage{booktabs}
\usepackage{multirow}

\usepackage[authoryear,round]{natbib}
\usepackage{url}
\usepackage[hidelinks]{hyperref}

\usepackage{nicefrac}

\newcommand{\op}{\mathrm{op}}
\renewcommand{\d}{\mathrm{d}}

\newtheorem{theorem}{Theorem}[section]

\newtheorem{lemma}{Lemma}[section]
\newtheorem{remark}{Remark}[section]
\newtheorem{proposition}{Proposition}[section]
\newtheorem{corollary}{Corollary}[section]
\newtheorem{assumption}{Assumption}[section]

\usepackage{float}
\usepackage[section]{placeins}

\title{
HellingerIEP: Stable Domain Adaptation under Contaminated Covariate Shift
}

\author{
Tengyu Song\thanks{Corresponding author: \href{mailto:tsong8@gmu.edu}{tsong8@gmu.edu}} \qquad
David Kepplinger \qquad
Anand N. Vidyashankar
\\[0.5em]
\normalsize Department of Statistics, George Mason University
}

\date{}

\begin{document}

\maketitle
\begin{abstract}
Importance weighting is a standard approach to domain adaptation under covariate shift, but direct density-ratio estimation can be unstable when the unlabeled target sample is contaminated. Existing robust methods often rely on user-specified trimming or reweighting mechanisms. We study how the divergence geometry of a density-ratio objective affects contamination sensitivity. We introduce HellingerIEP, a nonnegative kernel estimator derived from a variational Hellinger objective. Parameterizing the square root of the density ratio yields a convex optimization problem, and, for a fixed kernel dictionary and regularization level, we establish consistency for the corresponding regularized population solution and asymptotic normality under an interiority condition. Under a common square-root ratio parameterization, the Hellinger, KL, and Pearson target-score contributions contain factors of orders \(w^{-1}\), \(w^{-1/2}\), and \(w^{1/2}\), respectively. Thus, Hellinger attenuates added-point score contributions more strongly in high-ratio regions but has greater score magnitude in low-ratio regions, so no uniform sensitivity ordering follows. This nonuniformity suggests a stability--adaptation trade-off, since a large fitted ratio may represent either contamination or genuine target shift. Experiments on synthetic, benchmark, and natural-drift domain adaptation tasks show that HellingerIEP is competitive in clean settings and more stable under contamination in high-ratio regions.
\end{abstract}

\section{Introduction}

Domain adaptation addresses a central problem in statistical learning: how to transfer knowledge across domains when the prediction task remains the same but the data distribution changes \citep{kamathTransferLearningDomain2019, farahani2020briefreviewdomainadaptation}. For example, a model for predicting heart disease risk may be trained using labeled patient records from one hospital and then applied at another hospital whose patient characteristics differ. In the second hospital, the patient covariates may be available, but the outcome labels needed to retrain the model or evaluate its performance may be unavailable or costly to obtain. This combination of distribution shift and missing target-domain labels makes direct transfer difficult and motivates unsupervised domain adaptation methods.

To formulate this, let the source domain be \(S=(\mathcal X,\mathcal Y,P_S)\) and the target domain be \(T=(\mathcal X,\mathcal Y,P_T)\), where \(P_S\) and \(P_T\) are probability measures on \(\mathcal X\times\mathcal Y\). We assume \(\mathcal X\subseteq \mathbb R^d\), and \(\mathcal Y\) is either \(\mathbb R\) for regression or a finite label set for classification. We assume \(P_S\) and \(P_T\) admit joint densities, denoted by \(p_S(x,y)\) and \(p_T(x,y)\), respectively. Suppose we observe \(n_S\) i.i.d.\ labeled source samples \(\{(X_i^S,Y_i^S)\}_{i=1}^{n_S}\sim P_S\), together with \(n_T\) i.i.d.\ unlabeled target covariates \(\{X_j^T\}_{j=1}^{n_T}\sim P_T^X\), where \(P_T^X\) denotes the marginal distribution of \(X\) under \(P_T\). The goal of domain adaptation is to construct a predictor \(h:\mathcal X\to\mathcal Y\) with small target-domain risk given a loss function \(\ell\):
\begin{align*}
R_T(h)=\mathbb E_{(X,Y)\sim P_T}\bigl[\ell(h(X),Y)\bigr].
\end{align*}
Without additional assumptions, the unsupervised domain adaptation problem seems intractable \citep{kamathTransferLearningDomain2019}.
Because the target labels are unobserved, the target risk cannot be estimated from the available data. A standard assumption is \emph{covariate shift} \citep{shimodaira2000improving, sugiyama2007covariate, covariateshiftreview}, where the conditional distribution of the response given the covariates is assumed to be invariant across domains while the marginal covariate distribution is allowed to change, i.e., \(p_S(y\mid x)=p_T(y\mid x)\). Assuming the source density is strictly positive, \(p_S(x)>0\) for all \(x\in\mathcal{X}\), the target risk can be rewritten as a weighted source risk
\begin{align*}
R_T(h) = \mathbb E_{(X,Y)\sim P_S} \bigl[ r(X)\,\ell(h(X),Y) \bigr], \text{ where } r(x)=\frac{p_T(x)}{p_S(x)}.
\end{align*}
The function \(r(x)\) is the density ratio, or importance weighting function \citep{nguyen2010estimating, kmm, kliep}. It quantifies how much more or less likely a covariate value \(x\) is to appear in the target domain relative to the source domain. Consequently, under the covariate shift model, successful adaptation depends critically on estimating this ratio accurately and reliably. This reweighting approach is commonly referred to as instance-based domain adaptation.

A naive strategy is to estimate the source and target marginal densities separately and then form their ratio. In practice, however, this indirect approach can be highly unstable, especially in moderate dimensions \citep{hardle}. This difficulty has led to a substantial literature on direct density-ratio estimation, which targets \(r(x)\) itself without separately estimating \(p_S\) and \(p_T\). Widely used methods include Kernel Mean Matching (KMM) \citep{kmm}, the Kullback-Leibler Importance Estimation Procedure (KLIEP) \citep{kliep} and Unconstrained Least-Squares Importance Fitting (uLSIF) \citep{ulsif}. KMM aligns source and target covariate distributions through kernel mean matching; KLIEP estimates the ratio by minimizing a Kullback-Leibler (KL) discrepancy; uLSIF uses a least-squares criterion that is closely connected to Pearson divergence. A log-linear variant of KLIEP further removes the normalization constraints in optimization through a log-linear ratio parameterization, improving scalability for large target samples \citep{tsuboi2009direct}. These methods have become standard tools for instance-based adaptation under covariate shift and continue to be used in recent applications across fields such as astronomy, agriculture, and neuroscience \citep{gilda2024unsupervised,yang2025enhancing,olza2025domain}.

In practice, direct density-ratio estimation can be fragile in the presence of outliers, local contamination, or heavy-tailed target covariates \citep{rulsif}. Because the estimated ratios are used as importance weights in downstream learning, this instability can substantially degrade target-domain prediction \citep{yu2026quantitative}. However, the impact of target contamination on instance-based domain adaptation has received comparatively limited attention, motivating more robust criteria for importance-weight estimation from contaminated samples.

So far, robustness in density-ratio estimation has been studied through several approaches. \citet{sugiyama2012densitybregman} developed a robust Bregman density-ratio estimator based on positive power divergences, which downweights observations with small fitted ratios.
Although their framework can readily accommodate the Hellinger divergence, their robustness analysis focuses on the positive-power class and does not examine the contrasting ratio-dependent behavior of the Hellinger target score, whose added-point contribution decays more rapidly in high-ratio regions.
Relative unconstrained least-squares importance fitting (RuLSIF) \citep{rulsif} estimates a relative density ratio, providing a biased but often more stable alternative to uLSIF, although its behavior under contamination remains less well understood. Trimmed-KLIEP \citep{liu2017trimmeddensityratioestimation} explicitly removes samples with large estimated density ratios, but requires a pre-specified trimming proportion: under-trimming leaves the estimator sensitive to contamination, whereas over-trimming can discard informative observations. More recently, \citet{doublerobust} proposed WeightedDRE and \(\gamma\)-DRE, based on the KL divergence and the \(\gamma\)-divergence, respectively. These methods use smooth downweighting to achieve robustness to both source and target contamination, but introduce additional weighting or divergence parameters. Both methods, as well as Trimmed-KLIEP, use a log-linear density-ratio parameterization that enforces strictly positive ratios everywhere.

These limitations motivate a complementary approach to robust adaptation under contaminated covariate shift. Rather than introducing trimming, reweighting, or an additional robustness-specific tuning parameter, we ask whether robustness can emerge from the geometry of the divergence itself. The classical robustness properties of minimum Hellinger distance estimation \citep{beran1977minimum,lindsay1994efficiency} make the Hellinger divergence a natural candidate for this investigation. Existing density-ratio formulations include the Hellinger divergence as a special case of \(\alpha\)-divergences \citep{kitazawa2024alpha} or use its variational form to fit additive tree models for two-sample comparison \citep{awaya2025twosample}, but they focus on optimization stability and two-sample comparison and do not examine sensitivity to target contamination or its implications for downstream covariate-shift adaptation.

Our contributions are threefold. First, we develop the Hellinger Importance Estimation Procedure (HellingerIEP), a nonnegative kernel estimator based on a variational Hellinger criterion. Second, since restricting this criterion to a kernel class changes its projection geometry (Remark~\ref{rem:restriction}), classical minimum-Hellinger robustness does not transfer automatically. We therefore analyze the estimator directly, establishing consistency and asymptotic normality for a fixed dictionary and regularization level. We further show that its target score is attenuated more strongly than the KL and Pearson scores in high-ratio regions but is more sensitive in low-ratio regions, a pattern that carries over to the fitted weights. Third, experiments on synthetic, benchmark, and natural-drift data show competitive clean performance, greater stability under central contamination, and limitations under low-ratio and heavy-tailed contamination.

\section{Hellinger Importance Estimation Procedure}
\label{sec:hellingeriep}

We now introduce HellingerIEP. Its population criterion follows from general variational frameworks for \(f\)- and \(\alpha\)-divergence density-ratio estimation \citep{nguyen2010estimating,sugiyama2012density,kitazawa2024alpha}. We present a nonnegative kernel formulation of this criterion and analyze its statistical properties in Section~\ref{sec:theoretical}.

Let \(r(x)=p_T(x)/p_S(x)\) denote the true target-to-source density ratio, where \(p_S\) and \(p_T\) are the source and target marginal densities of \(X\), respectively. Our estimator is defined through a population criterion whose minimizer is exactly \(r\). Consider the objective
\begin{align}
\label{eq:hellinger_population_objective} J(w) = \mathbb{E}_{P_S}\left[\sqrt{w(X)}\right] + \mathbb{E}_{P_T}\left[w(X)^{-1/2}\right], \qquad w:\mathcal X\to[0,\infty),
\end{align}
where \(J\) is an extended-real-valued functional, with \(w^{-1/2}\) defined to be \(+\infty\) on \(\{x:w(x)=0\}\). The next result shows that the minimizer of this criterion identifies the true density ratio.

\begin{proposition}
\label{prop:hellinger_population}
Assume \(P_T^X \ll P_S^X\), and let \(r(x)=p_T(x)/p_S(x)\). Then \(J(w)\) is uniquely minimized, \(P_S^X\)-almost surely, at \(w^*(x)=r(x)\).
\end{proposition}
\noindent The proof is provided in Appendix~\ref{app:proof-hellinger_population}. Proposition~\ref{prop:hellinger_population} shows that the criterion in \eqref{eq:hellinger_population_objective} is Fisher consistent for density-ratio estimation. 
We therefore define HellingerIEP by minimizing an empirical version of \(J\). 

\begin{remark}[Effect of restriction]
\label{rem:restriction}
The proof also gives the exact excess-criterion identity
\[
J(w)-J(r)
=
\mathbb E_{P_S^X}\!\left[
\bigl(\sqrt{w(X)}-\sqrt{r(X)}\bigr)^2 w(X)^{-1/2}
\right].
\]
Consequently, over a restricted ratio class \(\mathcal W\), the dual Hellinger criterion minimizes
\[
\mathbb E_{P_S^X}\left[
\bigl(\sqrt{w(X)}-\sqrt{r(X)}\bigr)^2 w(X)^{-1/2}
\right],
\quad w\in\mathcal W,
\]
rather than the primal Hellinger projection \(\mathbb E_{P_S^X}\left[
\bigl(\sqrt{w(X)}-\sqrt{r(X)}\bigr)^2
\right]\). Thus, variational dualization preserves the unrestricted minimizer \(w=r\), but restriction to a model class changes the projection geometry.
\end{remark}

For computation, we parameterize the square root of the density ratio, \(g(x)=\sqrt{w(x)}\), so that \(w(x)=g(x)^2\). This parameterization yields a convex optimization problem in the kernel coefficients.  We also consider a direct parameterization of \(w\) in Appendix~\ref{app:additional_estimators}. The resulting estimator exhibits similar empirical performance; see Appendix~\ref{app:more_downstream}.

Under the square-root parameterization, \eqref{eq:hellinger_population_objective} becomes
\begin{align*}
J(g) = \mathbb{E}_{P_S}\left[g(X)\right] + \mathbb{E}_{P_T}\left[g(X)^{-1}\right], \qquad g(x)\ge0, 
\end{align*}
where \(1/g(x)\) is defined to be \(+\infty\) on \(\{x:g(x)=0\}\). The population minimizer is \(g^*(x)=\sqrt{r(x)}\). Given source observations \(\{X_i^S\}_{i=1}^{n_S}\) and target observations \(\{X_j^T\}_{j=1}^{n_T}\), we estimate \(g\) within a finite-dimensional kernel class
\begin{align*}
\mathcal G_M = \left\{ g(\cdot)=\sum_{m=1}^M \beta_m K(\cdot,c_m):\ \beta_m\ge 0 \right\}, 
\end{align*}
where \(K\) is a nonnegative kernel and \(\{c_m\}_{m=1}^M\) are kernel centers selected from the target sample. Kernel expansions are widely used in direct density-ratio estimation, including KLIEP and uLSIF. We use this representation because it provides a flexible and computationally convenient approximation class while preserving nonnegativity through the coefficient constraints.

Within $\mathcal G_M$, we define the regularized estimator $\widehat\beta = \operatorname{argmin}_{\beta \in [0, \infty)^M} \widehat J_{n,\lambda}(\beta)$ with $\widehat J_{n,\lambda}$ given by
\begin{align}
\widehat J_{n,\lambda} (\beta)
=
\frac{1}{n_S}\sum_{i=1}^{n_S}
\sum_{m=1}^M \beta_m K(X_i^S,c_m)
+
\frac{1}{n_T}\sum_{j=1}^{n_T}
\left(
\sum_{m=1}^M \beta_m K(X_j^T,c_m)
\right)^{-1}
+
\frac{\lambda}{2}\|\beta\|_2^2,
\label{eq:hellinger_empirical_beta}
\end{align}
where $\lambda\ge0$ controls the amount of $\ell_2$ regularization.
After obtaining \(\widehat\beta\), we define \(\widehat g(x)=\sum_{m=1}^M \widehat\beta_m K(x,c_m)\) and \(\widehat w(x)=\widehat g(x)^2\). Because both the kernel and the coefficients are nonnegative, \(\widehat g(x)\ge 0\) for all \(x\).
In practice, the kernel hyperparameters and regularization parameter \(\lambda\) are selected jointly by cross-validation using the unpenalized empirical objective.

\subsection{Connection to Hellinger Divergence}
We now provide intuition for the population objective in \eqref{eq:hellinger_population_objective} by showing its connection to the Hellinger divergence in the following corollary. The proof is provided in Appendix~\ref{app:proof-hellinger_variational}.

\begin{corollary}
\label{cor:hellinger_variational}
Let \(\varphi(u)=(\sqrt{u}-1)^2\) and \(D_{\varphi}(P_T^X\|P_S^X)\) denote the Hellinger divergence. Then
\[
D_{\varphi}(P_T^X\|P_S^X)
=\mathbb{E}_{P_S}\!\left[\bigl(\sqrt{r(X)}-1\bigr)^2\right]
=2-\inf_{w>0}J(w),
\]
where the second equality follows from the variational representation of \(f\)-divergences \citep{nguyen2010estimating} under the change of variable \(f(x)=1-w(x)^{-1/2}\). Consequently, minimizing \eqref{eq:hellinger_population_objective} is equivalent to maximizing the Hellinger variational objective.
\end{corollary}

The Hellinger divergence is a member of the broader power-divergence family \citep{cressie1984multinomial}. Appendix~\ref{app:divergence_choice} compares HellingerIEP with alternative members of this family and investigates the trade-off between clean-sample efficiency and stability. We also consider additional robust formulations, including the negative-exponential-divergence estimator NEDIEP, in Appendix~\ref{app:additional_estimators}, with further empirical comparisons reported in Appendix~\ref{app:more_downstream}.

\section{Theoretical Results}
\label{sec:theoretical}

We establish statistical guarantees for HellingerIEP and characterize its local sensitivity to contamination in the target covariate distribution.
We continue to use the square-root parameterization described in the previous section.

For the following analysis of consistency and asymptotic normality, we treat the kernel dictionary \(c_1,\ldots,c_M\) and the regularization level \(\lambda>0\) as fixed.
For notational convenience, let
\[
\phi(x)=\bigl(K(x,c_1),\ldots,K(x,c_M)\bigr)^\top,\qquad g_\beta(x)=\beta^\top\phi(x),
\]
and define the parameter space \(\mathcal C=\left\{\beta\in[0,\infty)^M:\|\beta\|_1>0\right\}\). Using this notation, the empirical objective in \eqref{eq:hellinger_empirical_beta} can be written as
\[
\widehat J_{n,\lambda}(\beta)=\frac{1}{n_S}\sum_{i=1}^{n_S}g_\beta(X_i^S)+\frac{1}{n_T}\sum_{j=1}^{n_T}\frac{1}{g_\beta(X_j^T)}+\frac{\lambda}{2}\|\beta\|_2^2,
\]
and we define \(\widehat\beta_n=\arg\min_{\beta\in\mathcal C}\widehat J_{n,\lambda}(\beta)\), \(\widehat g_n=g_{\widehat\beta_n}\), and \(\widehat w_n=(\widehat g_n)^2\). The corresponding population objective is
\begin{equation}
J_\lambda(\beta)=\mathbb E_{P_S^X}\left[g_\beta(X)\right]+\mathbb E_{P_T^X}\left[\frac{1}{g_\beta(X)}\right]+\frac{\lambda}{2}\|\beta\|_2^2. \label{eq:population_objective}
\end{equation}
Similarly, define \(\beta_\lambda^\star=\arg\min_{\beta\in\mathcal C}J_\lambda(\beta)\), \(g_\lambda^\star=g_{\beta_\lambda^\star}\), and \(w_\lambda^\star=(g_\lambda^\star)^2\).
\begin{assumption}
\label{ass:kernel}
The space \(\mathcal X\) is compact, and \(K:\mathcal X\times\mathcal X\to\mathbb R\) is continuous. There exist constants \(0<\kappa_0 < \kappa_1<\infty\) such that \(\kappa_0\le K(x,c_m)\le\kappa_1\) for every \(x\in\mathcal X\) and \(m=1,\ldots,M\). The centers \(c_1,\ldots,c_M\) are fixed.
\end{assumption}

\begin{assumption}
\label{ass:sampling}
The source and target samples are independent, with \(X_i^S\overset{\mathrm{i.i.d.}}{\sim}P_S^X\) and \(X_j^T\overset{\mathrm{i.i.d.}}{\sim}P_T^X\). Let \(n=n_S+n_T\) and assume \(n_S/n\to\rho\in(0,1)\) as \(n\to\infty\).
\end{assumption}

\begin{assumption}
\label{ass:fixed_model}
\(M, \lambda>0\) are fixed and independent of \(n\).
\end{assumption}

\begin{theorem}[Consistency and asymptotic normality]
\label{thm:asymptotics}
Suppose Assumptions~\ref{ass:kernel}--\ref{ass:fixed_model} hold.
Then, as \(n\to\infty\), the following hold:
\begin{align}
\widehat\beta_n &\xrightarrow{p} \beta_\lambda^\star, \label{eqn:thm-asympt-beta-consistency}\\
\sup_{x\in\mathcal X} \left| \widehat g_n(x)-g_\lambda^\star(x) \right| &\xrightarrow{p} 0, \label{eqn:thm-asympt-g-consistency}\\
\sup_{x\in\mathcal X} \left| \widehat w_n(x)-w_\lambda^\star(x) \right| &\xrightarrow{p} 0, \label{eqn:thm-asympt-w-consistency}\\
\left\| \widehat\beta_n-\beta_\lambda^\star \right\|_2 &= O_p\left( \sqrt{1/n} \right)  \label{eqn:thm-asympt-beta-rate}.
\end{align}

If we further assume \(\beta_{\lambda,m}^\star>0\) for all \(m \in \{1, 2, \ldots, M\}\), then
\[
\sqrt n\, \bigl( \widehat\beta_n-\beta_\lambda^\star \bigr) \xrightarrow{d} \mathcal N\left( 0,\, A_\lambda^{-1} \Sigma_\lambda A_\lambda^{-1} \right),  
\]
where
\[
A_\lambda = \nabla^2J_\lambda(\beta_\lambda^\star), \quad \Sigma_\lambda = \frac{1}{\rho} \operatorname{Var}_{P_S^X}\left[\phi(X)\right] + \frac{1}{1-\rho} \operatorname{Var}_{P_T^X}\left[ \frac{\phi(X)} {(g_\lambda^\star(X))^2} \right].
\]
\end{theorem}

Theorem~\ref{thm:asymptotics} establishes uniform convergence of the
estimated importance weights to the regularized population solution
\(w_\lambda^\star\), for a fixed kernel dictionary and \(\lambda>0\).
Under the additional interiority condition, the coefficient estimator
also has a limiting Gaussian distribution. The proof is provided in
Appendix~\ref{app:proof-asymptotics}. Note the population solution
\(w_\lambda^\star\) need not equal the density ratio \(r\); we return to
this gap at the end of the section.

In practice, the bandwidth and \(\lambda\) are not fixed but selected by cross-validation. Corollary~\ref{cor:finite_grid_tuning} in Appendix~\ref{app:proof-finite-grid} shows that the \(O_p(n^{-1/2})\) convergence rate continues to hold in this case, provided that they are selected from a fixed finite grid and the kernel centers are constructed from an independent sample. This covers cross-validation followed by refitting. In our implementation, we select the centers from the fitting observations, which the corollary does not cover. We examine this choice empirically in Appendix~\ref{app:dictionary_ablation}, where the performance of HellingerIEP changes little across target-selected, source-selected, and pooled dictionaries.

We next study the local sensitivity of HellingerIEP to contamination of the target covariate distribution.
For \(\lambda\ge0\), define the population Hellinger criterion
\[
Q_{H,\lambda}(\beta;P_S,P_T)
=
\mathbb E_{P_S}\!\left[g_\beta(X)\right]
+
\mathbb E_{P_T}\!\left[g_\beta(X)^{-1}\right]
+
\frac{\lambda}{2}\|\beta\|_2^2,
\qquad
\beta\in\mathcal C,
\]
and let \(\beta_{H,\lambda}^\star\) denote its population minimizer.
Following the infinitesimal-contamination framework of
\citet{hampel1974influence}, consider
\begin{equation}
P_{T,\varepsilon,z}^X
=
(1-\varepsilon)P_T^X+\varepsilon\Delta_z,
\qquad
0\le\varepsilon\ll1,
\label{eq:target_contamination}
\end{equation}
where \(\Delta_z\) denotes the point mass at \(z\), and let \(\beta_{H,\lambda,\varepsilon}^\star\) denote the
corresponding population minimizer.
\begin{proposition}[Local target-contamination sensitivity]
\label{prop:estimator_sensitivity}
Suppose that \(Q_{H,\lambda}\) is twice continuously differentiable
in \(\beta\) in a neighborhood of
\(\beta_{H,\lambda}^\star\), and that differentiation may be
interchanged with expectation. Assume that
\(\beta_{H,\lambda}^\star\in(0,\infty)^M\).
Define
\[
A_{H,\lambda}
=
\nabla_\beta^2
Q_{H,\lambda}
(\beta_{H,\lambda}^\star;P_S,P_T)
=
2\mathbb E_{P_T}
\left[
\frac{\phi(X)\phi(X)^\top}
{g_{\beta_{H,\lambda}^\star}(X)^3}
\right]
+
\lambda I_M.
\]
When \(\lambda=0\), assume additionally that \(A_{H,0}\) is
nonsingular. Fix a contamination point \(z\) such that
\(g_{\beta_{H,\lambda}^\star}(z)>0\). Then, for all sufficiently small \(\varepsilon\ge0\), the
contaminated criterion has a unique interior minimizer
\(\beta_{H,\lambda,\varepsilon}^\star\), and the map \(\varepsilon
\longmapsto
\beta_{H,\lambda,\varepsilon}^\star\)
is differentiable at \(\varepsilon=0\), with
\[
\left.
\frac{\d}{\d\varepsilon}
\beta_{H,\lambda,\varepsilon}^\star
\right|_{\varepsilon=0}
=
-
A_{H,\lambda}^{-1}
\left\{
\psi_H(z;\beta_{H,\lambda}^\star)
-
\mathbb E_{P_T}
\left[
\psi_H(X;\beta_{H,\lambda}^\star)
\right]
\right\},
\]
where \(\psi_H(x;\beta) = -{\phi(x)}/{g_\beta(x)^2}=
-{\phi(x)}/{w_\beta(x)}\). Moreover, for every evaluation point \(x\in\mathcal X\),
\[
\left.
\frac{\d}{\d\varepsilon}
w_{\beta_{H,\lambda,\varepsilon}^\star}(x)
\right|_{\varepsilon=0}
=
2g_{\beta_{H,\lambda}^\star}(x)
\phi(x)^\top
\left.
\frac{\d}{\d\varepsilon}
\beta_{H,\lambda,\varepsilon}^\star
\right|_{\varepsilon=0}.
\]

For comparison with KLIEP and uLSIF, consider all three methods
under the common square-root parameterization
\(w_\beta=g_\beta^2\). Their target-score contributions are
\begin{align*}
\psi_H(x;\beta)
=
-\frac{\phi(x)}{w_\beta(x)},
&&
\psi_K(x;\beta)
=
-\frac{2\phi(x)}{\sqrt{w_\beta(x)}},
&&
\psi_U(x;\beta)
=
-2\sqrt{w_\beta(x)}\,\phi(x).
\end{align*}
\end{proposition}

The proof is given in Appendix~\ref{app:proof-sensitivity}.
Under the same parameterization, the target score scales as \(w^{-1}\) for HellingerIEP, \(w^{-1/2}\) for KLIEP, and \(w^{1/2}\) for uLSIF. With fixed method-specific curvature, the added-point Hellinger score contribution is attenuated more strongly in high-ratio regions than the corresponding KL contribution, whereas the least-squares (Pearson) score increases with the fitted ratio. This is a score-level comparison, not a global ordering of influence functions, since the resulting parameter perturbations also depend on the centering term, the constraints, and method-specific curvature.

As \(w_\beta(x)\downarrow 0\), the ordering reverses. The Hellinger score is most singular, scaling as \(w^{-1}\), compared with \(w^{-1/2}\) for KLIEP, while the uLSIF score vanishes as \(w^{1/2}\). The Hellinger criterion therefore imposes the strongest local barrier against collapsing a target point toward zero fitted weight. Hence, the score-level comparison is not uniform: HellingerIEP
provides stronger high-ratio attenuation but greater low-ratio
sensitivity. This nonuniformity suggests a potential
stability--adaptation trade-off, since a large fitted ratio may
represent either contamination or genuine target-domain shift. Appendix~\ref{app:genuine_subpopulation} examines the adaptation side of this trade-off in an uncontaminated setting where a genuine target subpopulation has a large density ratio: HellingerIEP improves on the source-only predictor in every configuration, although KLIEP adapts more fully in higher dimensions.

To examine how score-level behavior translates into fitted-ratio sensitivity, Appendix~\ref{app:fitted_ratio_sensitivity} compares derivatives of normalized fitted ratios and exact one-point refits. Accounting for method-specific curvature and constraints, HellingerIEP is least sensitive near the target center, where the clean ratio is relatively large, but more sensitive in low-ratio regions. uLSIF shows the opposite pattern, KLIEP's sensitivity varies comparatively little with the contamination location, and NEDIEP lies between HellingerIEP and uLSIF.

\begin{remark}
When \(P_S^X\) is nonatomic, the contaminated target law~\eqref{eq:target_contamination}
is generally not absolutely continuous with respect to \(P_S^X\).
The proposition therefore describes the local sensitivity of the
fitted projection functional to an added target observation; it
does not assert that the contaminated target law has an ordinary
density ratio with respect to \(P_S^X\).
\end{remark}

\paragraph{Implications for target risk.}
The preceding results connect to the clean target risk through a three-term decomposition. For a fixed predictor \(h\), the gap between the \(\widehat w_n\)-weighted source risk and \(R_T(h)\) is at most \(\|\ell_h\|_{L_2(P_S)}\) times the sum of three \(L_2(P_S^X)\) errors (inequality~\eqref{eq:target_risk_decomposition} in Appendix~\ref{app:approximation_regularization}): (i) an estimation error from the finite sample, (ii) a contamination error from the contaminated target sample, and (iii) an approximation error from the restricted, regularized kernel model. The estimation error is \(O_p(n^{-1/2})\) under the assumptions of Theorem~\ref{thm:asymptotics}. The contamination error is described by Proposition~\ref{prop:estimator_sensitivity} for small point contamination and examined in Appendix~\ref{app:fitted_ratio_sensitivity} for normalized fitted weights. For the approximation error, the excess Hellinger criterion of \(w_\lambda^\star\) is bounded by a best-in-class approximation term plus a regularization term. Appendix~\ref{app:approximation_regularization} also extends the decomposition to a predictor fitted by weighted empirical risk minimization. We do not give explicit rates in the number of kernel centers \(M\) and the regularization level \(\lambda\), which would require further assumptions on the kernel and predictor classes.

\section{Experiments}
\label{sec:experiments}

In the following experiments, we compare HellingerIEP with KLIEP, uLSIF, and RuLSIF to evaluate density-ratio estimation and downstream prediction under target contamination.
Throughout, tunable hyperparameters are selected by cross-validation.
Additional comparisons with robust alternatives, including Trimmed-KLIEP, WeightedDRE, and \(\gamma\)-DRE, are provided in Appendix~\ref{app:additional_robust_dre}, where HellingerIEP achieves comparable or superior performance without requiring an additional robustness-specific tuning parameter.

\paragraph{Density-Ratio Estimation.}
We first study density-ratio estimation performance in the \(d\)-dimensional Gaussian distribution shift used by \citet{kliep} and \citet{ulsif}.
The source distribution is \(p_{S}(x)=\mathcal N(0,I_d)\), and the clean target distribution is \(p_{T}(x)=\mathcal N((1,0,\ldots,0)^\top,I_d)\).
The goal is to estimate the importance ratio at the source sample points.

\begin{figure}[t]
    \centering

    \begin{subfigure}{0.4\textwidth}
      \centering
      \includegraphics[width=1\linewidth]{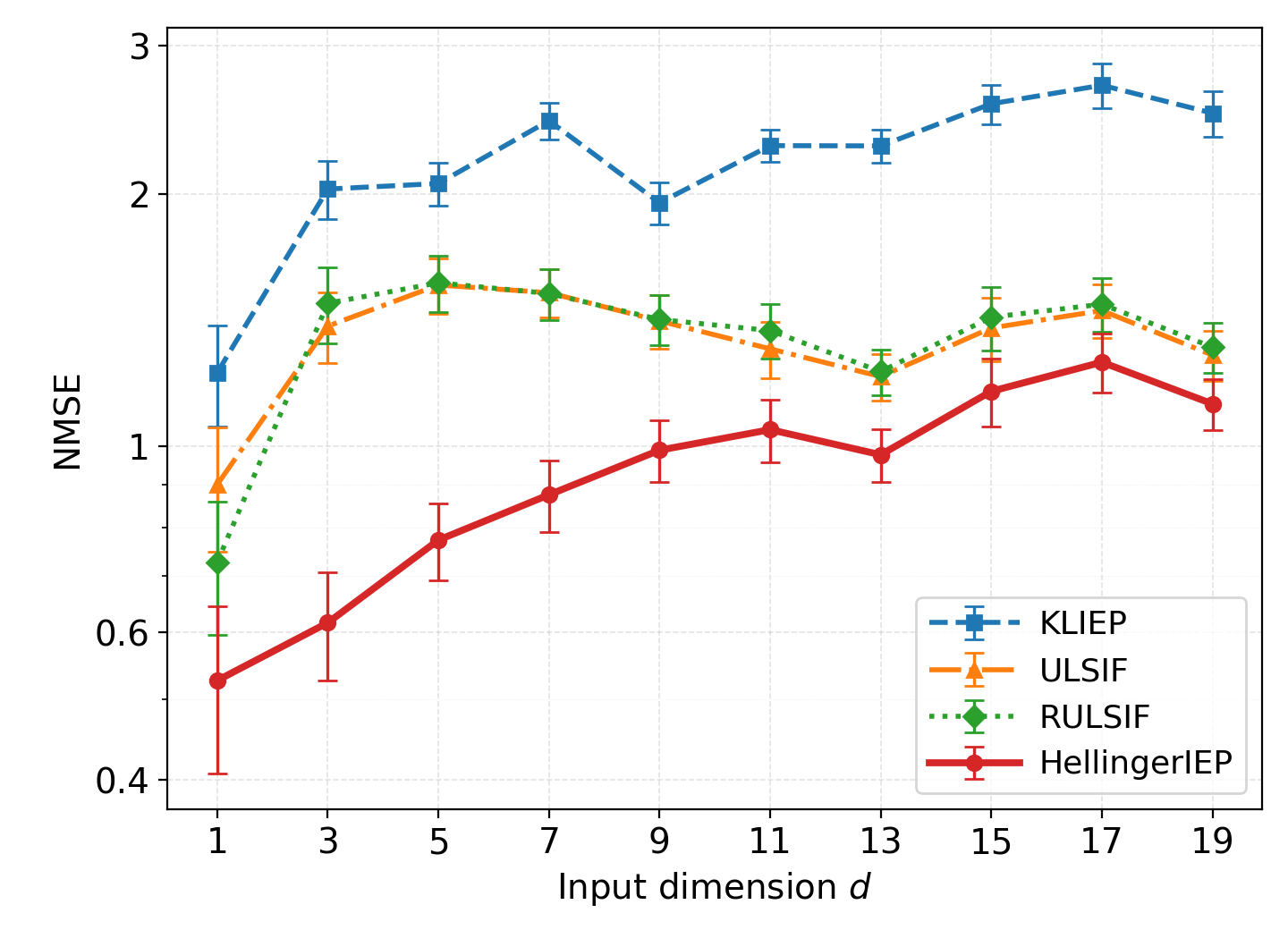}
      \caption{Varying \(d\) with no contamination.}
    \end{subfigure}
    \begin{subfigure}{0.4\textwidth}
      \centering
      \includegraphics[width=1\linewidth]{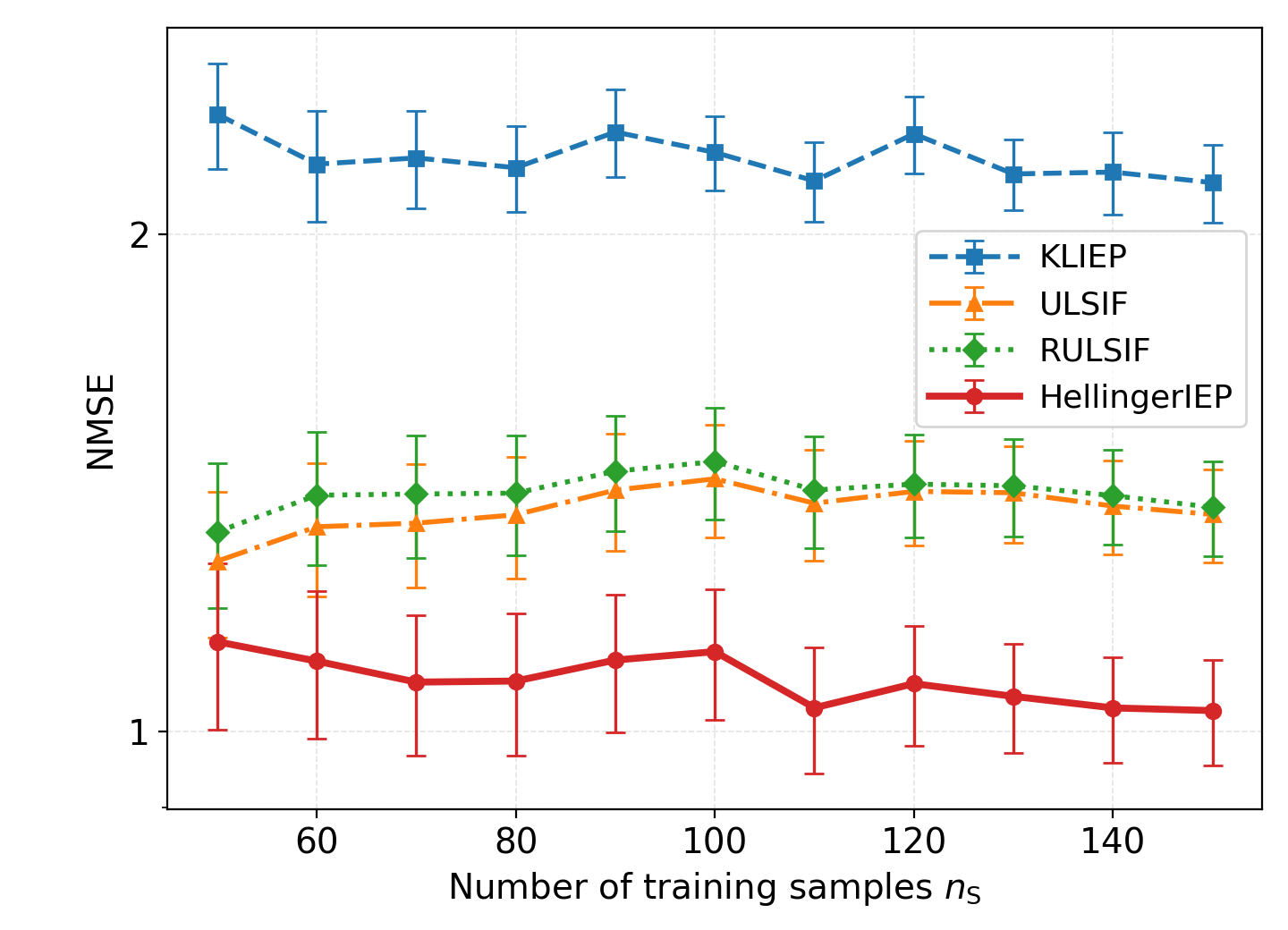}
      \caption{Varying \(n_{S}\) with no contamination.}
    \end{subfigure}

    \begin{subfigure}{0.4\textwidth}
      \centering
      \includegraphics[width=1\linewidth]{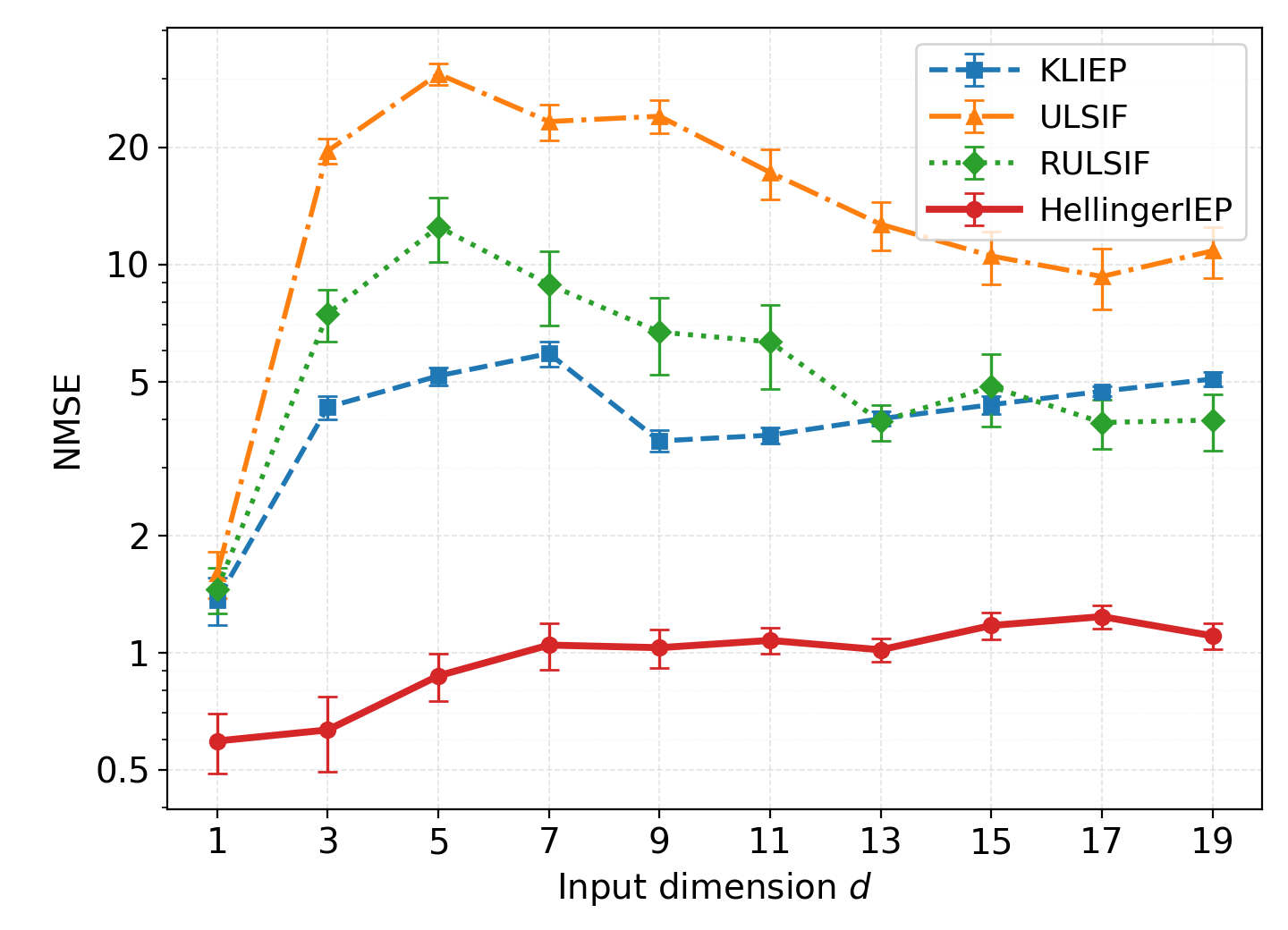}
      \caption{Varying \(d\) with \(30\%\) contamination.}
    \end{subfigure}
    \begin{subfigure}{0.4\textwidth}
      \centering
      \includegraphics[width=1\linewidth]{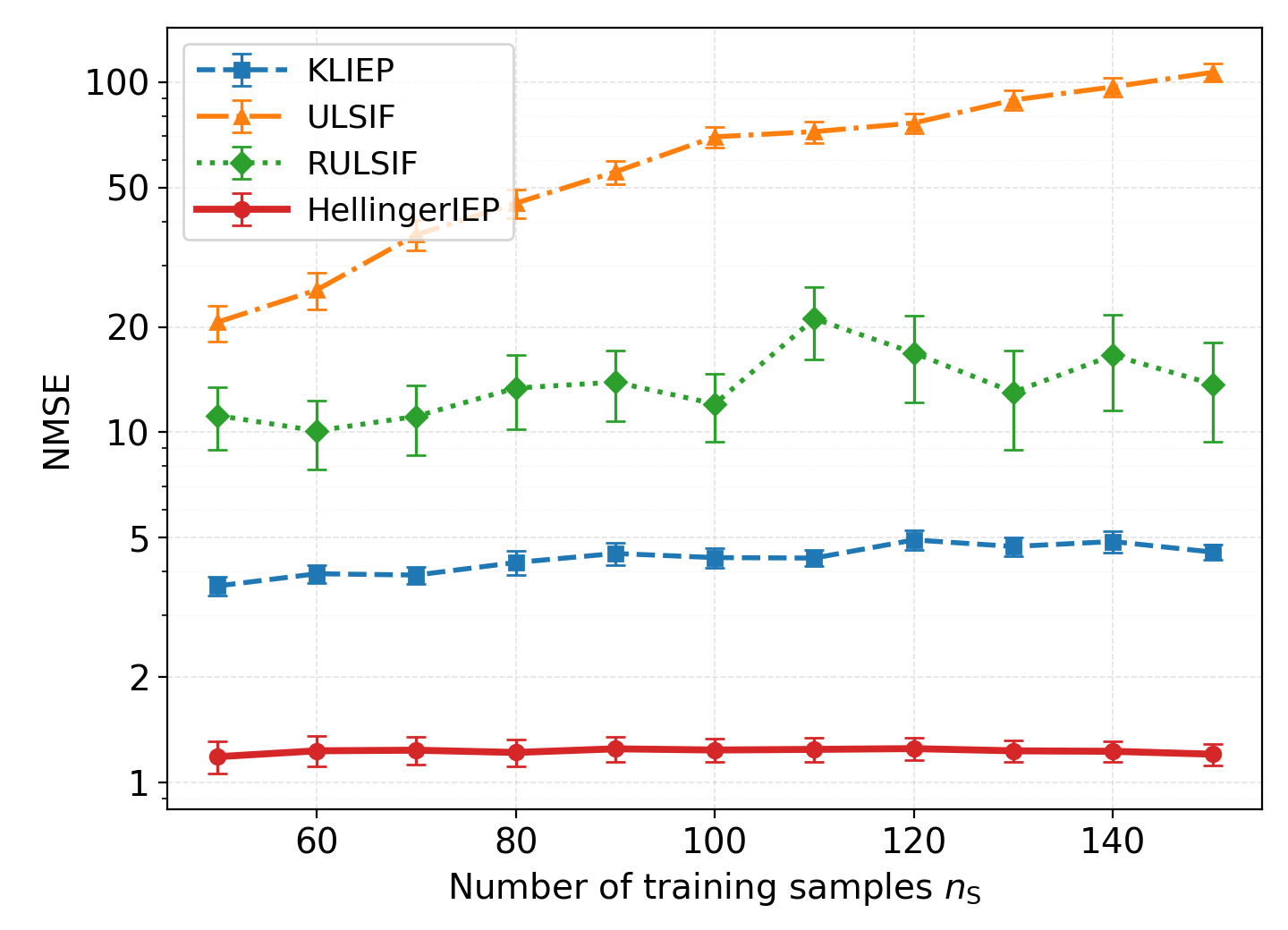}
      \caption{Varying \(n_{S}\) with \(30\%\) contamination.}
    \end{subfigure}
\caption{Density-ratio estimation NMSE for KLIEP, uLSIF, RuLSIF, and HellingerIEP when varying dimension \(d\) (left panels) or source sample size \(n_{S}\) (right panels), with no contamination (\(\alpha=0\); top row) and \(30\%\) target contamination (\(\alpha=0.3\); bottom row). Points and error bars denote means and standard errors over 50 replicates (lower is better).}
\label{fig:nmse_vs}
\end{figure}

In addition to reporting performance on clean data, we assess robustness by contaminating the target sample used for fitting. Specifically, with the contamination level fixed at \(\alpha=0.3\), an \(\alpha\)-fraction of target observations is replaced by the point \((1,0,\ldots,0)^\top\), i.e., the mean of the clean target distribution.
This yields a simple robustness check based on a localized spike perturbation.

In this setting with known source and target distributions, we can evaluate the clean oracle density ratio exactly at the source sample points.
Following the original KLIEP and uLSIF studies \citep{kliep,ulsif, kanamoriStatisticalAnalysisKernelbased2012}, we assess density-ratio estimation accuracy using the normalized mean squared error (NMSE),
\begin{align*}
\mathrm{NMSE} = \frac{1}{n_{S}} \sum_{i=1}^{n_{S}} \left( \frac{\hat w_i}{\frac{1}{n_{S}} \sum_{j=1}^{n_{S}}\hat w_j} - \frac{w_i}{\frac{1}{n_{S}}\sum_{j=1}^{n_{S}}w_j} \right)^2,
\end{align*}
where \(w_i\) denotes the oracle density ratio between the clean target distribution and the source distribution, and \(\hat w_i\) denotes the estimated density ratio obtained from the possibly contaminated target sample. Normalizing both vectors removes overall scale differences and focuses the comparison on recovery of the relative weighting structure for the clean target population.

We consider two experimental regimes. In the first, we fix the source sample size \(n_{S}=100\) and vary the dimension over \(d\in\{1,3,5,\ldots,19\}\), while holding the target sample size at \(n_{T}=1000\). In the second, we fix \(d=10\) and vary the source sample size over \(n_{S}\in\{50,60,\ldots,150\}\), again with \(n_{T}=1000\). Each configuration is repeated over 50 Monte Carlo replicates. Throughout our experiments, the RuLSIF relative-density-ratio parameter is fixed at the commonly used value \(0.1\).

The results in Figure~\ref{fig:nmse_vs} show that in the uncontaminated setting, HellingerIEP is competitive and typically attains the smallest NMSE across both experimental regimes.
Under \(30\%\) target contamination, its advantage becomes more pronounced, whereas the competing estimators deteriorate more substantially.
The pattern is consistent as the dimension or the source sample size increases.

\paragraph{Downstream Predictive Performance.}
We next check if robustness in density-ratio estimation translates into improved downstream prediction under contamination.
We consider both binary classification and regression tasks in dimensions \(d\in\{1,5,10\}\) and across varying levels of target contamination. To separate the effect of dimensionality from the difficulty of the prediction problem, only the first covariate contains predictive information and exhibits covariate shift. All remaining coordinates are non-informative and identically distributed in the source and target domains.
We report the classification results in the main text, with regression results in Appendix~\ref{app:downstream_reg} and additional experiments under model misspecification in Appendix~\ref{app:model_misspecification}.

For classification tasks, the class label is first sampled in both domains as \(Y\sim\operatorname{Bernoulli}(0.5)\).
Conditional on \(Y\), the first coordinate is generated according to
\begin{align*}
X_1^S \mid Y \sim \begin{cases} \mathcal{N}(2,4), & Y=1,\\ \mathcal{N}(-2,4), & Y=0, \end{cases} \qquad X_1^T \mid Y \sim \begin{cases} \mathcal{N}(1,2), & Y=1,\\ \mathcal{N}(-1,2), & Y=0 \end{cases}.
\end{align*}
For \(j=2,\ldots,d\) if \(d\geq 2\), the remaining coordinates are generated independently as
$
X_j^S,X_j^T \stackrel{\mathrm{i.i.d.}}{\sim}\mathcal{N}(0,1),
$
independently of \(Y\).
Under this construction, the target distribution of the first coordinate is more concentrated around the origin than the source distribution, while the other coordinates contain neither class information nor source-target shift.
Moreover, the conditional distribution \(P(Y\mid X)\) is identical across the two domains, and the difference between them arises solely through \(P(X)\).

To assess robustness, we contaminate the unlabeled target sample used for adaptation.
For each contamination level \(\alpha\in\{0,0.1,\dotsc,0.5\}\), an \(\alpha\)-fraction of the target training covariates is replaced by draws from the Gaussian spike \(\mathcal{N}(0,0.001^2 I_d)\). The downstream test set, however, remains uncontaminated, so the experiment measures how contamination in the unlabeled target sample affects adaptation to the true target population.

\begin{figure}[t]
    \centering
    \begin{subfigure}{0.32\textwidth}
      \centering
      \includegraphics[width=1\linewidth]{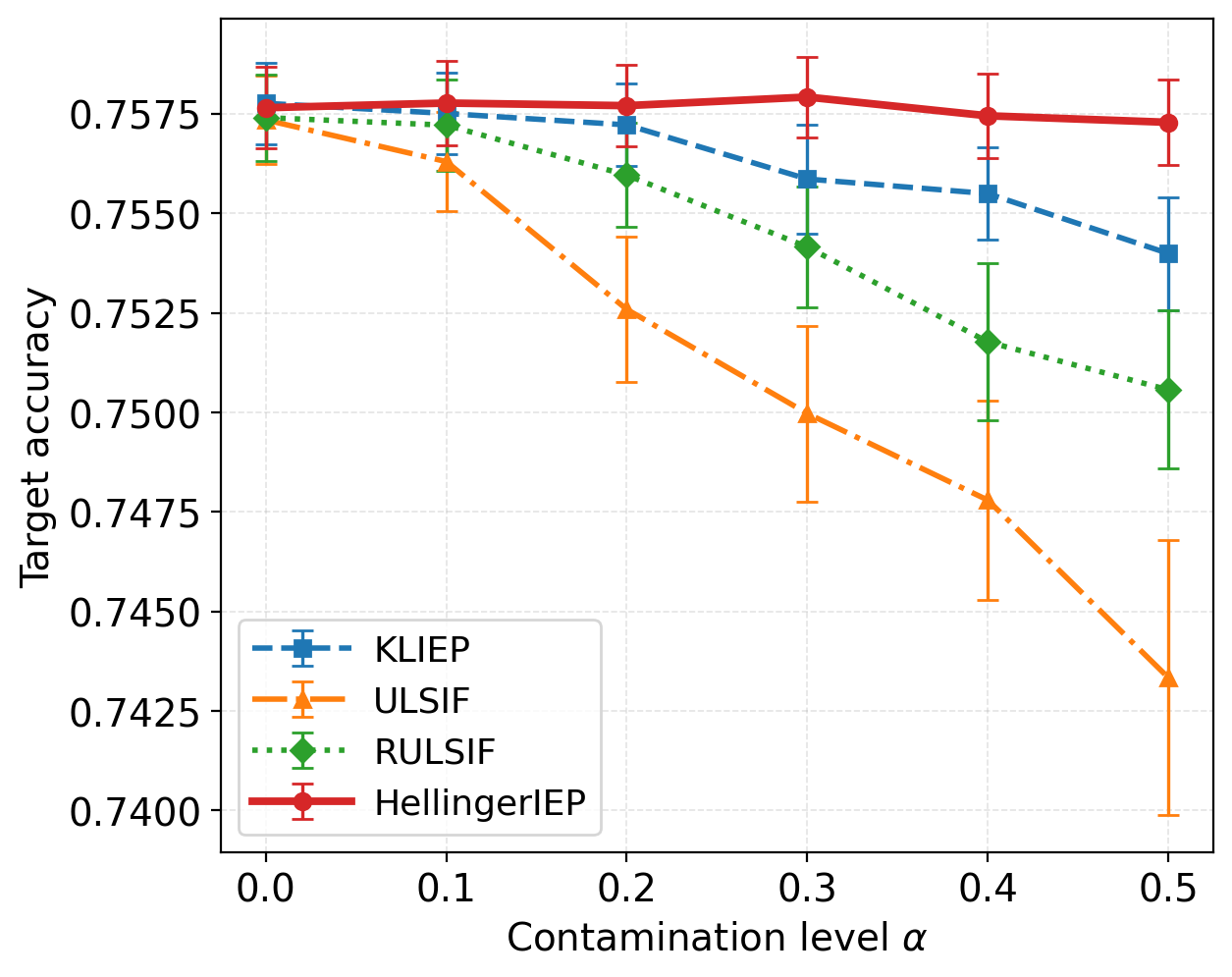}
      \caption{\(d=1\)}
    \end{subfigure}
    \begin{subfigure}{0.32\textwidth}
      \centering
      \includegraphics[width=1\linewidth]{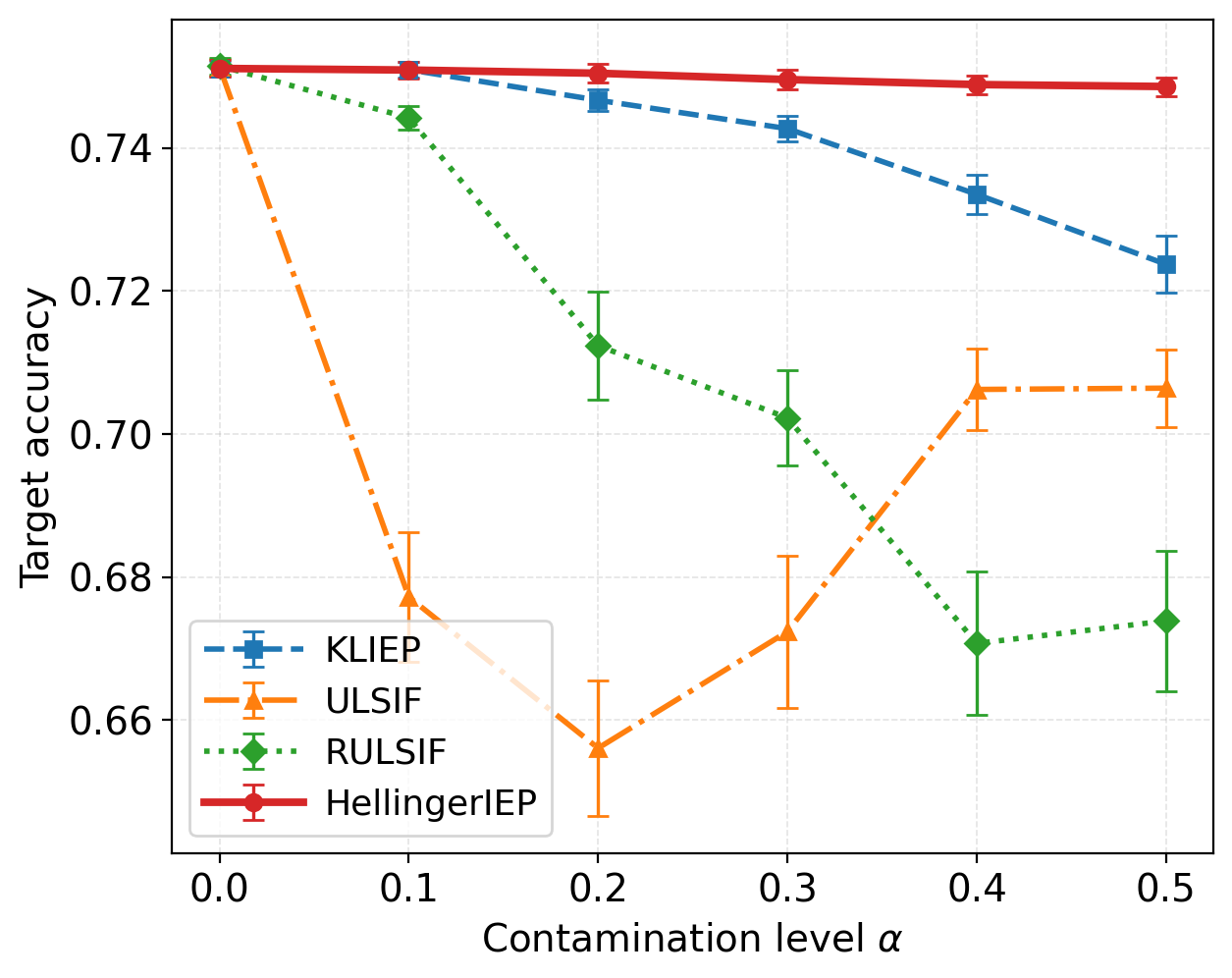}
      \caption{\(d=5\)}
    \end{subfigure}
    \begin{subfigure}{0.32\textwidth}
      \centering
      \includegraphics[width=1\linewidth]{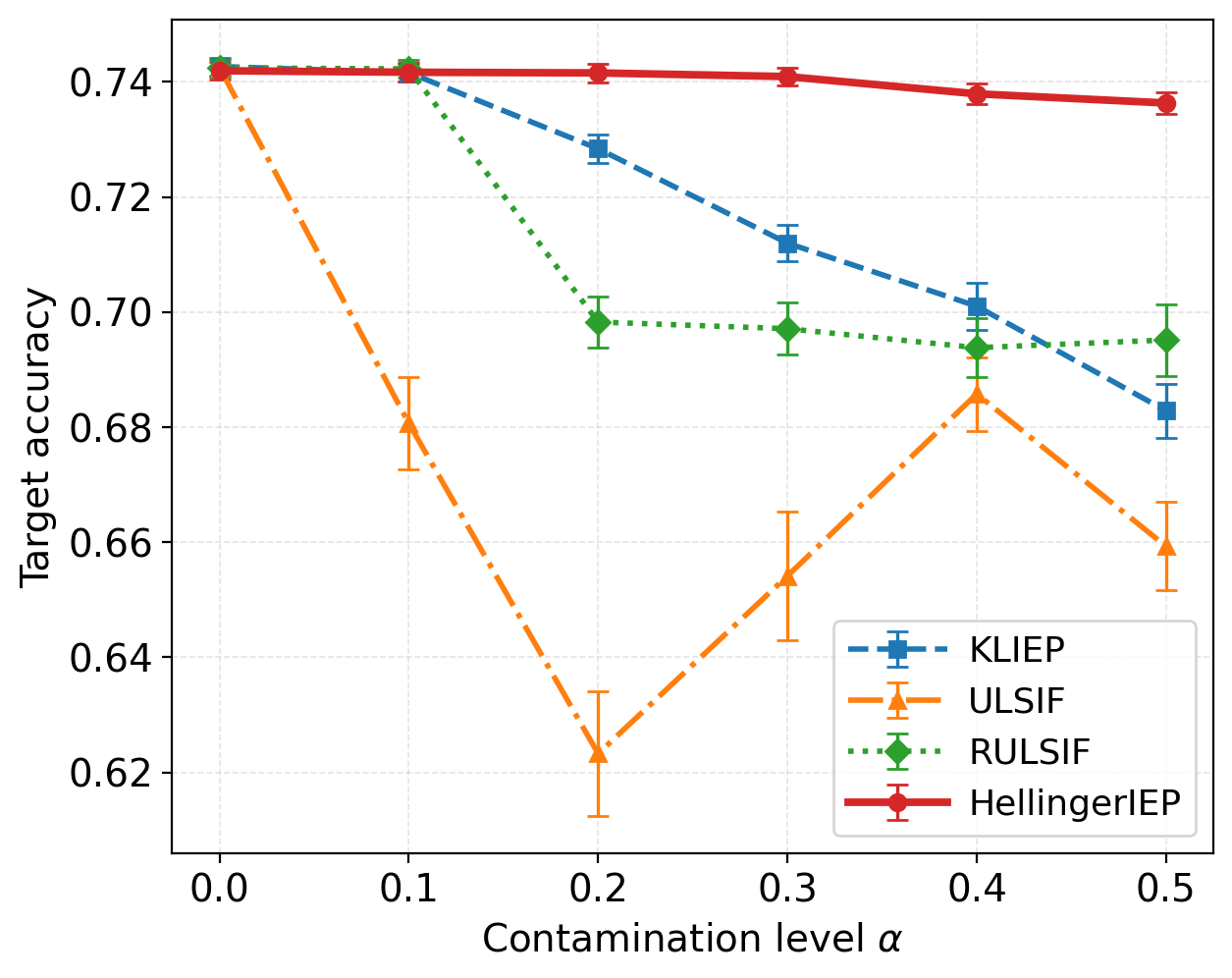}
      \caption{\(d=10\)}
    \end{subfigure}
    \caption{Target classification accuracy under contaminated covariate shift for \(d\in\{1,5,10\}\), comparing HellingerIEP, KLIEP, uLSIF, and RuLSIF. Points denote Monte Carlo means and error bars denote standard errors over 50 replicates. Higher values indicate better predictive performance.}
    \label{fig:cs}
\end{figure}

For each replicate, we generate \(n_S=300\) labeled source observations, \(n_T=300\) unlabeled target observations for adaptation, and an independent clean labeled target test set of size \(3000\).
We first estimate importance weights and then fit a weighted logistic regression model to the source sample for each method. Figure~\ref{fig:cs} compares downstream target-domain classification performance across contamination levels and dimensions. Results are averaged over 50 replicates.

Across all dimensions, HellingerIEP degrades more slowly as the contamination level increases and maintains higher target-domain accuracy than the competing methods.
The differences are more pronounced under heavier contamination, suggesting that HellingerIEP is less sensitive to target contamination in this setting.

Since the target-selected kernel dictionary can contain contaminated observations, Appendix~\ref{app:dictionary_ablation} studies a downstream regression experiment with source-selected and pooled centers.
The advantage of HellingerIEP under central contamination persists under all three constructions.
Hyperparameter selection is a second channel through which contamination can enter.
In the misspecified-model experiments of Appendix~\ref{app:model_misspecification}, the bandwidth selected for HellingerIEP remains stable as contamination increases, whereas the most frequently selected values for KLIEP and uLSIF shift substantially.

Our main experiments place the contamination at or near the center of the clean target distribution, overlapping the bulk of the target mass. Appendix~\ref{app:contamination_location} examines the effects of this choice.
Under a correctly specified model, central contamination is more damaging than tail contamination, and HellingerIEP outperforms KLIEP, uLSIF, and RuLSIF uniformly.
Under a misspecified model with contamination farther into low-ratio regions, NEDIEP and RuLSIF achieve lower RMSE, but HellingerIEP remains better than KLIEP and uLSIF.
Under heavy-tailed contamination, HellingerIEP loses the benefit of importance weighting, whereas uLSIF, RuLSIF, and NEDIEP retain it longer. Both limitations are consistent with the low-ratio sensitivity identified in Section~\ref{sec:theoretical}.

\paragraph{Benchmark Datasets.}
We also evaluate HellingerIEP on benchmark regression and classification datasets under controlled covariate shift and target contamination.
For each dataset, we choose the source, unlabeled target, and test sample sizes based on the number of available observations.
Following the KLIEP and uLSIF studies \citep{kliep,ulsif}, we rescale each feature to \([0,1]\) and, in each repetition, select a feature \(c\) uniformly at random.
We inspect observations in random order, accepting each into the target pool with probability \(\min\{1,4(x^{(c)})^2\}\) and removing it from the sampling pool whether accepted or rejected.
Once the desired target-pool size is reached, we draw the source sample uniformly from the remaining observations.
This procedure induces covariate shift because observations with higher values of the selected feature are more likely to appear in the target domain.
We then split the shifted target pool into an unlabeled target sample for density-ratio estimation and a separate holdout target sample for downstream evaluation.  

\newcommand{\baselinevalue}[1]{%
  \textcolor{black!35}{\rule[0.45ex]{4.4cm}{0.3pt}}%
  \hspace{1em}#1\hspace{1em}%
  \textcolor{black!35}{\rule[0.45ex]{4.4cm}{0.3pt}}%
}

\begin{table}[t]
\centering
\caption{Benchmark performance under increasing contamination level
\(\alpha\). Lower RMSE and higher accuracy indicate better performance.
Results are mean (standard deviation) across 100 replicates.
The best mean among the four importance-weighting methods is
highlighted in bold. Source-only performance is independent of
contamination and is reported once per dataset.}
\label{tab:benchmark_hellingeriep}
\scriptsize
\setlength{\tabcolsep}{4pt}
\renewcommand{\arraystretch}{1}

\resizebox{\textwidth}{!}{%
\begin{tabular}{llcccccc}
\toprule
Dataset & Method & \(\alpha=0.0\) & \(\alpha=0.1\) & \(\alpha=0.2\) & \(\alpha=0.3\) & \(\alpha=0.4\) & \(\alpha=0.5\) \\
\midrule
\multicolumn{8}{l}{\textbf{Regression}} \\

Diabetes (RMSE)
& \textbf{HellingerIEP} & \textbf{58.24 (4.16)} & \textbf{58.30 (4.19)} & \textbf{58.66 (4.30)} & \textbf{59.02 (4.55)} & \textbf{59.32 (4.65)} & \textbf{59.64 (4.74)} \\
& KLIEP & 59.57 (4.85) & 64.08 (6.17) & 66.38 (6.48) & 68.67 (7.97) & 71.08 (9.25) & 74.23 (12.32) \\
& uLSIF & 63.71 (8.97) & 62.78 (6.74) & 65.73 (7.18) & 69.44 (9.16) & 75.20 (12.60) & 79.70 (14.62) \\
& RuLSIF & 59.51 (4.64) & 59.91 (4.75) & 60.19 (4.80) & 60.32 (4.88) & 60.72 (5.11) & 61.38 (5.38) \\
& Source-only & \multicolumn{6}{c}{\baselinevalue{58.06 (4.30)}} \\

\addlinespace[3pt]
Abalone (RMSE)
& \textbf{HellingerIEP} & \textbf{2.41 (0.17)} & \textbf{2.41 (0.17)} & \textbf{2.41 (0.17)} & \textbf{2.41 (0.17)} & \textbf{2.42 (0.19)} & \textbf{2.42 (0.18)} \\
& KLIEP & \textbf{2.41 (0.18)} & \textbf{2.41 (0.18)} & 2.43 (0.19) & 2.45 (0.19) & 2.49 (0.20) & 2.61 (0.27) \\
& uLSIF & 2.49 (0.20) & 2.77 (0.60) & 3.57 (1.02) & 3.87 (1.28) & 3.95 (1.42) & 3.81 (1.32) \\
& RuLSIF & 2.47 (0.19) & 2.57 (0.28) & 2.61 (0.30) & 2.69 (0.34) & 2.74 (0.41) & 2.77 (0.38) \\
& Source-only & \multicolumn{6}{c}{\baselinevalue{2.43 (0.19)}} \\

\midrule
\multicolumn{8}{l}{\textbf{Classification}} \\

Breast Cancer (Accuracy)
& \textbf{HellingerIEP} & \textbf{0.9532 (0.0218)} & \textbf{0.9533 (0.0221)} & \textbf{0.9528 (0.0251)} & \textbf{0.9537 (0.0223)} & \textbf{0.9547 (0.0217)} & \textbf{0.9539 (0.0244)} \\
& KLIEP & 0.9517 (0.0207) & 0.9518 (0.0217) & 0.9499 (0.0245) & 0.9404 (0.0342) & 0.9240 (0.0380) & 0.8975 (0.0488) \\
& uLSIF & 0.9228 (0.0538) & 0.8970 (0.0968) & 0.8726 (0.1100) & 0.7972 (0.1604) & 0.7519 (0.1745) & 0.7218 (0.1795) \\
& RuLSIF & 0.8259 (0.1068) & 0.9422 (0.0261) & 0.8850 (0.0913) & 0.8796 (0.1016) & 0.8785 (0.1021) & 0.8672 (0.1226) \\
& Source-only & \multicolumn{6}{c}{\baselinevalue{0.9493 (0.0242)}} \\

\addlinespace[3pt]
Wine (Accuracy)
& \textbf{HellingerIEP} & \textbf{0.9381 (0.0507)} & \textbf{0.9319 (0.0518)} & \textbf{0.9272 (0.0554)} & \textbf{0.9250 (0.0616)} & \textbf{0.9122 (0.0667)} & \textbf{0.9053 (0.0616)} \\
& KLIEP & 0.9336 (0.0504) & 0.9211 (0.0554) & 0.8986 (0.0627) & 0.8700 (0.0849) & 0.8153 (0.1136) & 0.7328 (0.1318) \\
& uLSIF & 0.8981 (0.0760) & 0.8450 (0.1470) & 0.8244 (0.1745) & 0.8022 (0.1824) & 0.6692 (0.2030) & 0.5931 (0.1909) \\
& RuLSIF & 0.9233 (0.0583) & 0.8636 (0.1442) & 0.9175 (0.0774) & 0.9078 (0.0898) & 0.7678 (0.1810) & 0.7131 (0.1946) \\
& Source-only & \multicolumn{6}{c}{\baselinevalue{0.9567 (0.0347)}} \\

\bottomrule
\end{tabular}%
}
\end{table}

After sampling the clean source and target, we add contamination only to the unlabeled target covariates.
For each contamination level \(\alpha \in \{0,0.1,\dotsc,0.5\}\), we randomly replace an \(\alpha\)-fraction of these covariate vectors with the feature-wise mean of the clean unlabeled target sample.
The resulting contaminated target sample is used only for estimating importance weights, while downstream prediction is always evaluated on the separate clean holdout target sample.
For downstream prediction, we use the estimated density ratios as sample weights in weighted logistic regression for classification and weighted linear regression for regression. Each benchmark configuration is repeated over 100 independently generated replicates.

Table~\ref{tab:benchmark_hellingeriep} reports the mean and standard deviation of classification accuracy and root mean squared error (RMSE) for regression.
It shows HellingerIEP delivers strong downstream performance across both regression and classification benchmarks.
In the clean setting, its downstream performance is comparable to that of the other direct density-ratio estimators.
As contamination increases, HellingerIEP generally degrades less and achieves better downstream performance relative to the competing methods. Relative to the source-only baseline, HellingerIEP improves performance on Breast Cancer and Abalone, performs worse on Wine, and shows no statistically significant difference on Diabetes at the 5\% significance level. These results indicate that importance weighting does not always improve performance, particularly when the unweighted model already performs well on the target distribution.

We also study how each method performs under natural drift. On the Gas Sensor Array Drift dataset \citep{vergara2012chemical,rodriguez2014calibration} in Appendix~\ref{app:gas_sensor}, which contains no injected contamination, the gains from importance weighting vary across adaptation tasks. 
Although the covariate shift assumption may not hold across sensor batches, HellingerIEP has the largest average gain and the smallest worst-case loss relative to source-only among the compared methods.

\section{Discussion and Conclusion}
\label{sec:discussion}

We introduce HellingerIEP, a nonnegative kernel density-ratio
estimator for instance-based domain adaptation with a contaminated
unlabeled target sample. Its unrestricted variational criterion is
Fisher consistent for the target-to-source density ratio, and the
square-root parameterization yields a convex optimization problem.
At the same time, restriction to a kernel class changes the
primal--dual projection geometry. Consequently, the classical
robustness properties of minimum Hellinger estimation do not
automatically transfer to HellingerIEP, and the stability of the
restricted dual estimator must be studied directly.

For a fixed kernel dictionary and regularization level, we establish
consistency for the corresponding regularized finite-dimensional
population minimizer and asymptotic normality under an interiority
condition. Our local target-contamination analysis uses the same
square-root parameterization as the estimator. Under this common
parameterization, the Hellinger, KL, and Pearson target-score factors
scale as \(w^{-1}\), \(w^{-1/2}\), and \(w^{1/2}\), respectively.
Thus, the Hellinger criterion attenuates added-point score
contributions more strongly in high-ratio regions but is more
singular in low-ratio regions. This comparison is nonuniform, and
the complete parameter perturbations also depend on centering,
constraints, and method-specific curvature.

Our experiments show that HellingerIEP is competitive in clean settings and can improve the stability of density-ratio estimation and downstream prediction under target contamination. Across the contamination locations we considered, it is more stable than KLIEP and uLSIF (Appendix~\ref{app:contamination_location_misspecified}). The misspecified-model experiments further indicate that this stability can coexist with a genuine adaptation benefit (Appendix~\ref{app:model_misspecification}). The dictionary ablation shows that the observed advantage under central contamination persists with source-derived and pooled centers (Appendix~\ref{app:dictionary_ablation}). Complementary ablations vary the power divergence within a common direct ratio class (Appendix~\ref{app:divergence_choice}) and examine Hellinger formulations across ratio representations (Appendices~\ref{app:more_downstream}, \ref{app:additional_robust_dre}, \ref{app:cauchy_contamination}). These comparisons support a substantive role for divergence geometry in contamination sensitivity, while ratio representation, tuning, and optimization shape finite-sample performance. The accompanying NEDIEP comparison also illustrates that other variational criteria can provide different forms of contamination control (Appendix~\ref{app:additional_estimators}). Taken together, the results suggest that HellingerIEP provides a computationally attractive alternative for stable importance weighting under contaminated covariate shift, while remaining competitive in clean settings.

Several directions remain for further development. Our local contamination analysis and target-risk decomposition (Section~\ref{sec:theoretical}; Appendix~\ref{app:approximation_regularization}) motivate further control of contamination and approximation bias. Extending the asymptotic theory to data-dependent centers and unbounded domains would better align the guarantees with implementation. Additional experiments show that NEDIEP and RuLSIF can retain more adaptation benefit under low-ratio or heavy-tailed contamination (Appendix~\ref{app:contamination_location}). This reflects a trade-off: HellingerIEP's strong penalty on small fitted ratios supports accurate estimation on clean data but permits contamination in low-ratio regions to influence the fit (Appendix~\ref{app:fitted_ratio_sensitivity}). These findings motivate finite-contamination guarantees and further study of how divergence geometry and kernel representation jointly shape stability and adaptation.

\bibliography{references}
\bibliographystyle{preprint}

\clearpage
\appendix

\section{Proof of Proposition~\ref{prop:hellinger_population}}
\label{app:proof-hellinger_population}

\begin{proof}
Using \(\d P_T^X=r\,\d P_S^X\), we obtain
\begin{align*}
J(w)-J(r)
&=
\mathbb E_{P_S^X}
\left[
\sqrt{w(X)}
+
\frac{r(X)}{\sqrt{w(X)}}
-
2\sqrt{r(X)}
\right] \\
&=
\mathbb E_{P_S^X}
\left[
\frac{
\left\{\sqrt{w(X)}-\sqrt{r(X)}\right\}^2
}{
\sqrt{w(X)}
}
\right]
\ge 0.
\end{align*}
On the set where \(w(X)=0\), the integrand is interpreted as \(0\) if \(r(X)=0\) and \(+\infty\) otherwise. Equality holds if and only if \(w=r\), \(P_S^X\)-almost surely.
Therefore, \(J\) is uniquely minimized at \(w=r\).
\end{proof}

\section{Proof of Corollary~\ref{cor:hellinger_variational}}
\label{app:proof-hellinger_variational}

\begin{proof}
Let \(\varphi(u)=(\sqrt{u}-1)^2\) for \(u\ge0\). Its Fenchel conjugate is
\[
\varphi^*(t)=\sup_{u\ge0}\{tu-\varphi(u)\}.
\]
Writing \(v=\sqrt{u}\), we obtain
\[
\varphi^*(t)=\sup_{v\ge0}\left\{(t-1)v^2+2v-1\right\}.
\]
If \(t\ge1\), this supremum is \(+\infty\). If \(t<1\), the expression is a concave quadratic in \(v\), and its maximum is attained at \(v=(1-t)^{-1}\). Substitution gives
\[
\varphi^*(t)=\frac{t}{1-t},\qquad t<1.
\]
Therefore,
\[
\varphi^*(t)=
\begin{cases}
\dfrac{t}{1-t}, & t<1,\\[1mm]
+\infty, & t\ge1
\end{cases}.
\]

The variational representation of \(f\)-divergences \citep{nguyen2010estimating} now gives
\[
D_{\varphi}(P_T^X\|P_S^X)=\sup_{f<1}\left\{\mathbb E_{P_T^X}[f(X)]-\mathbb E_{P_S^X}\left[\frac{f(X)}{1-f(X)}\right]\right\},
\]
where the supremum is over measurable functions for which the expectations are well defined. For every positive measurable function \(w\), set
\[
f(x)=1-\frac{1}{\sqrt{w(x)}}.
\]
This transformation is a bijection between \(w(x)>0\) and \(f(x)<1\), with inverse \(w(x)=(1-f(x))^{-2}\). Moreover,
\[
\frac{f(x)}{1-f(x)}=\sqrt{w(x)}-1.
\]
Consequently,
\begin{align*}
\mathbb E_{P_T^X}[f(X)]-\mathbb E_{P_S^X}\left[\frac{f(X)}{1-f(X)}\right]
&=\mathbb E_{P_T^X}\left[1-\frac{1}{\sqrt{w(X)}}\right]-\mathbb E_{P_S^X}\left[\sqrt{w(X)}-1\right]\\
&=2-\mathbb E_{P_S^X}\left[\sqrt{w(X)}\right]-\mathbb E_{P_T^X}\left[w(X)^{-1/2}\right]\\
&=2-J(w).
\end{align*}
Taking the supremum over \(f<1\), equivalently over \(w>0\), yields
\[
D_{\varphi}(P_T^X\|P_S^X)=\sup_{w>0}\{2-J(w)\}=2-\inf_{w>0}J(w),
\]
which proves the result.
\end{proof}
\section{Proof of Theorem~\ref{thm:asymptotics} and Related Results}
\label{app:proof-asymptotics}

We first establish several auxiliary lemmas and then use them to prove the main theorem. Throughout this section, define
\[
\Phi_\beta(x) = \frac{\phi(x)}{g_\beta(x)^2}.
\]

\subsection{Proofs of the Auxiliary Lemmas}

\begin{lemma}
\label{lem:localization}
Under Assumption~\ref{ass:kernel}, there exist constants \(0<\kappa_0 < \kappa_1<\infty\) such that
\[
\kappa_0\|\beta\|_1 \le g_\beta(x) \le \kappa_1\|\beta\|_1
\]
for every \(x\in\mathcal X\) and \(\beta\in[0,\infty)^M\).

Moreover, there exist constants \(0<C_1\leq C_2<\infty\), independent of \(n\), such that
\[
\widehat\beta_n,\beta_\lambda^\star \in \mathcal B_0,
\]
where
\[
\mathcal B_0 = \left\{ \beta\in[0,\infty)^M: C_1\le\|\beta\|_1\le C_2 \right\}.
\]
\end{lemma}

\begin{proof}
By definition,
\[
g_\beta(x) = \beta^\top\phi(x) = \sum_{m=1}^M \beta_m K(x,c_m).
\]
Since \(\beta_m\ge0\) and
\[
\kappa_0 \le K(x,c_m) \le \kappa_1
\]
for every \(x\in\mathcal X\) and \(m=1,\ldots,M\), we have
\[
\kappa_0\sum_{m=1}^M\beta_m \le g_\beta(x) \le \kappa_1\sum_{m=1}^M\beta_m.
\]
Because \(\beta\ge0\),
\[
\sum_{m=1}^M\beta_m=\|\beta\|_1,
\]
and therefore
\[
\kappa_0\|\beta\|_1 \le g_\beta(x) \le \kappa_1\|\beta\|_1.
\]

Next, we prove the second part of the lemma. First note that \(\beta=0\) cannot be a minimizer: under the extended-real convention for the reciprocal term,
\[
J_\lambda(0)=\widehat J_{n,\lambda}(0)=+\infty.
\]
Thus, both minimizers necessarily satisfy \(\|\beta\|_1>0\). Based on the population objective in~\eqref{eq:population_objective}, for any \(\beta\in\mathcal C\),
\begin{align}
J_\lambda(\beta) &= \mathbb E_{P_S^X}\left[g_\beta(X)\right] + \mathbb E_{P_T^X}\left[\frac{1}{g_\beta(X)}\right] + \frac{\lambda}{2}\|\beta\|_2^2\notag \\ 
&\ge \mathbb E_{P_S^X}\left[g_\beta(X)\right] + \mathbb E_{P_T^X}\left[\frac{1}{g_\beta(X)}\right]\notag \\ 
\label{eq:proof-localization-objf-lower-bound} &\ge \kappa_0\|\beta\|_1 + \frac{1}{\kappa_1\|\beta\|_1}.
\end{align}
Similarly, we obtain the upper bound
\begin{equation}\label{eq:proof-localization-objf-upper-bound}
J_\lambda(\beta) \le \kappa_1\|\beta\|_1 + \frac{1}{\kappa_0\|\beta\|_1} + \frac{\lambda}{2}\|\beta\|_2^2.
\end{equation}

Now let \(\widetilde\beta\in\mathcal C\) be an arbitrary fixed reference point and define
\[
\widetilde C = \kappa_1\|\widetilde\beta\|_1 + \frac{1}{\kappa_0\|\widetilde\beta\|_1} + \frac{\lambda}{2}\|\widetilde\beta\|_2^2.
\]
By~\eqref{eq:proof-localization-objf-upper-bound} we have \(J_\lambda(\widetilde\beta)\le \widetilde C\).
Set
\[
C_1=\frac{1}{\widetilde C\kappa_1}, \qquad C_2=\frac{\widetilde C}{\kappa_0},
\]
and define
\[
\mathcal B_0 = \left\{ \beta\in[0,\infty)^M: C_1\le\|\beta\|_1\le C_2 \right\}.
\]
If \(\|\beta\|_1<C_1\), then~\eqref{eq:proof-localization-objf-lower-bound} gives
\[
J_\lambda(\beta) \ge \frac{1}{\kappa_1\|\beta\|_1} > \widetilde C,
\]
whereas if \(\|\beta\|_1>C_2\), \eqref{eq:proof-localization-objf-lower-bound} gives
\[
J_\lambda(\beta) \ge \kappa_0\|\beta\|_1 > \widetilde C.
\]
Consequently, the set
\[
\left\{ \beta\in\mathcal C: J_\lambda(\beta)\le \widetilde C \right\}
\]
is nonempty and contained in \(\mathcal B_0\).
Since \(\mathcal B_0\) is compact and \(J_\lambda\) is continuous on \(\mathcal B_0\), the Weierstrass theorem implies that \(J_\lambda\) attains its global minimum at some \(\beta_\lambda^\star\in\mathcal B_0\).

For the empirical objective, the analogous upper and lower bounds give
\begin{align*}
\widehat J_{n,\lambda}(\beta) &= \frac{1}{n_S}\sum_{i=1}^{n_S}g_\beta(X_i^S) + \frac{1}{n_T}\sum_{j=1}^{n_T}\frac{1}{g_\beta(X_j^T)} + \frac{\lambda}{2}\|\beta\|_2^2 \\ &\ge \kappa_0\|\beta\|_1 + \frac{1}{\kappa_1\|\beta\|_1}.
\end{align*}
Moreover,
\[
\widehat J_{n,\lambda}(\widetilde\beta) \le \kappa_1\|\widetilde\beta\|_1 + \frac{1}{\kappa_0\|\widetilde\beta\|_1} + \frac{\lambda}{2}\|\widetilde\beta\|_2^2 = \widetilde C.
\]
Thus,
\[
\left\{ \beta\in\mathcal C: \widehat J_{n,\lambda}(\beta)\le \widetilde C \right\} \subseteq \mathcal B_0.
\]
By continuity and compactness, \(\widehat J_{n,\lambda}\) attains its global minimum at some \(\widehat\beta_n\in\mathcal B_0\).

The constants \(C_1\) and \(C_2\) depend only on the fixed reference point \(\widetilde\beta\), \(\kappa_0\), \(\kappa_1\), and \(\lambda\), and are therefore independent of \(n\). 

\end{proof}

\begin{lemma}
\label{lem:strong_convexity}
Under Assumption~\ref{ass:kernel} and $\lambda > 0$, for every \(\beta\in\mathcal C\),
\[
\nabla^2\widehat J_{n,\lambda}(\beta) = \frac{2}{n_T} \sum_{j=1}^{n_T} \frac{ \phi(X_j^T)\phi(X_j^T)^\top }{ g_\beta(X_j^T)^3 } + \lambda I_M \succeq \lambda I_M.
\]
Similarly,
\[
\nabla^2J_\lambda(\beta) = 2\mathbb E_{X\sim P_T^X} \left[ \frac{\phi(X)\phi(X)^\top} {g_\beta(X)^3} \right] + \lambda I_M \succeq \lambda I_M.
\]
Therefore both objectives are \(\lambda\)-strongly convex and have unique global minimizers in $\mathcal B_0$.
\end{lemma}

\begin{proof}
Since \(g_\beta(x)=\beta^\top\phi(x)\),
\[
\nabla_\beta g_\beta(x)=\phi(x), \qquad \nabla_\beta^2 g_\beta(x)=0,
\]
and
\[
\nabla_\beta^2\left\{g_\beta(x)^{-1}\right\} = 2\frac{\phi(x)\phi(x)^\top}{g_\beta(x)^3}.
\]
Therefore,
\begin{align*}
\nabla^2\widehat J_{n,\lambda}(\beta) &= \frac{1}{n_S}\sum_{i=1}^{n_S}\nabla_\beta^2 g_\beta(X_i^S) + \frac{1}{n_T}\sum_{j=1}^{n_T}\nabla_\beta^2\!\left\{g_\beta(X_j^T)^{-1}\right\} + \nabla_\beta^2\!\left(\frac{\lambda}{2}\|\beta\|_2^2\right)\\ &= \frac{2}{n_T}\sum_{j=1}^{n_T} \frac{\phi(X_j^T)\phi(X_j^T)^\top}{g_\beta(X_j^T)^3} + \lambda I_M.
\end{align*}
For every \(v\in\mathbb R^M\),
\[
v^\top \frac{\phi(x)\phi(x)^\top}{g_\beta(x)^3} v = \frac{\{v^\top\phi(x)\}^2}{g_\beta(x)^3} \ge 0,
\]
because \(g_\beta(x)>0\) on \(\mathcal C\) following Lemma~\ref{lem:localization}.
Hence
\[
\nabla^2\widehat J_{n,\lambda}(\beta)\succeq\lambda I_M.
\]
For the population objective, the same calculation applies. The uniform bounds established in Lemma~\ref{lem:localization} justify differentiation under the expectation by the dominated convergence theorem, yielding
\[
\nabla^2J_\lambda(\beta) = 2\mathbb E_{X\sim P_T^X} \left[ \frac{\phi(X)\phi(X)^\top}{g_\beta(X)^3} \right] + \lambda I_M \succeq\lambda I_M.
\]
Therefore both objectives are \(\lambda\)-strongly convex on the convex set \(\mathcal C\).
Existence of their minimizers in $\mathcal B_0$ follows from Lemma~\ref{lem:localization}, and strong convexity implies that each minimizer is unique.
\end{proof}

\begin{lemma}
\label{lem:perturbation}
The empirical and population minimizers satisfy
\[
\|\widehat\beta_n-\beta_\lambda^\star\|_2 \le \frac{1}{\lambda} \left\| \nabla\widehat J_{n,\lambda}(\beta_\lambda^\star) - \nabla J_\lambda(\beta_\lambda^\star) \right\|_2.
\]
Consequently,
\[
\|\widehat\beta_n-\beta_\lambda^\star\|_2 \le \frac{1}{\lambda} \sup_{\beta\in\mathcal B_0} \left\| \nabla\widehat J_{n,\lambda}(\beta) - \nabla J_\lambda(\beta) \right\|_2.
\]
These bounds remain valid when either minimizer lies on the boundary of \(\mathcal{C}\).
\end{lemma}

\begin{proof}
Let \(d_n=\widehat\beta_n-\beta_\lambda^\star\).
Since $J_\lambda$ and $\widehat J_{n,\lambda}$ are $\lambda$-strongly convex and $\mathcal C$ is a convex set, $\left\langle\nabla J_\lambda(\beta_\lambda^\star),\beta-\beta_\lambda^\star\right\rangle\ge0$ and $\left\langle\nabla \widehat J_{n,\lambda}(\widehat\beta_n),\beta-\widehat\beta_n\right\rangle\ge0$ for all $\beta \in \mathcal C$ \citep[cf.][\S 4.2.3]{boyd2004}.

Applying these conditions to \(\widehat J_{n,\lambda}\) with \(\beta=\beta_\lambda^\star\), and to \(J_\lambda\) with \(\beta=\widehat\beta_n\) gives
\[
\left\langle\nabla\widehat J_{n,\lambda}(\widehat\beta_n),d_n\right\rangle\le0,\qquad \left\langle\nabla J_\lambda(\beta_\lambda^\star),d_n\right\rangle\ge0,
\]
and combining these inequalities,
\begin{align*}
\lambda\|d_n\|_2^2
&\le \left\langle\nabla\widehat J_{n,\lambda}(\widehat\beta_n)-\nabla\widehat J_{n,\lambda}(\beta_\lambda^\star),d_n\right\rangle \\
&\le -\left\langle\nabla\widehat J_{n,\lambda}(\beta_\lambda^\star),d_n\right\rangle \\
&=-\left\langle\nabla J_\lambda(\beta_\lambda^\star),d_n\right\rangle-\left\langle\nabla\widehat J_{n,\lambda}(\beta_\lambda^\star)-\nabla J_\lambda(\beta_\lambda^\star),d_n\right\rangle \\
&\le \left\|\nabla\widehat J_{n,\lambda}(\beta_\lambda^\star)-\nabla J_\lambda(\beta_\lambda^\star)\right\|_2\|d_n\|_2,
\end{align*}
where the last inequality follows from the population first-order condition and the Cauchy-Schwarz inequality. If \(d_n=0\), the first claim is obvious. Otherwise, dividing by \(\lambda\|d_n\|_2\) yields
\[
\|\widehat\beta_n-\beta_\lambda^\star\|_2\le\frac{1}{\lambda}\left\|\nabla\widehat J_{n,\lambda}(\beta_\lambda^\star)-\nabla J_\lambda(\beta_\lambda^\star)\right\|_2.
\]
Finally, Lemma~\ref{lem:localization} gives \(\beta_\lambda^\star\in\mathcal B_0\), so
\[
\left\|\nabla\widehat J_{n,\lambda}(\beta_\lambda^\star)-\nabla J_\lambda(\beta_\lambda^\star)\right\|_2\le\sup_{\beta\in\mathcal B_0}\left\|\nabla\widehat J_{n,\lambda}(\beta)-\nabla J_\lambda(\beta)\right\|_2.
\]
\end{proof}

\begin{lemma}
\label{lem:score_regularity}
Under Assumption~\ref{ass:kernel}, there exist finite constants \(C_\Phi,L_\Phi>0\) such that, uniformly over \(x\in\mathcal X\) and \(\beta,\beta'\in\mathcal B_0\),
\[
\|\Phi_\beta(x)\|_2 \le C_\Phi
\]
and
\[
\|\Phi_\beta(x)-\Phi_{\beta'}(x)\|_2 \le L_\Phi \|\beta-\beta'\|_2.
\]
\end{lemma}

\begin{proof}
By definition, 
\[
\Phi_\beta(x) = \frac{\phi(x)}{g_\beta(x)^2}.
\]
Thus,
\begin{align*}
\|\Phi_\beta(x)\|_2 &= \frac{1}{g_\beta(x)^2} \|\phi(x)\|_2\\
&= \frac{\left(\sum_{m=1}^M K(x, c_m)^2\right)^{1/2}}{g_\beta(x)^2}.
\end{align*}
Assumption~\ref{ass:kernel} gives
\[
\|\phi(x)\|_2^2=\sum_{m=1}^M K(x,c_m)^2\le M\kappa_1^2,
\]
and hence \(\|\phi(x)\|_2\le\sqrt{M}\kappa_1\), while Lemma~\ref{lem:localization} gives \(g_\beta(x)\ge\kappa_0C_1\) for every \(\beta\in\mathcal B_0\). Therefore,
\begin{align*}
\|\Phi_\beta(x)\|_2 \le \frac{\sqrt{M}\kappa_1}{(\kappa_0 C_1)^2} =: C_{\Phi}. 
\end{align*}
For the Lipschitz bound, differentiating \(\Phi_\beta(x)\) with respect to \(\beta\) gives
\[
D_\beta\Phi_\beta(x)=-2\frac{\phi(x)\phi(x)^\top}{g_\beta(x)^3}.
\]
We first verify that \(\|\phi(x)\phi(x)^\top\|_{\op}=\|\phi(x)\|_2^2\). For any \(\nu\in\mathbb R^M\), the Cauchy-Schwarz inequality gives
\begin{align*}
\|\phi(x)\phi(x)^\top\nu\|_2
&=|\phi(x)^\top\nu|\,\|\phi(x)\|_2 \\
&\le\|\phi(x)\|_2^2\|\nu\|_2.
\end{align*}
Taking the supremum over \(\|\nu\|_2=1\) yields \(\|\phi(x)\phi(x)^\top\|_{\op}\le\|\phi(x)\|_2^2\). Conversely, since \(\phi(x)\neq0\), choosing \(\nu=\phi(x)/\|\phi(x)\|_2\) gives \(\|\nu\|_2=1\) and
\[
\|\phi(x)\phi(x)^\top\nu\|_2=\|\phi(x)\|_2^2.
\]
Therefore, \(\|\phi(x)\phi(x)^\top\|_{\op}=\|\phi(x)\|_2^2\). Substituting this identity into the expression for the Jacobian and using \(\|\phi(x)\|_2^2\le M\kappa_1^2\) and \(g_\beta(x)\ge\kappa_0C_1\), we obtain
\begin{align*}
\|D_\beta\Phi_\beta(x)\|_{\op}=2\frac{\|\phi(x)\|_2^2}{g_\beta(x)^3}\le\frac{2M\kappa_1^2}{(\kappa_0C_1)^3}=:L_\Phi.
\end{align*}
The set \(\mathcal B_0\) is convex. For any \(\beta,\beta'\in\mathcal B_0\) and \(t\in[0,1]\), the vector \(\beta_t=(1-t)\beta'+t\beta\) is nonnegative and satisfies
\[
\|\beta_t\|_1=(1-t)\|\beta'\|_1+t\|\beta\|_1\in[C_1,C_2].
\]
Therefore, \(\beta_t\in\mathcal B_0\).
Applying the fundamental theorem of calculus, we get
\[ 
\Phi_\beta(x)-\Phi_{\beta'}(x)=\int_0^1D_\beta\Phi_{\beta_t}(x)(\beta-\beta')\,dt. 
\] 
Hence \[ \|\Phi_\beta(x)-\Phi_{\beta'}(x)\|_2\le\int_0^1\|D_\beta\Phi_{\beta_t}(x)\|_{\op}\|\beta-\beta'\|_2\,dt\le L_\Phi\|\beta-\beta'\|_2. \] Both constants are finite, positive, and independent of \(x,\beta,\beta'\), which proves the result.
\end{proof}

\begin{lemma}
\label{lem:score_ulln}
Under Assumptions~\ref{ass:kernel}--\ref{ass:fixed_model},
\[
\sup_{\beta\in\mathcal B_0} \left\| \nabla\widehat J_{n,\lambda}(\beta) - \nabla J_\lambda(\beta) \right\|_2 \xrightarrow{p}0.
\]
\end{lemma}
\begin{proof}
Let \(P_{n,S}\) and \(P_{n,T}\) denote the empirical source and target measures, and let \(P_S\) and \(P_T\) denote their population counterparts. For any integrable vector-valued function \(f\), write
\[
P_{n,S}f\coloneqq\frac{1}{n_S}\sum_{i=1}^{n_S}f(X_i^S), \qquad P_{n,T}f\coloneqq\frac{1}{n_T}\sum_{j=1}^{n_T}f(X_j^T),
\]
and
\[
P_Sf\coloneqq\mathbb E_{X\sim P_S^X}[f(X)], \qquad P_Tf\coloneqq\mathbb E_{X\sim P_T^X}[f(X)].
\]
Since \(\nabla_\beta g_\beta(x)=\phi(x)\) and
\[
\nabla_\beta\left\{\frac{1}{g_\beta(x)}\right\}=-\frac{\phi(x)}{g_\beta(x)^2}=-\Phi_\beta(x),
\]
differentiating the empirical and population objectives gives
\[
\nabla\widehat J_{n,\lambda}(\beta)=\frac{1}{n_S}\sum_{i=1}^{n_S}\phi(X_i^S)-\frac{1}{n_T}\sum_{j=1}^{n_T}\Phi_\beta(X_j^T)+\lambda\beta
\]
and
\[
\nabla J_\lambda(\beta)=\mathbb E_{P_S^X}[\phi(X)]-\mathbb E_{P_T^X}[\Phi_\beta(X)]+\lambda\beta.
\]
Equivalently,
\[
\nabla\widehat J_{n,\lambda}(\beta)=P_{n,S}\phi-P_{n,T}\Phi_\beta+\lambda\beta,\qquad \nabla J_\lambda(\beta)=P_S\phi-P_T\Phi_\beta+\lambda\beta.
\]
The regularization terms cancel when the two gradients are subtracted. Therefore, the triangle inequality gives
\[
\sup_{\beta\in\mathcal B_0}\left\|\nabla\widehat J_{n,\lambda}(\beta)-\nabla J_\lambda(\beta)\right\|_2\le\left\|(P_{n,S}-P_S)\phi\right\|_2+\sup_{\beta\in\mathcal B_0}\left\|(P_{n,T}-P_T)\Phi_\beta\right\|_2.
\]

We first control the source term. Let \(\mu_S=P_S\phi=\mathbb E_{P_S^X}[\phi(X)]\) and \(Z_i=\phi(X_i^S)-\mu_S\). Then
\[
(P_{n,S}-P_S)\phi=\frac{1}{n_S}\sum_{i=1}^{n_S}Z_i.
\]
The random vectors \(Z_1,\ldots,Z_{n_S}\) are independent and satisfy \(\mathbb E[Z_i]=0\). Hence, for \(i\neq \ell\),
\[
\mathbb E[Z_i^\top Z_\ell]=\mathbb E[Z_i]^\top\mathbb E[Z_\ell]=0.
\]
Expanding the squared norm therefore gives
\[
\begin{aligned}
\mathbb E\left[\left\|(P_{n,S}-P_S)\phi\right\|_2^2\right]
&=\frac{1}{n_S^2}\sum_{i=1}^{n_S}\sum_{\ell=1}^{n_S}\mathbb E[Z_i^\top Z_\ell]\\
&=\frac{1}{n_S}\mathbb E[\|Z_1\|_2^2].
\end{aligned}
\]
Expanding \(\|\phi(X)-\mu_S\|_2^2\) and using \(\mathbb E_{P_S^X}[\phi(X)]=\mu_S\) yields
\[
\mathbb E[\|Z_1\|_2^2]=\mathbb E_{P_S^X}[\|\phi(X)\|_2^2]-\|\mu_S\|_2^2\le\mathbb E_{P_S^X}[\|\phi(X)\|_2^2].
\]
Assumption~\ref{ass:kernel} gives
\[
\|\phi(x)\|_2^2=\sum_{m=1}^M K(x,c_m)^2\le M\kappa_1^2,
\]
and consequently
\[
\mathbb E\left[\left\|(P_{n,S}-P_S)\phi\right\|_2^2\right]\le\frac{M\kappa_1^2}{n_S}.
\]
Applying Markov's inequality to the nonnegative random variable \(\|(P_{n,S}-P_S)\phi\|_2^2\), for every \(\varepsilon>0\),
\[
\mathbb P\left(\left\|(P_{n,S}-P_S)\phi\right\|_2>\varepsilon\right)\le\frac{\mathbb E[\|(P_{n,S}-P_S)\phi\|_2^2]}{\varepsilon^2}\le\frac{M\kappa_1^2}{n_S\varepsilon^2}\longrightarrow0.
\]
Thus,
\[
\left\|(P_{n,S}-P_S)\phi\right\|_2\xrightarrow{p}0.
\]

We next control the target term uniformly over \(\mathcal B_0\). Fix \(\varepsilon>0\) and set \(\delta=\varepsilon/(4L_\Phi)\). Since \(\mathcal B_0\) is compact, there exist \(\beta_1,\ldots,\beta_N\in\mathcal B_0\) such that
\[
\mathcal B_0\subseteq\bigcup_{k=1}^N B(\beta_k,\delta),
\]
where \(B(\beta,\delta)\coloneqq\left\{\beta'\in\mathbb R^M:\|\beta'-\beta\|_2<\delta\right\}\) is the open Euclidean \(\delta\)-ball centered at \(\beta\). For each \(\beta\in\mathcal B_0\), choose \(k\) such that \(\|\beta-\beta_k\|_2\le\delta\). We can decompose
\[
(P_{n,T}-P_T)\Phi_\beta=(P_{n,T}-P_T)\Phi_{\beta_k}+P_{n,T}(\Phi_\beta-\Phi_{\beta_k})-P_T(\Phi_\beta-\Phi_{\beta_k}).
\]
Using the triangle inequality for empirical averages and Jensen's inequality for expectations, we have
\[
\begin{aligned}
\left\|(P_{n,T}-P_T)\Phi_\beta\right\|_2
&\le\left\|(P_{n,T}-P_T)\Phi_{\beta_k}\right\|_2+P_{n,T}\|\Phi_\beta-\Phi_{\beta_k}\|_2+P_T\|\Phi_\beta-\Phi_{\beta_k}\|_2\\
&\le\left\|(P_{n,T}-P_T)\Phi_{\beta_k}\right\|_2+2L_\Phi\|\beta-\beta_k\|_2\\
&\le\left\|(P_{n,T}-P_T)\Phi_{\beta_k}\right\|_2+\frac{\varepsilon}{2},
\end{aligned}
\]
where the second inequality follows from Lemma~\ref{lem:score_regularity}. Taking the supremum over \(\beta\in\mathcal B_0\) yields
\[
\sup_{\beta\in\mathcal B_0}\left\|(P_{n,T}-P_T)\Phi_\beta\right\|_2\le\max_{1\le k\le N}\left\|(P_{n,T}-P_T)\Phi_{\beta_k}\right\|_2+\frac{\varepsilon}{2}.
\]

It remains to control the finitely many terms on the right. For each \(k\), let \(\mu_{T,k}=P_T\Phi_{\beta_k}\). By the same centered-sum calculation used for the source term,
\[
\mathbb E\left[\left\|(P_{n,T}-P_T)\Phi_{\beta_k}\right\|_2^2\right]=\frac{1}{n_T}\mathbb E_{P_T^X}\left[\left\|\Phi_{\beta_k}(X)-\mu_{T,k}\right\|_2^2\right]\le\frac{1}{n_T}\mathbb E_{P_T^X}\left[\|\Phi_{\beta_k}(X)\|_2^2\right].
\]
Lemma~\ref{lem:score_regularity} gives \(\|\Phi_{\beta_k}(x)\|_2\le C_\Phi\), so
\[
\mathbb E\left[\left\|(P_{n,T}-P_T)\Phi_{\beta_k}\right\|_2^2\right]\le\frac{C_\Phi^2}{n_T}.
\]
Markov's inequality and the union bound now give
\[
\begin{aligned}
\mathbb P\left(\sup_{\beta\in\mathcal B_0}\left\|(P_{n,T}-P_T)\Phi_\beta\right\|_2>\varepsilon\right)
&\le\mathbb P\left(\max_{1\le k\le N}\left\|(P_{n,T}-P_T)\Phi_{\beta_k}\right\|_2>\frac{\varepsilon}{2}\right)\\
&\le\sum_{k=1}^N\mathbb P\left(\left\|(P_{n,T}-P_T)\Phi_{\beta_k}\right\|_2>\frac{\varepsilon}{2}\right)\\
&\le\frac{4NC_\Phi^2}{n_T\varepsilon^2}\longrightarrow0.
\end{aligned}
\]
Here \(N\) depends on the fixed value of \(\varepsilon\), but not on \(n_T\). Therefore,
\[
\sup_{\beta\in\mathcal B_0}\left\|(P_{n,T}-P_T)\Phi_\beta\right\|_2\xrightarrow{p}0.
\]

Both terms in the initial upper bound converge to zero in probability. It follows that
\[
\sup_{\beta\in\mathcal B_0}\left\|\nabla\widehat J_{n,\lambda}(\beta)-\nabla J_\lambda(\beta)\right\|_2\xrightarrow{p}0.
\]
\end{proof}

\begin{lemma}
\label{lem:score_concentration}
Under Assumptions~\ref{ass:kernel}--\ref{ass:fixed_model},
\[
\left\| \nabla\widehat J_{n,\lambda}(\beta_\lambda^\star)
- \nabla J_\lambda(\beta_\lambda^\star) \right\|_2
= O_p\left(n^{-1/2}\right).
\]
\end{lemma}

\begin{proof}
Recall that
\[
\nabla\widehat J_{n,\lambda}(\beta)
=
\frac{1}{n_S}\sum_{i=1}^{n_S}\phi(X_i^S)
-
\frac{1}{n_T}\sum_{j=1}^{n_T}\Phi_\beta(X_j^T)
+
\lambda\beta,
\]
where
\[
\Phi_\beta(x)=\frac{\phi(x)}{g_\beta(x)^2}.
\]
Similarly,
\[
\nabla J_\lambda(\beta)
=
\mathbb E_{P_S^X}[\phi(X)]
-
\mathbb E_{P_T^X}[\Phi_\beta(X)]
+
\lambda\beta.
\]
Therefore, at the fixed population minimizer \(\beta_\lambda^\star\),
\begin{align}
&\nabla\widehat J_{n,\lambda}(\beta_\lambda^\star)
-\nabla J_\lambda(\beta_\lambda^\star)
\nonumber\\
&\qquad=
\left\{
\frac{1}{n_S}\sum_{i=1}^{n_S}\phi(X_i^S)
-
\mathbb E_{P_S^X}[\phi(X)]
\right\}
\nonumber\\
&\qquad\quad-
\left\{
\frac{1}{n_T}\sum_{j=1}^{n_T}
\Phi_{\beta_\lambda^\star}(X_j^T)
-
\mathbb E_{P_T^X}
[\Phi_{\beta_\lambda^\star}(X)]
\right\}.
\label{eq:score_difference_decomposition}
\end{align}

By Assumption~\ref{ass:kernel}, for every \(m=1,\ldots,M\),
\[
0<\kappa_0\le \phi_m(x)\le\kappa_1.
\]
Moreover, Lemma~\ref{lem:localization} implies
\[
g_{\beta_\lambda^\star}(x)
\ge
\kappa_0\|\beta_\lambda^\star\|_1
\ge
\kappa_0 C_1.
\]
Consequently,
\[
0
\le
\Phi_{\beta_\lambda^\star,m}(x)
=
\frac{\phi_m(x)}
{g_{\beta_\lambda^\star}(x)^2}
\le
\frac{\kappa_1}{(\kappa_0C_1)^2}
=:B_\Phi
\]
uniformly over \(x\in\mathcal X\) and \(m=1,\ldots,M\).

For the source term, Hoeffding's inequality gives, for every \(t>0\),
\[
\mathbb P\left(
\left|
\frac{1}{n_S}\sum_{i=1}^{n_S}\phi_m(X_i^S)
-
\mathbb E_{P_S^X}[\phi_m(X)]
\right|>t
\right)
\le
2\exp\left(
-\frac{2n_St^2}{(\kappa_1-\kappa_0)^2}
\right).
\]
Applying the union bound over \(m=1,\ldots,M\),
\begin{align}
\mathbb P\left(
\max_{1\le m\le M}
\left|
\frac{1}{n_S}\sum_{i=1}^{n_S}\phi_m(X_i^S)
-
\mathbb E_{P_S^X}[\phi_m(X)]
\right|>t
\right)
\le
2M\exp\left(
-\frac{2n_St^2}{(\kappa_1-\kappa_0)^2}
\right).
\label{eq:source_score_concentration}
\end{align}

Likewise, since
\(0\le\Phi_{\beta_\lambda^\star,m}(X)\le B_\Phi\),
\begin{align}
\mathbb P\left(
\max_{1\le m\le M}
\left|
\frac{1}{n_T}\sum_{j=1}^{n_T}
\Phi_{\beta_\lambda^\star,m}(X_j^T)
-
\mathbb E_{P_T^X}
[\Phi_{\beta_\lambda^\star,m}(X)]
\right|>t
\right)
\le
2M\exp\left(
-\frac{2n_Tt^2}{B_\Phi^2}
\right).
\label{eq:target_score_concentration}
\end{align}

Since
\[
\frac{n_S}{n}\longrightarrow\rho\in(0,1),
\]
we also have
\[
\frac{n_T}{n}
=
1-\frac{n_S}{n}
\longrightarrow
1-\rho\in(0,1).
\]
Hence, taking
\[
c_\rho
=
\frac{1}{2}\min\{\rho,1-\rho\}>0,
\]
there exists \(N<\infty\) such that, for all \(n\ge N\),
\[
n_S\ge c_\rho n,
\qquad
n_T\ge c_\rho n.
\]

Define
\[
S_n
=
\frac{1}{n_S}\sum_{i=1}^{n_S}\phi(X_i^S)
-
\mathbb E_{P_S^X}[\phi(X)]
\]
and
\[
T_n
=
\frac{1}{n_T}\sum_{j=1}^{n_T}
\Phi_{\beta_\lambda^\star}(X_j^T)
-
\mathbb E_{P_T^X}
[\Phi_{\beta_\lambda^\star}(X)].
\]
Then, by \eqref{eq:score_difference_decomposition},
\[
\nabla\widehat J_{n,\lambda}(\beta_\lambda^\star)
-
\nabla J_\lambda(\beta_\lambda^\star)
=
S_n-T_n.
\]

We first control the source term. Let
\[
t_n=\frac{C}{\sqrt n},
\qquad C>0.
\]
Substituting \(t=t_n\) into
\eqref{eq:source_score_concentration} and using
\(n_S\ge c_\rho n\), we obtain, for all sufficiently large \(n\),
\begin{align*}
\mathbb P\left(\|S_n\|_\infty>\frac{C}{\sqrt n}\right)
&\le
2M\exp\left(
-\frac{2n_SC^2}
{n(\kappa_1-\kappa_0)^2}
\right)\\
&\le
2M\exp\left(
-\frac{2c_\rho C^2}
{(\kappa_1-\kappa_0)^2}
\right).
\end{align*}
The right-hand side does not depend on \(n\) and converges to zero as \(C\to\infty\). Hence, for every \(\varepsilon>0\), there exists \(C_\varepsilon<\infty\) such that
\[
\sup_{n\ge N}
\mathbb P\left(
\sqrt n\,\|S_n\|_\infty>C_\varepsilon
\right)
<\varepsilon.
\]
Therefore,
\[
\|S_n\|_\infty=O_p(n^{-1/2}).
\]

Similarly, substituting \(t=t_n\) into
\eqref{eq:target_score_concentration} and using
\(n_T\ge c_\rho n\) gives, for all sufficiently large \(n\),
\begin{align*}
\mathbb P\left(
\|T_n\|_\infty>\frac{C}{\sqrt n}
\right)
&\le
2M\exp\left(
-\frac{2n_TC^2}{nB_\Phi^2}
\right)\\
&\le
2M\exp\left(
-\frac{2c_\rho C^2}{B_\Phi^2}
\right).
\end{align*}
Again, the right-hand side converges to zero as \(C\to\infty\), uniformly for all sufficiently large \(n\). Thus,
\[
\|T_n\|_\infty=O_p(n^{-1/2}).
\]

Now, by the triangle inequality,
\[
\|S_n-T_n\|_\infty
\le
\|S_n\|_\infty+\|T_n\|_\infty.
\]
More explicitly, for every \(C>0\) and all sufficiently large \(n\),
\begin{align*}
\mathbb P\left(
\|S_n-T_n\|_\infty>\frac{2C}{\sqrt n}
\right)
&\le
\mathbb P\left(
\|S_n\|_\infty>\frac{C}{\sqrt n}
\right)
+
\mathbb P\left(
\|T_n\|_\infty>\frac{C}{\sqrt n}
\right)\\
&\le
2M\exp\left(
-\frac{2c_\rho C^2}
{(\kappa_1-\kappa_0)^2}
\right)
+
2M\exp\left(
-\frac{2c_\rho C^2}{B_\Phi^2}
\right).
\end{align*}
The right-hand side can be made arbitrarily small by choosing \(C\) sufficiently large. Therefore,
\[
\left\|
\nabla\widehat J_{n,\lambda}(\beta_\lambda^\star)
-
\nabla J_\lambda(\beta_\lambda^\star)
\right\|_\infty
=
O_p(n^{-1/2}).
\]

Finally, for every \(v\in\mathbb R^M\),
\[
\|v\|_2\le\sqrt M\,\|v\|_\infty.
\]
Since \(M\) is fixed under Assumption~\ref{ass:fixed_model},
\[
\sqrt M=O(1).
\]
Applying this inequality to the score difference yields
\begin{align*}
\left\|
\nabla\widehat J_{n,\lambda}(\beta_\lambda^\star)
-
\nabla J_\lambda(\beta_\lambda^\star)
\right\|_2 &\le
\sqrt M
\left\|
\nabla\widehat J_{n,\lambda}(\beta_\lambda^\star)
-
\nabla J_\lambda(\beta_\lambda^\star)
\right\|_\infty \\
&=
O_p(n^{-1/2}).
\end{align*}
\end{proof}

\begin{lemma}
\label{lem:hessian_ulln}
Under Assumptions~\ref{ass:kernel}--\ref{ass:fixed_model},
\[
\sup_{\beta\in\mathcal B_0} \left\| \nabla^2\widehat J_{n,\lambda}(\beta) - \nabla^2J_\lambda(\beta) \right\|_{\op} \xrightarrow{p}0.
\]
\end{lemma}

\begin{proof}
Let
\[
H_\beta(x)=\frac{\phi(x)\phi(x)^\top}{g_\beta(x)^3}.
\]
We first show that the family \(\{H_\beta:\beta\in\mathcal B_0\}\) is uniformly bounded in operator norm and Lipschitz in \(\beta\). By Assumption~\ref{ass:kernel} and Lemma~\ref{lem:localization},
\[
\|\phi(x)\|_2^2\le M\kappa_1^2,\qquad g_\beta(x)\ge\kappa_0C_1
\]
uniformly over \(x\in\mathcal X\) and \(\beta\in\mathcal B_0\). As shown in the proof of Lemma~\ref{lem:score_regularity}, \(\|\phi(x)\phi(x)^\top\|_{\op}=\|\phi(x)\|_2^2\). Therefore,
\[
\|H_\beta(x)\|_{\op}=\frac{\|\phi(x)\phi(x)^\top\|_{\op}}{g_\beta(x)^3}=\frac{\|\phi(x)\|_2^2}{g_\beta(x)^3}\le\frac{M\kappa_1^2}{(\kappa_0C_1)^3}\eqqcolon C_H.
\]

For \(\beta,\beta'\in\mathcal B_0\),
\[
\|H_\beta(x)-H_{\beta'}(x)\|_{\op}=\|\phi(x)\phi(x)^\top\|_{\op}\left|\frac{1}{g_\beta(x)^3}-\frac{1}{g_{\beta'}(x)^3}\right|.
\]
The mean value theorem gives
\[
\left|\frac{1}{g_\beta(x)^3}-\frac{1}{g_{\beta'}(x)^3}\right|=\frac{3}{\xi^4}|g_\beta(x)-g_{\beta'}(x)|
\]
for some \(\xi\) between \(g_\beta(x)\) and \(g_{\beta'}(x)\). Since both quantities are at least \(\kappa_0C_1\), we have \(\xi\ge\kappa_0C_1\). Moreover, the Cauchy-Schwarz inequality gives
\[
|g_\beta(x)-g_{\beta'}(x)|=\left|(\beta-\beta')^\top\phi(x)\right|\le\|\beta-\beta'\|_2\|\phi(x)\|_2\le\sqrt{M}\kappa_1\|\beta-\beta'\|_2.
\]
Consequently,
\[
\left|\frac{1}{g_\beta(x)^3}-\frac{1}{g_{\beta'}(x)^3}\right|\le\frac{3\sqrt{M}\kappa_1}{(\kappa_0C_1)^4}\|\beta-\beta'\|_2,
\]
and hence
\[
\|H_\beta(x)-H_{\beta'}(x)\|_{\op}\le\frac{3M^{3/2}\kappa_1^3}{(\kappa_0C_1)^4}\|\beta-\beta'\|_2\eqqcolon L_H\|\beta-\beta'\|_2.
\]
Note that \(C_H>0\) and \(L_H >0\). We are now ready to prove the uniform convergence. Using the empirical-measure notation introduced in the proof of Lemma~\ref{lem:score_ulln},
\[
P_{n,T}H_\beta=\frac{1}{n_T}\sum_{j=1}^{n_T}H_\beta(X_j^T),\qquad P_TH_\beta=\mathbb E_{P_T^X}[H_\beta(X)].
\]
Because the source term in the objective is linear in \(\beta\),
\[
\nabla^2\widehat J_{n,\lambda}(\beta)=2P_{n,T}H_\beta+\lambda I_M,\qquad \nabla^2J_\lambda(\beta)=2P_TH_\beta+\lambda I_M.
\]
The regularization terms cancel each other, so we get
\[
\nabla^2\widehat J_{n,\lambda}(\beta)-\nabla^2J_\lambda(\beta)=2(P_{n,T}-P_T)H_\beta.
\]
It is thus enough to prove
\[
\sup_{\beta\in\mathcal B_0}\|(P_{n,T}-P_T)H_\beta\|_{\op}\xrightarrow{p}0.
\]

Fix \(\varepsilon>0\) and set \(\delta=\varepsilon/(4L_H)\). Since \(\mathcal B_0\) is compact, there exist \(\beta_1,\ldots,\beta_N\in\mathcal B_0\) such that
\[
\mathcal B_0\subseteq\bigcup_{k=1}^N B(\beta_k,\delta),
\]
where \(B(\beta_k,\delta)\coloneqq\left\{\beta\in\mathbb R^M:\|\beta-\beta_k\|_2<\delta\right\}\). For each \(\beta\in\mathcal B_0\), choose \(k\) such that \(\|\beta-\beta_k\|_2\le\delta\). We can then decompose
\[
(P_{n,T}-P_T)H_\beta=(P_{n,T}-P_T)H_{\beta_k}+P_{n,T}(H_\beta-H_{\beta_k})-P_T(H_\beta-H_{\beta_k}).
\]
For any matrix-valued function \(A\), the triangle inequality for empirical averages and Jensen's inequality for expectations give
\[
\|P_{n,T}A\|_{\op}\le P_{n,T}\|A\|_{\op},\qquad \|P_TA\|_{\op}\le P_T\|A\|_{\op}.
\]
Applying these inequalities and the Lipschitz bound established above, we get
\[
\begin{aligned}
\|(P_{n,T}-P_T)H_\beta\|_{\op}
&\le\|(P_{n,T}-P_T)H_{\beta_k}\|_{\op}+P_{n,T}\|H_\beta-H_{\beta_k}\|_{\op}+P_T\|H_\beta-H_{\beta_k}\|_{\op}\\
&\le\|(P_{n,T}-P_T)H_{\beta_k}\|_{\op}+2L_H\|\beta-\beta_k\|_2\\
&\le\|(P_{n,T}-P_T)H_{\beta_k}\|_{\op}+\frac{\varepsilon}{2}.
\end{aligned}
\]
Taking the supremum over \(\beta\in\mathcal B_0\), we have
\[
\sup_{\beta\in\mathcal B_0}\|(P_{n,T}-P_T)H_\beta\|_{\op}\le\max_{1\le k\le N}\|(P_{n,T}-P_T)H_{\beta_k}\|_{\op}+\frac{\varepsilon}{2}.
\]

It remains to control the finitely many terms on the right. Let \(\|\cdot\|_F\) denote the Frobenius norm. For every \(M\times M\) matrix \(A\),
\[
\|A\|_{\op}\le\|A\|_F\le\sqrt{M}\|A\|_{\op}.
\]
For each \(k\), define
\[
\mu_{T,k}=P_TH_{\beta_k},\qquad Y_{j,k}=H_{\beta_k}(X_j^T)-\mu_{T,k}.
\]
Then \(Y_{1,k},\ldots,Y_{n_T,k}\) are independent, identically distributed, mean-zero random matrices, and
\[
(P_{n,T}-P_T)H_{\beta_k}=\frac{1}{n_T}\sum_{j=1}^{n_T}Y_{j,k}.
\]
Writing \(\langle A,B\rangle_F=\operatorname{tr}(A^\top B)\), independence and mean zero imply that \(\mathbb E[\langle Y_{j,k},Y_{\ell,k}\rangle_F]=0\) whenever \(j\neq\ell\). Therefore,
\[
\begin{aligned}
\mathbb E\left[\|(P_{n,T}-P_T)H_{\beta_k}\|_F^2\right]
&=\frac{1}{n_T^2}\sum_{j=1}^{n_T}\sum_{\ell=1}^{n_T}\mathbb E[\langle Y_{j,k},Y_{\ell,k}\rangle_F]\\
&=\frac{1}{n_T}\mathbb E[\|Y_{1,k}\|_F^2].
\end{aligned}
\]
Expanding the squared Frobenius norm and using \(\mathbb E[Y_{1,k}]=0\) gives
\[
\mathbb E[\|Y_{1,k}\|_F^2]=\mathbb E_{P_T^X}[\|H_{\beta_k}(X)\|_F^2]-\|\mu_{T,k}\|_F^2\le\mathbb E_{P_T^X}[\|H_{\beta_k}(X)\|_F^2].
\]
The uniform operator-norm bound and \(\|A\|_F^2\le M\|A\|_{\op}^2\) imply
\[
\mathbb E\left[\|(P_{n,T}-P_T)H_{\beta_k}\|_F^2\right]\le\frac{MC_H^2}{n_T}.
\]
Since the operator norm is bounded by the Frobenius norm, Markov's inequality gives
\[
\mathbb P\left(\|(P_{n,T}-P_T)H_{\beta_k}\|_{\op}>\frac{\varepsilon}{2}\right)\le\mathbb P\left(\|(P_{n,T}-P_T)H_{\beta_k}\|_F>\frac{\varepsilon}{2}\right)\le\frac{4MC_H^2}{n_T\varepsilon^2}.
\]
Using the finite cover and the union bound,
\[
\begin{aligned}
\mathbb P\left(\sup_{\beta\in\mathcal B_0}\|(P_{n,T}-P_T)H_\beta\|_{\op}>\varepsilon\right)
&\le\mathbb P\left(\max_{1\le k\le N}\|(P_{n,T}-P_T)H_{\beta_k}\|_{\op}>\frac{\varepsilon}{2}\right)\\
&\le\sum_{k=1}^N\mathbb P\left(\|(P_{n,T}-P_T)H_{\beta_k}\|_{\op}>\frac{\varepsilon}{2}\right)\\
&\le\frac{4NMC_H^2}{n_T\varepsilon^2}\longrightarrow0.
\end{aligned}
\]
Here \(N\) depends on the fixed value of \(\varepsilon\), but not on \(n_T\). Thus,
\[
\sup_{\beta\in\mathcal B_0}\|(P_{n,T}-P_T)H_\beta\|_{\op}\xrightarrow{p}0.
\]
Finally,
\[
\sup_{\beta\in\mathcal B_0}\left\|\nabla^2\widehat J_{n,\lambda}(\beta)-\nabla^2J_\lambda(\beta)\right\|_{\op}=2\sup_{\beta\in\mathcal B_0}\|(P_{n,T}-P_T)H_\beta\|_{\op}\xrightarrow{p}0.
\]
\end{proof}

\subsection{Proof of the Main Theorem}
\label{app:proof_main_thm}

\begin{proof}[Proof of Theorem~\ref{thm:asymptotics}]
The first claim~\eqref{eqn:thm-asympt-beta-consistency} follows immediately from Lemmas~\ref{lem:perturbation} and~\ref{lem:score_ulln},
\[
\|\widehat\beta_n-\beta_\lambda^\star\|_2\le\frac{1}{\lambda}\sup_{\beta\in\mathcal B_0}\|\nabla\widehat J_{n,\lambda}(\beta)-\nabla J_\lambda(\beta)\|_2\xrightarrow{p}0.
\]
For the second claim~\eqref{eqn:thm-asympt-g-consistency}, Assumption~\ref{ass:kernel} gives \(\sup_{x\in\mathcal X}\|\phi(x)\|_2\le\sqrt{M}\kappa_1\) and hence
\[
\sup_{x\in\mathcal X}|\widehat g_n(x)-g_\lambda^\star(x)|=\sup_{x\in\mathcal X}|(\widehat\beta_n-\beta_\lambda^\star)^\top\phi(x)|\le\sqrt{M}\kappa_1\|\widehat\beta_n-\beta_\lambda^\star\|_2\xrightarrow{p}0.
\]
For the third claim~\eqref{eqn:thm-asympt-w-consistency}, Lemma~\ref{lem:localization} also gives \(g_\beta(x)\le\kappa_1C_2\) uniformly over \(\beta\in\mathcal B_0\) and \(x\in\mathcal X\).
Therefore,
\begin{align*}
\sup_{x\in\mathcal X}|\widehat w_n(x)-w_\lambda^\star(x)|
&=\sup_{x\in\mathcal X}|\widehat g_n(x)-g_\lambda^\star(x)|\,|\widehat g_n(x)+g_\lambda^\star(x)| \\
&\le 2\kappa_1C_2\sup_{x\in\mathcal X}|\widehat g_n(x)-g_\lambda^\star(x)|\xrightarrow{p}0.
\end{align*}
For the fourth claim~\eqref{eqn:thm-asympt-beta-rate}, by Lemmas~\ref{lem:perturbation} and~\ref{lem:score_concentration}, we have
\[
\|\widehat\beta_n-\beta_\lambda^\star\|_2 \leq \frac{1}{\lambda} \left\| \nabla\widehat J_{n,\lambda}(\beta_\lambda^\star) - \nabla J_\lambda(\beta_\lambda^\star) \right\|_2 = O_p\left( \sqrt{1/n} \right).
\]
It remains to prove asymptotic normality under the additional assumption that \(\beta_{\lambda,m}^\star>0\) for every \(m=1,\ldots,M\).
Define
\[
b_{\min}\coloneqq\min_{1\le m\le M}\beta_{\lambda,m}^\star>0.
\]
If \(\min_m\widehat\beta_{n,m}\le b_{\min}/2\), then for some \(m\),
\[
|\widehat\beta_{n,m}-\beta_{\lambda,m}^\star|\ge\frac{b_{\min}}{2}.
\]
However, from the consistency in~\eqref{eqn:thm-asympt-beta-consistency},
\[
\begin{aligned}
\mathbb P\left(\min_{1\le m\le M}\widehat\beta_{n,m}\le\frac{b_{\min}}{2}\right)
&\le\mathbb P\left(\|\widehat\beta_n-\beta_\lambda^\star\|_\infty\ge\frac{b_{\min}}{2}\right)\\
&\le\mathbb P\left(\|\widehat\beta_n-\beta_\lambda^\star\|_2\ge\frac{b_{\min}}{2}\right)\longrightarrow0,
\end{aligned}
\]
and therefore \(\widehat\beta_n\) is an interior point of \(\mathcal C\) with probability tending to one.
The population minimizer \(\beta_\lambda^\star\) is an interior point by assumption. At an interior minimizer \(x^\star\) of a differentiable function \(F\), both \(x^\star+te_m\) and \(x^\star-te_m\) are feasible for sufficiently small \(t>0\). Minimality in the two directions implies
\[
\frac{\partial F(x^\star)}{\partial x_m}\ge0,\qquad -\frac{\partial F(x^\star)}{\partial x_m}\ge0,
\]
and therefore \(\partial F(x^\star)/\partial x_m=0\). Applying this argument to every coordinate gives
\[
\nabla J_\lambda(\beta_\lambda^\star)=0
\]
and
\[
\mathbb P\left(\nabla\widehat J_{n,\lambda}(\widehat\beta_n)=0\right)\longrightarrow1.
\]

Let
\[
d_n=\widehat\beta_n-\beta_\lambda^\star,\qquad \beta_{n,t}=\beta_\lambda^\star+t d_n,\quad t\in[0,1].
\]
Since \(\mathrm{d}\beta_{n,t}/\mathrm{d}t=d_n\), the chain rule gives
\[
\frac{\mathrm{d}}{\mathrm{d}t}\nabla\widehat J_{n,\lambda}(\beta_{n,t})=\nabla^2\widehat J_{n,\lambda}(\beta_{n,t})d_n.
\]
The fundamental theorem of calculus therefore yields
\begin{align}
\label{eq:asymp_norm_ftoc}
\nabla\widehat J_{n,\lambda}(\widehat\beta_n)-\nabla\widehat J_{n,\lambda}(\beta_\lambda^\star)=\left\{\int_0^1\nabla^2\widehat J_{n,\lambda}(\beta_{n,t})\,dt\right\}d_n.
\end{align}
Define
\[
\widehat A_n\coloneqq\int_0^1\nabla^2\widehat J_{n,\lambda}(\beta_{n,t})\,dt.
\]
By Lemma~\ref{lem:strong_convexity}, for every \(v\in\mathbb R^M\),
\[
v^\top\widehat A_nv=\int_0^1v^\top\nabla^2\widehat J_{n,\lambda}(\beta_{n,t})v\,dt\ge\lambda\|v\|_2^2.
\]
Thus, \(\widehat A_n\succeq\lambda I_M\). If \(\widehat A_n\) were singular, there would exist a nonzero \(v\) such that \(\widehat A_nv=0\), contradicting
\[
0=v^\top\widehat A_nv\ge\lambda\|v\|_2^2>0.
\]
Hence, \(\widehat A_n\) is invertible. Moreover,
\[
\lambda\|v\|_2^2\le v^\top\widehat A_nv\le\|v\|_2\|\widehat A_nv\|_2,
\]
so \(\|\widehat A_nv\|_2\ge\lambda\|v\|_2\). For any \(y\in\mathbb R^M\), set \(v=\widehat A_n^{-1}y\). The inequality \(\|\widehat A_n v\|_2\ge\lambda\|v\|_2\) then gives
\[
\|y\|_2\ge\lambda\|\widehat A_n^{-1}y\|_2,
\]
and hence
\[
\|\widehat A_n^{-1}y\|_2\le\frac{1}{\lambda}\|y\|_2.
\]
Taking the supremum over \(\|y\|_2=1\) yields
\[
\|\widehat A_n^{-1}\|_{\op}
=\sup_{\|y\|_2=1}\|\widehat A_n^{-1}y\|_2
\le\frac{1}{\lambda}.
\]
We have shown the invertibility of \(\widehat A_n\). Rearranging \eqref{eq:asymp_norm_ftoc}, we get
\[
\sqrt n\,d_n=-\widehat A_n^{-1}\sqrt n\,\nabla\widehat J_{n,\lambda}(\beta_\lambda^\star)+\widehat A_n^{-1}\sqrt n\,\nabla\widehat J_{n,\lambda}(\widehat\beta_n).   
\]
Notice that the second term is zero with probability tending to one. That is, for every \(\varepsilon>0\),
\[
\mathbb P\left(\left\|\widehat A_n^{-1}\sqrt n\,\nabla\widehat J_{n,\lambda}(\widehat\beta_n)\right\|_2>\varepsilon\right)\le\mathbb P\left(\nabla\widehat J_{n,\lambda}(\widehat\beta_n)\neq0\right)\longrightarrow0.
\]
Consequently,
\begin{align}
\label{eq:asymp_norm_linear_representation}
\sqrt n\,d_n=-\widehat A_n^{-1}\sqrt n\,\nabla\widehat J_{n,\lambda}(\beta_\lambda^\star)+o_p(1).
\end{align}

We next show that \(\widehat A_n\xrightarrow{p}A_\lambda\), where
\[
A_\lambda=\nabla^2J_\lambda(\beta_\lambda^\star).
\]
Since \(\widehat\beta_n,\beta_\lambda^\star\in\mathcal B_0\) and \(\mathcal B_0\) is convex (shown in the proof of Lemma~\ref{lem:score_regularity}), we have \(\beta_{n,t}\in\mathcal B_0\) for every \(t\in[0,1]\). Therefore,
\[
\begin{aligned}
\|\widehat A_n-A_\lambda\|_{\op}
&\le\int_0^1\left\|\nabla^2\widehat J_{n,\lambda}(\beta_{n,t})-\nabla^2J_\lambda(\beta_{n,t})\right\|_{\op}\,dt\\
&\quad+\int_0^1\left\|\nabla^2J_\lambda(\beta_{n,t})-\nabla^2J_\lambda(\beta_\lambda^\star)\right\|_{\op}\,dt.
\end{aligned}
\]
The first term is bounded by
\[
\sup_{\beta\in\mathcal B_0}\left\|\nabla^2\widehat J_{n,\lambda}(\beta)-\nabla^2J_\lambda(\beta)\right\|_{\op}\xrightarrow{p}0
\]
by Lemma~\ref{lem:hessian_ulln}. For the second term, the Lipschitz bound established in the proof of Lemma~\ref{lem:hessian_ulln} gives
\[
\begin{aligned}
\|\nabla^2J_\lambda(\beta)-\nabla^2J_\lambda(\beta')\|_{\op}
&=2\|P_T(H_\beta-H_{\beta'})\|_{\op}\\
&\le2P_T\|H_\beta-H_{\beta'}\|_{\op}\\
&\le2L_H\|\beta-\beta'\|_2.
\end{aligned}
\]
Since \(\|\beta_{n,t}-\beta_\lambda^\star\|_2=t\|d_n\|_2\),
\[
\int_0^1\left\|\nabla^2J_\lambda(\beta_{n,t})-\nabla^2J_\lambda(\beta_\lambda^\star)\right\|_{\op}\,dt\le2L_H\int_0^1t\|d_n\|_2\,dt=L_H\|d_n\|_2\xrightarrow{p}0.
\]
Hence,
\[
\widehat A_n\xrightarrow{p}A_\lambda.
\]
Lemma~\ref{lem:strong_convexity} also gives \(A_\lambda\succeq\lambda I_M\), so \(A_\lambda\) is invertible and \(\|A_\lambda^{-1}\|_{\op}\le1/\lambda\). Using the identity
\[
\widehat A_n^{-1}-A_\lambda^{-1}=\widehat A_n^{-1}(A_\lambda-\widehat A_n)A_\lambda^{-1}
\]
and the submultiplicative property of the operator norm, i.e., \(\|AB\|_\op \le \|A\|_\op \|B\|_\op\), we obtain
\[
\|\widehat A_n^{-1}-A_\lambda^{-1}\|_{\op}\le\frac{1}{\lambda^2}\|\widehat A_n-A_\lambda\|_{\op}\xrightarrow{p}0.
\]
Therefore,
\begin{align}
\label{eq:asymp_norm_A_inv_convergence}
\widehat A_n^{-1}\xrightarrow{p}A_\lambda^{-1}.
\end{align}

It remains to derive the limiting distribution of the empirical score. Define
\[
U_i=\phi(X_i^S)-\mathbb E_{P_S^X}[\phi(X)],\qquad V_j=\Phi_{\beta_\lambda^\star}(X_j^T)-\mathbb E_{P_T^X}[\Phi_{\beta_\lambda^\star}(X)].
\]
Because \(\nabla J_\lambda(\beta_\lambda^\star)=0\),
\[
\begin{aligned}
\sqrt n\,\nabla\widehat J_{n,\lambda}(\beta_\lambda^\star)
&=\sqrt n\left\{\nabla\widehat J_{n,\lambda}(\beta_\lambda^\star)-\nabla J_\lambda(\beta_\lambda^\star)\right\}\\
&=\sqrt{\frac{n}{n_S}}\frac{1}{\sqrt{n_S}}\sum_{i=1}^{n_S}U_i-\sqrt{\frac{n}{n_T}}\frac{1}{\sqrt{n_T}}\sum_{j=1}^{n_T}V_j.
\end{aligned}
\]
Assumption~\ref{ass:kernel} and Lemma~\ref{lem:score_regularity} imply
\[
\|\phi(X)\|_2\le\sqrt M\kappa_1,\qquad \|\Phi_{\beta_\lambda^\star}(X)\|_2\le C_\Phi,
\]
so \(U_i\) and \(V_j\) have finite second moments. The multivariate central limit theorem therefore gives
\[
\frac{1}{\sqrt{n_S}}\sum_{i=1}^{n_S}U_i\xrightarrow{d}Z_S,\qquad Z_S\sim\mathcal N(0,\Gamma_S),
\]
where
\[
\Gamma_S=\operatorname{Var}_{P_S^X}[\phi(X)],
\]
and
\[
\frac{1}{\sqrt{n_T}}\sum_{j=1}^{n_T}V_j\xrightarrow{d}Z_T,\qquad Z_T\sim\mathcal N(0,\Gamma_T),
\]
where
\[
\Gamma_T=\operatorname{Var}_{P_T^X}[\Phi_{\beta_\lambda^\star}(X)].
\]
The source and target samples are independent, so \(Z_S\) and \(Z_T\) are independent. Since \(n_S/n\to\rho\) and \(n_T/n\to1-\rho\),
\[
\sqrt{\frac n{n_S}}\longrightarrow\frac{1}{\sqrt\rho},\qquad \sqrt{\frac n{n_T}}\longrightarrow\frac{1}{\sqrt{1-\rho}}.
\]
Slutsky's theorem gives
\[
\sqrt n\,\nabla\widehat J_{n,\lambda}(\beta_\lambda^\star)\xrightarrow{d}\frac{1}{\sqrt\rho}Z_S-\frac{1}{\sqrt{1-\rho}}Z_T.
\]
Because \(Z_S\) and \(Z_T\) are independent centered Gaussian vectors, their linear combination is centered Gaussian with covariance
\[
\Sigma_\lambda=\frac{1}{\rho}\Gamma_S+\frac{1}{1-\rho}\Gamma_T.
\]
Since
\[
\Phi_{\beta_\lambda^\star}(X)=\frac{\phi(X)}{(g_\lambda^\star(X))^2},
\]
this covariance is
\[
\Sigma_\lambda=\frac{1}{\rho}\operatorname{Var}_{P_S^X}[\phi(X)]+\frac{1}{1-\rho}\operatorname{Var}_{P_T^X}\left[\frac{\phi(X)}{(g_\lambda^\star(X))^2}\right].
\]
Therefore,
\begin{align}
\label{eq:asymp_norm_score_clt}
\sqrt n\,\nabla\widehat J_{n,\lambda}(\beta_\lambda^\star)\xrightarrow{d}\mathcal N(0,\Sigma_\lambda).
\end{align}

Now combining \eqref{eq:asymp_norm_linear_representation}, \eqref{eq:asymp_norm_A_inv_convergence}, and \eqref{eq:asymp_norm_score_clt}, we have
\[
\sqrt n\,(\widehat\beta_n-\beta_\lambda^\star)\xrightarrow{d}-A_\lambda^{-1}Z,
\qquad Z\sim\mathcal N(0,\Sigma_\lambda).
\]
A linear transformation of a centered Gaussian vector is centered Gaussian, and its covariance is
\[
(-A_\lambda^{-1})\Sigma_\lambda(-A_\lambda^{-1})^\top=A_\lambda^{-1}\Sigma_\lambda A_\lambda^{-\top}.
\]
Because \(A_\lambda\) is a symmetric Hessian, \(A_\lambda^{-\top}=A_\lambda^{-1}\). Hence,
\[
\sqrt n\,(\widehat\beta_n-\beta_\lambda^\star)\xrightarrow{d}\mathcal N\left(0,A_\lambda^{-1}\Sigma_\lambda A_\lambda^{-1}\right).
\]
This completes the proof.
\end{proof}

\subsection{Finite-grid tuning with an independent dictionary}
\label{app:proof-finite-grid}

\begin{corollary}[Finite-grid tuning with an independent dictionary]
\label{cor:finite_grid_tuning}
Suppose the kernel centers are chosen from an auxiliary sample that is
independent of the source and target observations used for fitting. Let
\(\mathcal G\) be a finite set of bandwidth and regularization
configurations, fixed or constructed from the auxiliary sample alone, each satisfying
Assumptions~\ref{ass:kernel}--\ref{ass:fixed_model} with regularization level \(\lambda_k>0\) for every \(k\in\mathcal G\), and let
\(\widehat w_{n,k}\) and \(w_k^\star\) denote the estimator and its
population solution under configuration \(k\in\mathcal G\). Then,
conditionally on the auxiliary sample, for any data-dependent choice
\(\widehat k\in\mathcal G\),
\begin{equation}
\sup_{x\in\mathcal X}
\bigl|\widehat w_{n,\widehat k}(x)-w_{\widehat k}^\star(x)\bigr|
\le
\max_{k\in\mathcal G}\,
\sup_{x\in\mathcal X}
\bigl|\widehat w_{n,k}(x)-w_k^\star(x)\bigr|
=O_p(n^{-1/2}).
\label{eq:finite_grid_tuning_rate}
\end{equation}
\end{corollary}

Corollary~\ref{cor:finite_grid_tuning} covers selection by cross-validation followed by refitting on the fitting sample. It bounds the estimation error for the selected configuration, whose population solution may itself vary with the data; it does not assert optimal selection or post-selection asymptotic normality.

\begin{proof}
Condition on the auxiliary sample, so that the dictionary is fixed and
the fitting observations remain i.i.d.\ and independent of it. Fix
\(k\in\mathcal G\), and let \(\phi_k\) denote the feature map under the
bandwidth of configuration \(k\), with
\(B_k=\sup_{x\in\mathcal X}\|\phi_k(x)\|_2<\infty\) by
Assumption~\ref{ass:kernel}. Theorem~\ref{thm:asymptotics} gives
\(\|\widehat\beta_{n,k}-\beta_k^\star\|_2=O_p(n^{-1/2})\), and
Lemma~\ref{lem:localization} shows that \(\widehat\beta_{n,k}\) and
\(\beta_k^\star\) lie in a bounded set that does not depend on \(n\).
Since \(w_\beta(x)=\{\beta^\top\phi_k(x)\}^2\),
\[
\sup_{x\in\mathcal X}
\bigl|\widehat w_{n,k}(x)-w_k^\star(x)\bigr|
\le
B_k^2\,
\|\widehat\beta_{n,k}-\beta_k^\star\|_2
\bigl(\|\widehat\beta_{n,k}\|_2+\|\beta_k^\star\|_2\bigr)
=O_p(n^{-1/2}).
\]
Because \(\mathcal G\) is finite, the maximum of these errors over
\(k\in\mathcal G\) is also \(O_p(n^{-1/2})\) by a union bound. Finally,
\(\widehat k\in\mathcal G\), so the error at the selected configuration
is bounded by this maximum.
\end{proof}

\subsection{Target-Risk Decomposition, Approximation, and Regularization}
\label{app:approximation_regularization}

We relate the results of Section~\ref{sec:theoretical} to the clean target risk. We first bound the gap between the weighted source risk and the clean target risk for a fixed predictor, then record how the kernel class and the regularization level enter this bound through the Hellinger criterion, and finally extend the bound to a predictor fitted by weighted empirical risk minimization.

\paragraph{Target-risk decomposition.}
Let \(P_{T,\varepsilon}^X=(1-\varepsilon)P_T^X+\varepsilon Q^X\) denote the distribution of the observed target covariates, where \(Q^X\) is a contamination law and \(0\le\varepsilon<1\). Let \(w_{\lambda,\varepsilon}^\star\) be the population solution obtained by replacing \(P_T^X\) with \(P_{T,\varepsilon}^X\) in \eqref{eq:population_objective}, so that \(w_{\lambda,0}^\star=w_\lambda^\star\). For a fixed predictor \(h\), write \(\ell_h(X,Y)=\ell(h(X),Y)\) and assume \(\ell_h\in L_2(P_S)\) and the weight functions below belong to \(L_2(P_S^X)\). Since \(R_T(h)=\mathbb E_{P_S}[r(X)\ell_h(X,Y)]\) under covariate shift, the Cauchy-Schwarz and triangle inequalities give
\begin{equation}
\begin{aligned}
\bigl|\mathbb E_{P_S}[\widehat w_n(X)\ell_h(X,Y)]-R_T(h)\bigr|
&\le \|\ell_h\|_{L_2(P_S)}
\Bigl(\|\widehat w_n-w_{\lambda,\varepsilon}^\star\|_{L_2(P_S^X)}\\
&\qquad+\|w_{\lambda,\varepsilon}^\star-w_\lambda^\star\|_{L_2(P_S^X)}
+\|w_\lambda^\star-r\|_{L_2(P_S^X)}\Bigr).
\end{aligned}
\label{eq:target_risk_decomposition}
\end{equation}
Here the expectation is over a new source observation, with the fitted weights \(\widehat w_n\) held fixed. The bound separates three reasons why the weighted source risk may differ from the clean target risk: estimating the weights from a finite sample, fitting to a contaminated target distribution, and approximating the true ratio with a restricted, regularized kernel model.

Under the assumptions of Theorem~\ref{thm:asymptotics}, the first error decreases at rate \(O_p(n^{-1/2})\), with the theorem applied to the contaminated target sampling law. The second measures how contamination shifts the population solution; Proposition~\ref{prop:estimator_sensitivity} describes this shift for small point contamination, and Appendix~\ref{app:fitted_ratio_sensitivity} examines its effect on normalized fitted weights. The third measures how closely the chosen kernel model and regularization can approximate the clean ratio. The decomposition isolates this term but does not bound it; the next paragraph records how the kernel class and the regularization level enter it through the Hellinger criterion.

\paragraph{Approximation and regularization.}
By the excess-criterion identity in Remark~\ref{rem:restriction}, for \(w_\beta=g_\beta^2\),
\[
J(w_\beta)-J(r)
=
\mathbb E_{P_S^X}\!\left[
\frac{\{g_\beta(X)-\sqrt{r(X)}\}^2}{g_\beta(X)}
\right].
\]
Since \(\beta_\lambda^\star\) minimizes \(J_\lambda(\beta)=J(w_\beta)+\tfrac{\lambda}{2}\|\beta\|_2^2\) over \(\mathcal C\), for every \(\beta\in\mathcal C\),
\[
J(w_\lambda^\star)-J(r)
\le
J(w_\beta)-J(r)+\frac{\lambda}{2}\|\beta\|_2^2-\frac{\lambda}{2}\|\beta_\lambda^\star\|_2^2
\le
J(w_\beta)-J(r)+\frac{\lambda}{2}\|\beta\|_2^2,
\]
and therefore
\begin{equation}
J(w_\lambda^\star)-J(r)
\le
\inf_{\beta\in\mathcal C}
\left\{
\mathbb E_{P_S^X}\!\left[
\frac{\{g_\beta(X)-\sqrt{r(X)}\}^2}{g_\beta(X)}
\right]
+\frac{\lambda}{2}\|\beta\|_2^2
\right\}.
\label{eq:oracle_inequality}
\end{equation}
The excess population criterion of the regularized solution is thus controlled by the best weighted approximation of \(\sqrt r\) within the kernel class plus a regularization contribution. This transfers to the \(L_2\) term in~\eqref{eq:target_risk_decomposition} because \((w-r)^2=\{(g-\sqrt r)^2/g\}\,g\,(g+\sqrt r)^2\) for \(w=g^2\): when \(g_\lambda^\star\) and \(r\) are bounded, as under Assumption~\ref{ass:kernel} and Lemma~\ref{lem:localization} on a compact domain with a bounded ratio,
\[
\|w_\lambda^\star-r\|_{L_2(P_S^X)}^2
\le
\sup_{x\in\mathcal X}g_\lambda^\star(x)\,
\sup_{x\in\mathcal X}\bigl\{g_\lambda^\star(x)+\sqrt{r(x)}\bigr\}^2\,
\bigl\{J(w_\lambda^\star)-J(r)\bigr\}.
\]
Turning \eqref{eq:oracle_inequality} into a rate in \(M\) and \(\lambda\) requires approximation assumptions on the kernel class and the true ratio that we do not impose.

\paragraph{A learned predictor.}
Inequality~\eqref{eq:target_risk_decomposition} holds for a fixed predictor. Let \(\mathcal H\) be a class of predictors and let
\[
\widehat h\in\arg\min_{h\in\mathcal H}P_{n,S}\{\widehat w_n\ell_h\},
\qquad
h_{\mathcal H}^\star\in\arg\min_{h\in\mathcal H}R_T(h),
\]
where \(P_{n,S}\) denotes the empirical measure of the labeled source sample and \(\widehat w_n\) is estimated from the possibly contaminated target sample. Adding and subtracting \(P_{n,S}\{\widehat w_n\ell_{\widehat h}\}\) and \(P_{n,S}\{\widehat w_n\ell_{h_{\mathcal H}^\star}\}\), and using that \(P_{n,S}\{\widehat w_n\ell_{\widehat h}\}\le P_{n,S}\{\widehat w_n\ell_{h_{\mathcal H}^\star}\}\) by the definition of \(\widehat h\), we obtain
\[
\begin{aligned}
R_T(\widehat h)-R_T(h_{\mathcal H}^\star)
&\le
2\sup_{h\in\mathcal H}
\bigl|P_{n,S}\{\widehat w_n\ell_h\}-R_T(h)\bigr| \\
&\le
2\sup_{h\in\mathcal H}
\bigl|(P_{n,S}-P_S)\{\widehat w_n\ell_h\}\bigr|
+
2\sup_{h\in\mathcal H}
\bigl|P_S\{(\widehat w_n-r)\ell_h\}\bigr|.
\end{aligned}
\]
If \(\sup_{h\in\mathcal H}\|\ell_h\|_{L_2(P_S)}\le L_{\mathcal H}\), the Cauchy-Schwarz inequality bounds the second term by \(2L_{\mathcal H}\|\widehat w_n-r\|_{L_2(P_S^X)}\), which decomposes into estimation, contamination, and approximation--regularization components exactly as in~\eqref{eq:target_risk_decomposition}. The first term is an empirical-process term in which the fitted weights, which are themselves computed from the source observations, are evaluated against the source empirical measure. Obtaining a rate for it requires complexity assumptions on \(\mathcal H\) and a treatment of this dependence, for example through sample splitting or cross-fitting, which we leave to future work.

\section{Local-Contamination Sensitivity and Proof of Proposition~\ref{prop:estimator_sensitivity}} \label{app:proof-sensitivity}

Throughout this section, we use the square-root parameterization from Section~\ref{sec:hellingeriep},
\[ g_\beta(x)=\beta^\top\phi(x), \qquad w_\beta(x)=g_\beta(x)^2. \]

We derive the local-contamination sensitivity of HellingerIEP, KLIEP, and uLSIF separately, since KLIEP requires a KKT argument due to its source-normalization constraint.
\begin{proof}
\medskip
\noindent\textbf{HellingerIEP.}

For HellingerIEP, define the uncontaminated population criterion
\[
Q_{H,\lambda}(\beta;P_S,P_T)
=
\mathbb E_{P_S}[g_\beta(X)]
+
\mathbb E_{P_T}[g_\beta(X)^{-1}]
+
\frac{\lambda}{2}\|\beta\|_2^2,
\]
and let \(\beta_{H,\lambda}^\star\) denote the interior population minimizer appearing in the proposition.

Under point-mass contamination
\[
P_{T,\varepsilon,z}^X
=
(1-\varepsilon)P_T^X+\varepsilon\Delta_z,
\]
the corresponding contaminated criterion is
\[
Q_{H,\lambda,\varepsilon,z}(\beta)
=
\mathbb E_{P_S}[g_\beta(X)]
+
(1-\varepsilon)\mathbb E_{P_T}[g_\beta(X)^{-1}]
+
\varepsilon g_\beta(z)^{-1}
+
\frac{\lambda}{2}\|\beta\|_2^2.
\]
Thus \(Q_{H,\lambda,0,z}=Q_{H,\lambda}\), and contamination affects only the target part of the criterion.

Let
\[
\Psi_H(\beta,\varepsilon,z)
:=
\nabla_\beta Q_{H,\lambda,\varepsilon,z}(\beta)
\]
denote the population score. Since \(g_\beta(x)=\beta^\top\phi(x)\),
\[
\nabla_\beta g_\beta(x)^{-1}
=
-\frac{\phi(x)}{g_\beta(x)^2},
\]
and hence
\[
\Psi_H(\beta,\varepsilon,z)
=
\mathbb E_{P_S}[\phi(X)]
-
(1-\varepsilon)
\mathbb E_{P_T}\!\left[
\frac{\phi(X)}{g_\beta(X)^2}
\right]
-
\varepsilon
\frac{\phi(z)}{g_\beta(z)^2}
+
\lambda\beta.
\]
Because \(\beta_{H,\lambda}^\star\) is an interior minimizer of \(Q_{H,\lambda}\), its first-order condition is
\[
\Psi_H(\beta_{H,\lambda}^\star,0,z)=0.
\]
Moreover,
\[
A_{H,\lambda}
=
\nabla_\beta^2
Q_{H,\lambda}
(\beta_{H,\lambda}^\star;P_S,P_T)
=
2\mathbb E_{P_T}
\left[
\frac{\phi(X)\phi(X)^\top}
{g_{\beta_{H,\lambda}^\star}(X)^3}
\right]
+
\lambda I_M,
\]
where the source term contributes no Hessian because \(g_\beta\) is linear in \(\beta\).

We first establish that the stationary point \(\beta_{H,\lambda}^\star\) continues to a unique interior minimizer under sufficiently small contamination. On the feasible region where \(g_\beta>0\), the Hessian of the contaminated criterion is
\[
\nabla_\beta^2 Q_{H,\lambda,\varepsilon,z}(\beta)
=
2(1-\varepsilon)
\mathbb E_{P_T}\!\left[
\frac{\phi(X)\phi(X)^\top}{g_\beta(X)^3}
\right]
+
2\varepsilon
\frac{\phi(z)\phi(z)^\top}{g_\beta(z)^3}
+
\lambda I_M.
\]
For \(\varepsilon\in[0,1]\), each term is positive semidefinite, so \(Q_{H,\lambda,\varepsilon,z}\) is convex on this region. If \(\lambda>0\), then \(A_{H,\lambda}\succ0\) immediately. If \(\lambda=0\), then \(A_{H,0}\succeq0\), and the assumed nonsingularity of \(A_{H,0}\) implies \(A_{H,0}\succ0\). Thus, in either case,
\[
A_{H,\lambda}\succ0.
\]
By the assumed twice continuous differentiability of the uncontaminated criterion, its score is continuously differentiable in \(\beta\) near \(\beta_{H,\lambda}^\star\). The condition \(g_{\beta_{H,\lambda}^\star}(z)>0\), together with continuity of \(g_\beta(z)\), implies that \(g_\beta(z)^{-1}\) is smooth in a sufficiently small neighborhood of \(\beta_{H,\lambda}^\star\). Moreover,
\[
\Psi_H(\beta,\varepsilon,z)
=
\Psi_H(\beta,0,z)
+
\varepsilon
\left\{
\mathbb E_{P_T}\!\left[
\frac{\phi(X)}{g_\beta(X)^2}
\right]
-
\frac{\phi(z)}{g_\beta(z)^2}
\right\},
\]
so \(\Psi_H(\beta,\varepsilon,z)\) is continuously differentiable jointly in \((\beta,\varepsilon)\) near \((\beta_{H,\lambda}^\star,0)\).

To apply the implicit function theorem, extend the algebraic expression for \(\Psi_H\) to \(\varepsilon\) in an open neighborhood of zero. This is well defined because the score depends affinely on \(\varepsilon\). At \((\beta_{H,\lambda}^\star,0)\),
\[
\Psi_H(\beta_{H,\lambda}^\star,0,z)=0,
\qquad
\nabla_\beta\Psi_H(\beta_{H,\lambda}^\star,0,z)
=
A_{H,\lambda},
\]
and \(A_{H,\lambda}\) is nonsingular. The implicit function theorem therefore yields a neighborhood of zero and a unique continuously differentiable function
\[
\varepsilon
\longmapsto
\widetilde\beta_{H,\lambda}(\varepsilon)
\]
satisfying
\[
\widetilde\beta_{H,\lambda}(0)
=
\beta_{H,\lambda}^\star,
\qquad
\Psi_H(\widetilde\beta_{H,\lambda}(\varepsilon),\varepsilon,z)
=
0.
\]

Because \(\beta_{H,\lambda}^\star\) is interior and
\(\widetilde\beta_{H,\lambda}(\varepsilon)\to\beta_{H,\lambda}^\star\)
as \(\varepsilon\to0\), the stationary points remain interior for all sufficiently small \(\varepsilon\). Continuity of the Hessian together with \(A_{H,\lambda}\succ0\) further implies
\[
\nabla_\beta^2 Q_{H,\lambda,\varepsilon,z}
\bigl(\widetilde\beta_{H,\lambda}(\varepsilon)\bigr)
\succ0
\]
for all sufficiently small \(\varepsilon\). Thus
\(\widetilde\beta_{H,\lambda}(\varepsilon)\) is a strict local minimizer.

Now restrict to sufficiently small \(\varepsilon\ge0\). Since
\(Q_{H,\lambda,\varepsilon,z}\) is convex, this interior stationary point is also a global minimizer. It is unique: if there were another distinct global minimizer, convexity would imply that every point on the line segment joining the two minimizers is also a minimizer, contradicting strict local minimality of \(\widetilde\beta_{H,\lambda}(\varepsilon)\). We may therefore define
\[
\beta_{H,\lambda,\varepsilon}^\star
:=
\widetilde\beta_{H,\lambda}(\varepsilon).
\]
This proves that, for all sufficiently small \(\varepsilon\ge0\), the contaminated criterion has a unique interior minimizer and that
\(\varepsilon\mapsto\beta_{H,\lambda,\varepsilon}^\star\)
is differentiable at zero.

It remains to compute the derivative of
\(\beta_{H,\lambda,\varepsilon}^\star\) at \(\varepsilon=0\). Since
\[
\Psi_H(\beta_{H,\lambda,\varepsilon}^\star,\varepsilon,z)=0,
\]
the chain rule gives
\[
0
=
D_\beta\Psi_H(\beta_{H,\lambda,\varepsilon}^\star,\varepsilon,z)
\frac{d}{d\varepsilon}
\beta_{H,\lambda,\varepsilon}^\star
+
\partial_\varepsilon
\Psi_H(\beta_{H,\lambda,\varepsilon}^\star,\varepsilon,z).
\]
Evaluating at \(\varepsilon=0\) gives
\[
0
=
A_{H,\lambda}
\left.
\frac{d}{d\varepsilon}
\beta_{H,\lambda,\varepsilon}^\star
\right|_{\varepsilon=0}
+
\left.
\partial_\varepsilon
\Psi_H(\beta_{H,\lambda}^\star,\varepsilon,z)
\right|_{\varepsilon=0}.
\]

With \(\beta\) held fixed,
\[
\partial_\varepsilon\Psi_H(\beta,\varepsilon,z)
=
\mathbb E_{P_T}\!\left[
\frac{\phi(X)}{g_\beta(X)^2}
\right]
-
\frac{\phi(z)}{g_\beta(z)^2}.
\]
Define
\[
\psi_H(x;\beta)
:=
-\frac{\phi(x)}{g_\beta(x)^2}
=
-\frac{\phi(x)}{w_\beta(x)}.
\]
Then
\[
\left.
\partial_\varepsilon
\Psi_H(\beta_{H,\lambda}^\star,\varepsilon,z)
\right|_{\varepsilon=0}
=
\psi_H(z;\beta_{H,\lambda}^\star)
-
\mathbb E_{P_T}
\left[
\psi_H(X;\beta_{H,\lambda}^\star)
\right].
\]
Therefore,
\[
\left.
\frac{d}{d\varepsilon}
\beta_{H,\lambda,\varepsilon}^\star
\right|_{\varepsilon=0}
=
-
A_{H,\lambda}^{-1}
\left\{
\psi_H(z;\beta_{H,\lambda}^\star)
-
\mathbb E_{P_T}
\left[
\psi_H(X;\beta_{H,\lambda}^\star)
\right]
\right\}.
\]

Finally, since
\[
w_\beta(x)=g_\beta(x)^2
=
\{\beta^\top\phi(x)\}^2,
\]
we have
\[
\nabla_\beta w_\beta(x)
=
2g_\beta(x)\phi(x).
\]
A final application of the chain rule therefore gives
\[
\left.
\frac{d}{d\varepsilon}
w_{\beta_{H,\lambda,\varepsilon}^\star}(x)
\right|_{\varepsilon=0}
=
2g_{\beta_{H,\lambda}^\star}(x)
\phi(x)^\top
\left.
\frac{d}{d\varepsilon}
\beta_{H,\lambda,\varepsilon}^\star
\right|_{\varepsilon=0},
\]
as claimed.

\medskip
\noindent\textbf{KLIEP.}

For KLIEP, we retain the same square-root parameterization \(w_\beta=g_\beta^2\) so that the target score contributions can be compared under a common parameterization. The population objective is
\[
Q_K(\beta;P_T)
=
-\mathbb E_{P_T}[\log w_\beta(X)],
\]
subject to the normalization constraint
\[
c_K(\beta;P_S)
:=
\mathbb E_{P_S}[w_\beta(X)]-1
=
0.
\]
Let \(\beta_K^\star\) denote an uncontaminated constrained minimizer, and assume that \(\beta_{K,m}^\star>0\) for every \(m=1,\ldots,M\), so the coefficient nonnegativity constraints are locally inactive. Let \(\eta_K^\star\) denote the Lagrange multiplier associated with the normalization constraint. The corresponding Lagrangian is
\[
\mathcal L_K(\beta,\eta;P_S,P_T)=Q_K(\beta;P_T)+\eta\,c_K(\beta;P_S).
\]

Under target contamination,
\[
P_{T,\varepsilon,z}
=
(1-\varepsilon)P_T+\varepsilon\Delta_z,
\]
the objective becomes
\[
Q_{K,\varepsilon,z}(\beta)
=
-(1-\varepsilon)\mathbb E_{P_T}[\log w_\beta(X)]
-
\varepsilon\log w_\beta(z),
\]
while the normalization constraint is unchanged because it depends only on \(P_S\).

We first identify the contribution of a single target observation to the coefficient score. Since \(w_\beta(x)=g_\beta(x)^2\) and \(g_\beta(x)>0\),
\[
-\log w_\beta(x)
=
-2\log g_\beta(x),
\]
and therefore
\[
\psi_K(x;\beta)
:=
\nabla_\beta\{-\log w_\beta(x)\}
=
-\frac{2\phi(x)}{g_\beta(x)}
=
-\frac{2\phi(x)}{\sqrt{w_\beta(x)}}.
\]
Thus the target part of the contaminated objective gradient is
\[
(1-\varepsilon)\mathbb E_{P_T}[\psi_K(X;\beta)]
+
\varepsilon\psi_K(z;\beta).
\]

Because KLIEP is constrained, its local sensitivity is obtained by differentiating both the stationarity and normalization equations. Define the KKT map
\[
F_K(\beta,\eta,\varepsilon,z)
:=
\begin{pmatrix}
\nabla_\beta \mathcal L_K(\beta,\eta;P_S,P_{T,\varepsilon,z})\\
c_K(\beta;P_S)
\end{pmatrix}.
\]
At the uncontaminated solution,
\[
F_K(\beta_K^\star,\eta_K^\star,0,z)=0.
\]
Let
\[
H_K
:=
\nabla_{\beta\beta}^2
\mathcal L_K(\beta_K^\star,\eta_K^\star;P_S,P_T),
\qquad
a_K
:=
\nabla_\beta c_K(\beta_K^\star;P_S).
\]
Direct differentiation gives
\[
H_K
=
2\mathbb E_{P_T}\!\left[
\frac{\phi(X)\phi(X)^\top}{g_{\beta_K^\star}(X)^2}
\right]
+
2\eta_K^\star
\mathbb E_{P_S}[\phi(X)\phi(X)^\top],
\]
and
\[
a_K
=
2\mathbb E_{P_S}
[g_{\beta_K^\star}(X)\phi(X)].
\]
Hence the Jacobian of the KKT map with respect to \((\beta,\eta)\) is
\[
\mathcal K_K
=
\begin{pmatrix}
H_K & a_K\\
a_K^\top & 0
\end{pmatrix}.
\]

Under the usual local regularity conditions for the constrained problem, including nonsingularity of \(\mathcal K_K\), the implicit function theorem gives a differentiable local solution branch
\[
\varepsilon
\longmapsto
\bigl(
\widetilde\beta_K(\varepsilon),
\widetilde\eta_K(\varepsilon)
\bigr)
\]
through \((\beta_K^\star,\eta_K^\star)\). Under the constrained second-order sufficient condition, the coefficient component remains a strict constrained local minimizer for sufficiently small \(\varepsilon\). We denote this local continuation by \(\beta_{K,\varepsilon}^\star\), with associated multiplier \(\eta_{K,\varepsilon}^\star\).

The KKT equations satisfy
\[
F_K(\beta_{K,\varepsilon}^\star,\eta_{K,\varepsilon}^\star,\varepsilon,z)=0.
\]
Differentiating with respect to \(\varepsilon\) at zero gives
\[
\mathcal K_K
\begin{pmatrix}
\left.\dfrac{d}{d\varepsilon}\beta_{K,\varepsilon}^\star\right|_{\varepsilon=0}\\[2mm]
\left.\dfrac{d}{d\varepsilon}\eta_{K,\varepsilon}^\star\right|_{\varepsilon=0}
\end{pmatrix}
+
\begin{pmatrix}
\psi_K(z;\beta_K^\star)
-
\mathbb E_{P_T}[\psi_K(X;\beta_K^\star)]\\
0
\end{pmatrix}
=
0.
\]
The zero in the second component appears because the normalization constraint depends only on \(P_S\) and therefore has no direct dependence on \(\varepsilon\). Since \(\mathcal K_K\) is nonsingular,
\[
\begin{pmatrix}
\left.\dfrac{d}{d\varepsilon}\beta_{K,\varepsilon}^\star\right|_{\varepsilon=0}\\[2mm]
\left.\dfrac{d}{d\varepsilon}\eta_{K,\varepsilon}^\star\right|_{\varepsilon=0}
\end{pmatrix}
=
-\mathcal K_K^{-1}
\begin{pmatrix}
\psi_K(z;\beta_K^\star)
-
\mathbb E_{P_T}[\psi_K(X;\beta_K^\star)]\\
0
\end{pmatrix}.
\]
Thus the target-contamination term entering the KLIEP sensitivity is governed by
\[
\psi_K(x;\beta)
=
-\frac{2\phi(x)}{\sqrt{w_\beta(x)}}.
\]

\medskip
\noindent\textbf{uLSIF.}

For uLSIF, we again use the common parameterization \(w_\beta=g_\beta^2\). Its uncontaminated population criterion is
\[
Q_{U,0}(\beta)
:=
Q_U(\beta;P_S,P_T)
=
\frac12\mathbb E_{P_S}[w_\beta(X)^2]
-
\mathbb E_{P_T}[w_\beta(X)].
\]
Under target contamination, the criterion becomes
\[
Q_{U,\varepsilon,z}(\beta)
=
\frac12\mathbb E_{P_S}[w_\beta(X)^2]
-
(1-\varepsilon)\mathbb E_{P_T}[w_\beta(X)]
-
\varepsilon w_\beta(z).
\]

Let \(\beta_U^\star\) be an interior local minimizer of the uncontaminated criterion and write
\[
A_U
:=
\nabla_\beta^2 Q_{U,0}(\beta_U^\star).
\]
For the corresponding local sensitivity calculation, suppose \(A_U\) is nonsingular.

The contribution of a single target observation is simply \(-w_\beta(x)=-g_\beta(x)^2\). Therefore
\[
\psi_U(x;\beta)
:=
\nabla_\beta\{-w_\beta(x)\}
=
-2g_\beta(x)\phi(x)
=
-2\sqrt{w_\beta(x)}\,\phi(x).
\]
The population score is consequently
\[
\Psi_U(\beta,\varepsilon,z)
:=
\nabla_\beta Q_{U,\varepsilon,z}(\beta)
=
2\mathbb E_{P_S}[g_\beta(X)^3\phi(X)]
+
(1-\varepsilon)\mathbb E_{P_T}[\psi_U(X;\beta)]
+
\varepsilon\psi_U(z;\beta).
\]
At the uncontaminated minimizer,
\[
\Psi_U(\beta_U^\star,0,z)=0,
\]
and direct differentiation gives
\[
A_U
=
6\mathbb E_{P_S}
[g_{\beta_U^\star}(X)^2\phi(X)\phi(X)^\top]
-
2\mathbb E_{P_T}
[\phi(X)\phi(X)^\top].
\]

Since \(\beta_U^\star\) is a local minimizer, its Hessian is positive semidefinite; together with the assumed nonsingularity of \(A_U\), this gives \(A_U\succ0\). The score is continuously differentiable near \((\beta_U^\star,0)\), so the implicit function theorem yields a differentiable local stationary branch through \(\beta_U^\star\). By continuity of the Hessian, this branch remains a strict local minimizer for sufficiently small \(\varepsilon\). Denote it by \(\beta_{U,\varepsilon}^\star\).

Its first-order condition is
\[
\Psi_U(\beta_{U,\varepsilon}^\star,\varepsilon,z)=0.
\]
Differentiating with respect to \(\varepsilon\) at zero gives
\[
0
=
A_U
\left.
\frac{d}{d\varepsilon}
\beta_{U,\varepsilon}^\star
\right|_{\varepsilon=0}
+
\left.
\partial_\varepsilon
\Psi_U(\beta_U^\star,\varepsilon,z)
\right|_{\varepsilon=0}.
\]
Since only the target distribution depends directly on \(\varepsilon\),
\[
\left.
\partial_\varepsilon
\Psi_U(\beta_U^\star,\varepsilon,z)
\right|_{\varepsilon=0}
=
\psi_U(z;\beta_U^\star)
-
\mathbb E_{P_T}
[\psi_U(X;\beta_U^\star)].
\]
Therefore
\[
\left.
\frac{d}{d\varepsilon}
\beta_{U,\varepsilon}^\star
\right|_{\varepsilon=0}
=
-A_U^{-1}
\left\{
\psi_U(z;\beta_U^\star)
-
\mathbb E_{P_T}
[\psi_U(X;\beta_U^\star)]
\right\}.
\]
In particular, the target score contribution entering the uLSIF sensitivity is
\[
\psi_U(x;\beta)
=
-2\sqrt{w_\beta(x)}\,\phi(x),
\]
as claimed.
\end{proof}

\section{Additional Density-Ratio Estimator Formulations}
\label{app:additional_estimators}

For completeness, we briefly describe two additional estimators included in the appendix experiments: a direct parameterization of the Hellinger objective and an estimator based on the negative exponential divergence.

\paragraph{Direct-HellingerIEP.} The HellingerIEP formulation in Section~\ref{sec:hellingeriep} parameterizes the square root of the density ratio, i.e., \(g(x)=\sqrt{w(x)}\), which yields a convex objective in the kernel coefficients. As an ablation, we also consider a direct parameterization
\begin{align*}
w_{\beta}(x) = \sum_{m=1}^M \beta_m K(x,c_m), \qquad \beta_m \ge0.
\end{align*}
Substituting this representation directly into the Hellinger criterion gives
\begin{align*}
\widehat J_{\mathrm{DH}}(\beta) = \frac{1}{n_S}\sum_{i=1}^{n_S} \sqrt{w_{\beta}(X_i^S)} + \frac{1}{n_T}\sum_{j=1}^{n_T} \frac{1}{\sqrt{w_{\beta}(X_j^T)}} + \frac{\lambda}{2}\|\beta\|_2^2.
\end{align*}
We refer to the resulting estimator as Direct-HellingerIEP. It uses the same Hellinger population criterion as HellingerIEP but removes the square-root parameterization. Consequently, the optimization problem is generally nonconvex.

\paragraph{Negative-Exponential-Divergence IEP (NEDIEP).}
\label{app:nediep_def}
We also consider an alternative estimator based on the negative exponential divergence \citep{basu1997minimum}. We define the population criterion
\begin{align*}
J_{\mathrm{NE}}(w) = \mathbb E_{P_T}\left[e^{1-w(X)}\right] - \mathbb E_{P_S}\left[(1+w(X))e^{1-w(X)}\right].
\end{align*}
Since \(p_T(x)=r(x)p_S(x)\), the pointwise integrand is
\begin{align*}
\{r(x)-1-w(x)\}e^{1-w(x)},
\end{align*}
whose derivative with respect to \(w(x)\) is
\begin{align*}
\{w(x)-r(x)\}e^{1-w(x)}.
\end{align*}
Thus the population criterion is minimized at \(w(x)=r(x)\). Using the same nonnegative kernel model
\begin{align*}
w_{\beta}(x) = \sum_{m=1}^M \beta_m K(x,c_m), \qquad \beta_m\ge0,
\end{align*}
the empirical objective becomes
\begin{align*}
\widehat J_{\mathrm{NE}}(\beta) = \frac{1}{n_T}\sum_{j=1}^{n_T} e^{1-w_{\beta}(X_j^T)} - \frac{1}{n_S}\sum_{i=1}^{n_S} \left(1+w_{\beta}(X_i^S)\right) e^{1-w_{\beta}(X_i^S)}.
\end{align*}
We refer to the resulting estimator as the Negative-Exponential-Divergence Importance Estimation Procedure (NEDIEP). Like Direct-HellingerIEP, its empirical optimization problem is generally nonconvex, and we include it as an additional comparison.

A useful property of this criterion is that its change under finite contamination is uniformly bounded. For every \(u\ge0\),
\begin{align*}
0<e^{1-u}\le e,
\qquad
0<(1+u)e^{1-u}\le e.
\end{align*}
Consider contaminated source and target distributions
\begin{align*}
P_{S,\varepsilon_S}^X
&=(1-\varepsilon_S)P_S^X+\varepsilon_S Q_S^X,\\
P_{T,\varepsilon_T}^X
&=(1-\varepsilon_T)P_T^X+\varepsilon_T Q_T^X,
\end{align*}
where \(Q_S^X\) and \(Q_T^X\) are arbitrary probability distributions on the covariate space. Let \(J_{\mathrm{NE},\varepsilon}\) denote the criterion obtained by replacing \(P_S^X\) and \(P_T^X\) with these contaminated distributions, and write \(J_{\mathrm{NE},0}=J_{\mathrm{NE}}\). Because each observation-level term takes values in an interval of length at most \(e\), any class \(\mathcal W\) of nonnegative functions satisfies
\begin{align*}
\sup_{w\in\mathcal W}
\left|
J_{\mathrm{NE},\varepsilon}(w)
-
J_{\mathrm{NE},0}(w)
\right|
\le
e(\varepsilon_S+\varepsilon_T).
\end{align*}
This bound holds uniformly over \(w\in\mathcal W\) and the contaminating distributions \(Q_S^X\) and \(Q_T^X\). In contrast, the observation-level terms \(\sqrt{w}\) and \(w^{-1/2}\) in the dual Hellinger criterion are unbounded over \(w>0\). However, the bound establishes stability of the negative-exponential criterion under contamination and does not imply a bounded influence function for the resulting estimator.

\section{Additional Downstream Prediction Performance Results}
\label{app:more_downstream}

\subsection{Binary Classification}

\begin{figure}[!htbp]
    \centering
    \begin{subfigure}{0.32\textwidth}
      \centering
      \includegraphics[trim={0 0 0 0}, clip, width=4.4cm]{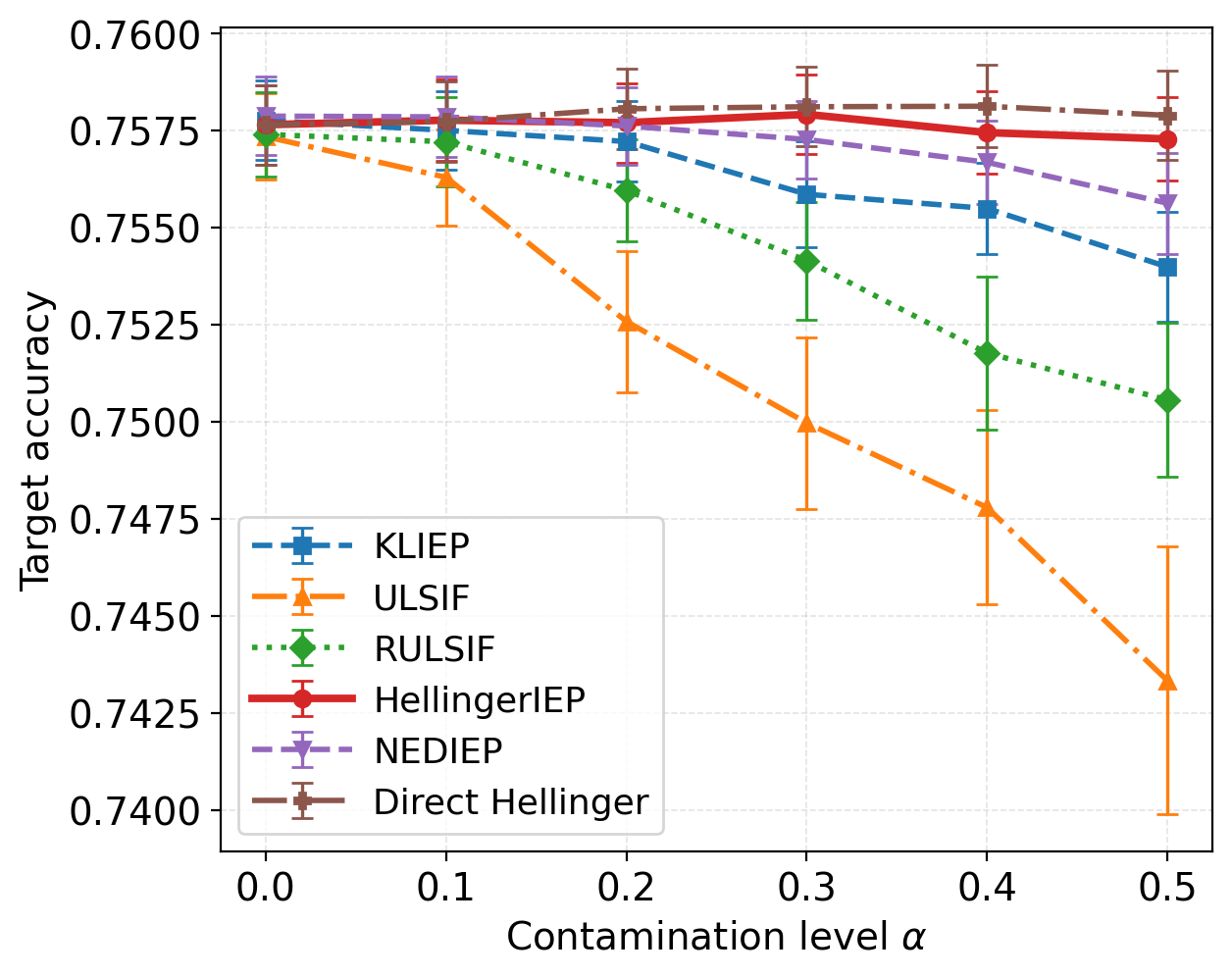}
      \caption{\(d=1\)}
    \end{subfigure}
    \begin{subfigure}{0.32\textwidth}
      \centering
      \includegraphics[trim={0 0 0 0}, clip, width=4.4cm]{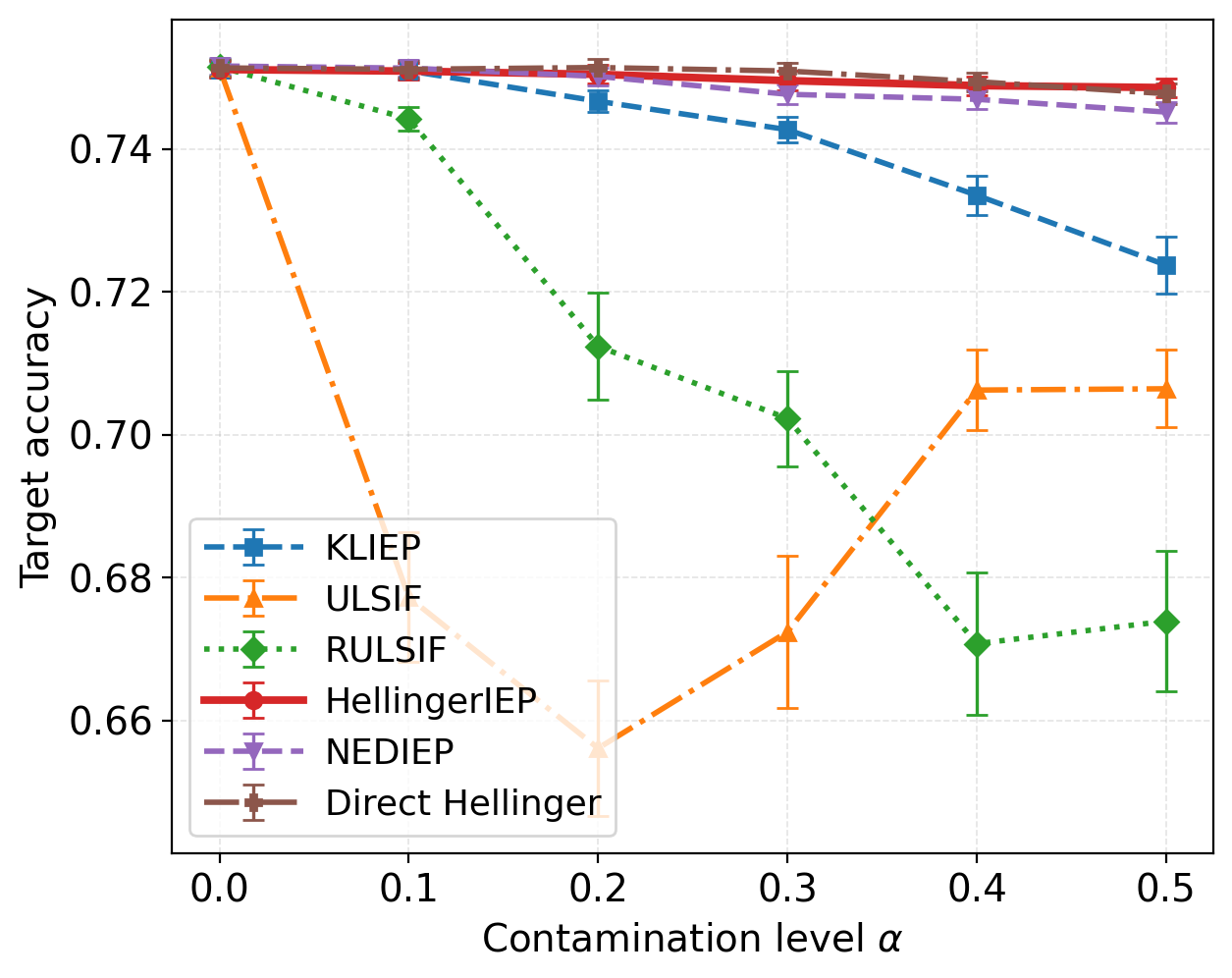}
      \caption{\(d=5\)}
    \end{subfigure}
    \begin{subfigure}{0.32\textwidth}
      \centering
      \includegraphics[trim={0 0 0 0}, clip, width=4.4cm]{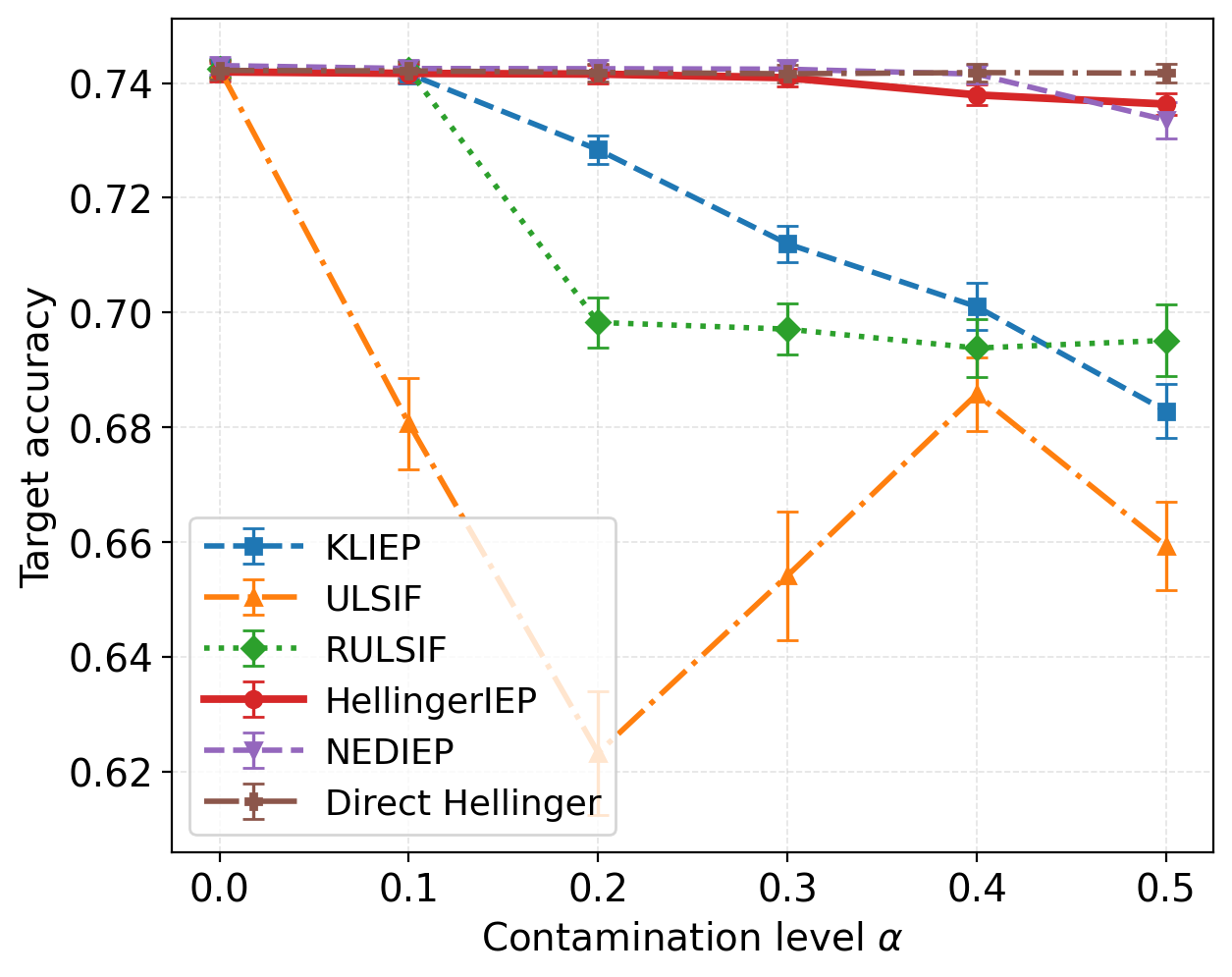}
      \caption{\(d=10\)}
    \end{subfigure}
    \caption{Target classification accuracy under contaminated covariate shift for \(d\in\{1,5,10\}\), comparing HellingerIEP, KLIEP, uLSIF, RuLSIF, NEDIEP, and Direct-HellingerIEP. Points denote Monte Carlo means and error bars denote standard errors over 50 replicates. Higher values indicate better predictive performance.}
    \label{fig:downstream_clf_allmethods}
\end{figure}

We supplement the binary classification results in Section~\ref{sec:experiments} by including NEDIEP and Direct-HellingerIEP in the comparison, while keeping the experimental setup unchanged. Figure~\ref{fig:downstream_clf_allmethods} reports the results. HellingerIEP, Direct-HellingerIEP, and NEDIEP remain comparatively stable as the contamination level increases and achieve stronger predictive performance than KLIEP, uLSIF and RuLSIF.

\subsection{Regression}
\label{app:downstream_reg}

For the regression experiment, we use the same source-target covariate distributions as in the classification experiment, with only the first coordinate exhibiting covariate shift. Specifically,
\begin{align*}
X_1^S \sim \frac{1}{2}\mathcal{N}(2,4) + \frac{1}{2}\mathcal{N}(-2,4), \qquad X_1^T \sim \frac{1}{2}\mathcal{N}(1,2) + \frac{1}{2}\mathcal{N}(-1,2),
\end{align*}
while, for \(j=2,\ldots,d\),
\begin{align*}
X_j^S,X_j^T \stackrel{\mathrm{i.i.d.}}{\sim} \mathcal{N}(0,1).
\end{align*}
The response is generated in both domains according to
\begin{align*}
Y = 1.5X_1+\varepsilon, \qquad \varepsilon\sim\mathcal{N}(0,1), \qquad \varepsilon \perp \!\!\! \perp X, 
\end{align*}
so that only the first coordinate is predictive and the conditional distribution \(P(Y\mid X)\) is identical across the source and target domains.

For each replicate, we generate \(n_S=300\) labeled source observations, \(n_T=300\) unlabeled target observations, and an independent clean target test set of size \(3000\). For each contamination level \(\alpha\in\{0,0.1,\ldots,0.5\}\), an \(\alpha\)-fraction of the unlabeled target covariate vectors is replaced by draws from \(\mathcal{N}(0,0.001^2 I_d)\). The contaminated target sample is used only for estimating the importance weights.

We compare KLIEP, uLSIF, RuLSIF, HellingerIEP, Direct-HellingerIEP, and NEDIEP, with tunable hyperparameters for all methods selected by cross-validation. For each method, a weighted linear regression model is fitted to the labeled source sample using the estimated importance weights, and predictive performance is measured by RMSE on the clean target test set. Each configuration is repeated over 50 independent Monte Carlo replicates.

\begin{figure}[!htbp]
    \centering
    \begin{subfigure}{0.32\textwidth}
      \centering
      \includegraphics[trim={0 0 0 0}, clip, width=4.4cm]{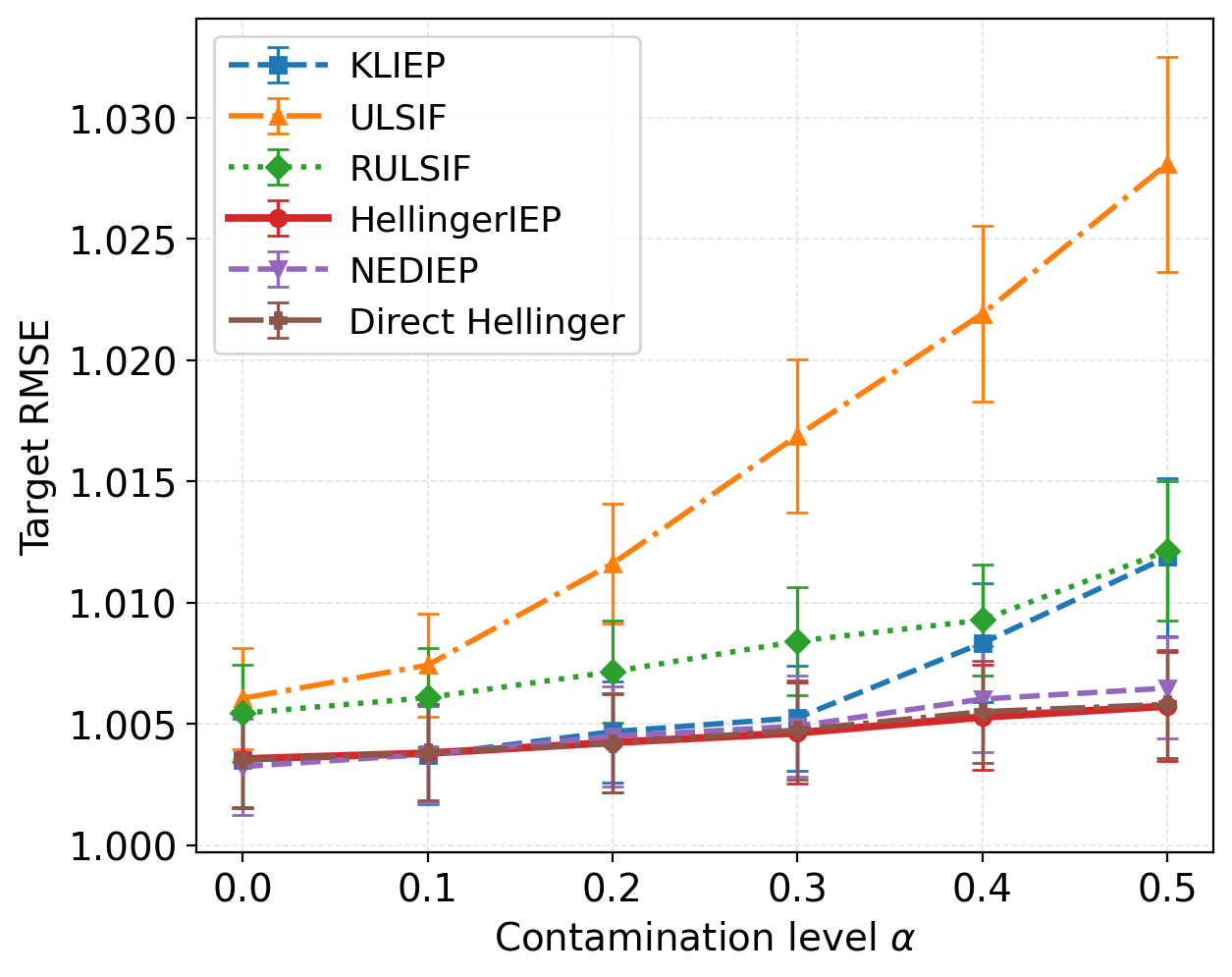}
      \caption{\(d=1\)}
    \end{subfigure}
    \begin{subfigure}{0.32\textwidth}
      \centering
      \includegraphics[trim={0 0 0 0}, clip, width=4.4cm]{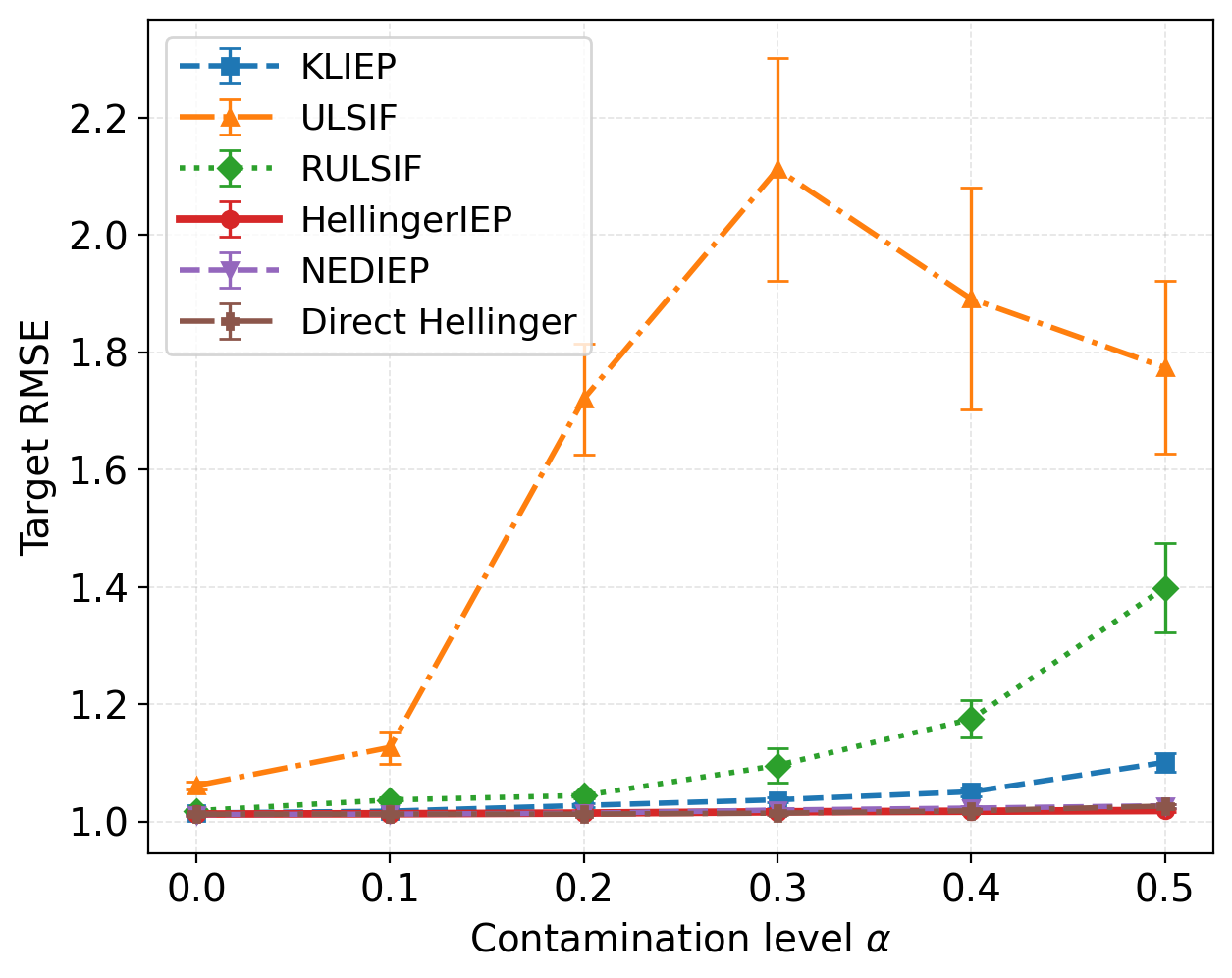}
      \caption{\(d=5\)}
    \end{subfigure}
    \begin{subfigure}{0.32\textwidth}
      \centering
      \includegraphics[trim={0 0 0 0}, clip, width=4.4cm]{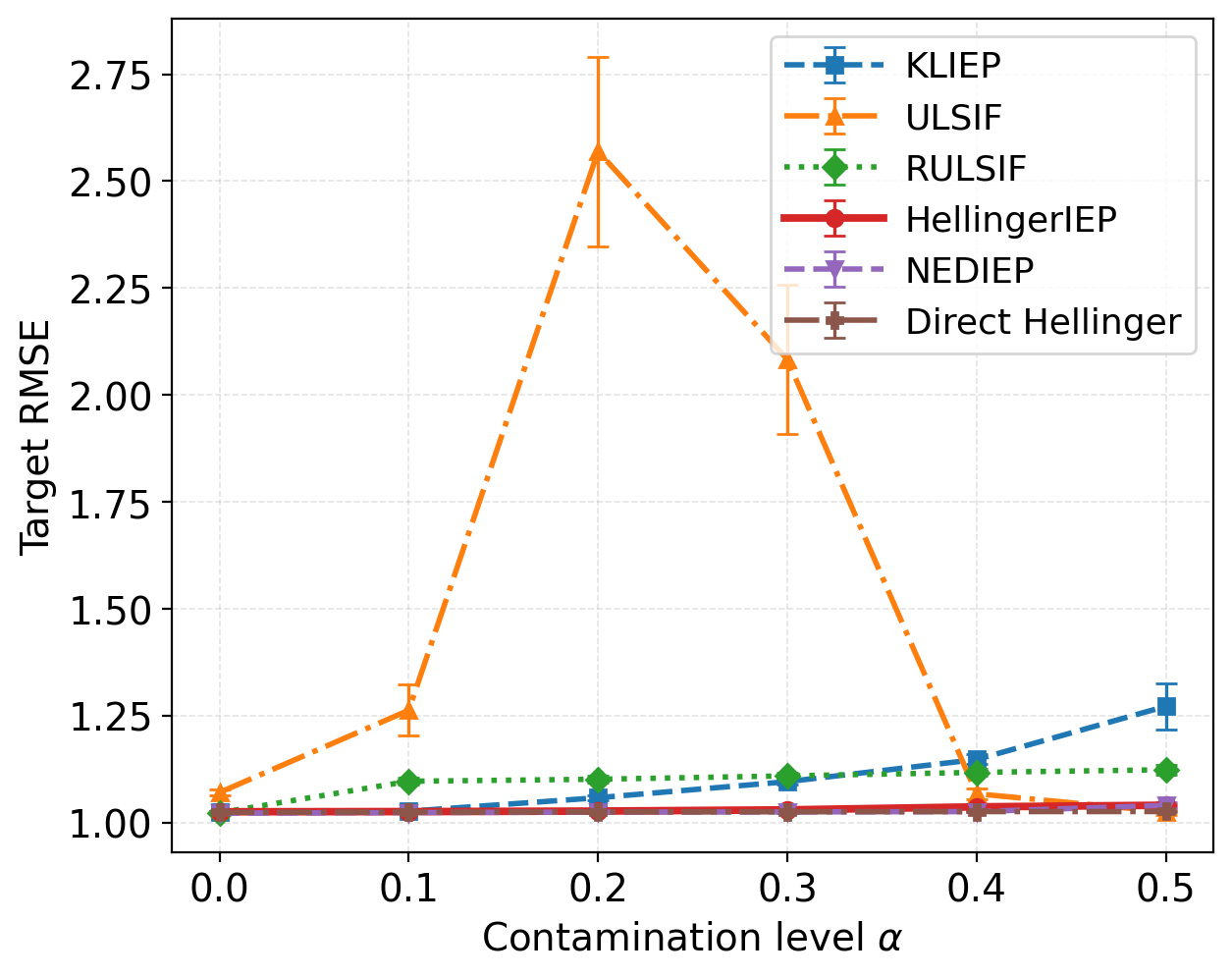}
      \caption{\(d=10\)}
    \end{subfigure}
    \caption{Target regression RMSE under contaminated covariate shift for \(d\in\{1,5,10\}\), comparing HellingerIEP, KLIEP, uLSIF, RuLSIF, NEDIEP, and Direct-HellingerIEP. Points denote Monte Carlo means and error bars denote standard errors over 50 replicates. Lower values indicate better predictive performance.}
    \label{fig:reg_allmethods}
\end{figure}

Performance results are presented in Figure~\ref{fig:reg_allmethods}. Consistent with the classification results, HellingerIEP, Direct-HellingerIEP, and NEDIEP outperform KLIEP, uLSIF, and RuLSIF, particularly under contamination.

\subsection{Downstream Performance under Model Misspecification}
\label{app:model_misspecification}

The synthetic downstream experiments in the main text and the preceding appendix sections use predictive models that are correctly specified for the common conditional distribution \(P(Y\mid X)\). We therefore consider an additional setting in which the covariate-shift assumption remains exactly satisfied, but the downstream prediction model is deliberately misspecified. This distinction is important because, under model misspecification, the best approximation within a restricted model class can depend on the marginal distribution of \(X\). Consequently, the source- and target-optimal predictors need not coincide, and importance weighting has a genuine role in adapting the fitted predictor to the target population.

We use the same covariate distributions for both classification and regression. Only the first coordinate exhibits distribution shift, with
\[
X_1^S \sim \tfrac12\mathcal N(2,4)+\tfrac12\mathcal N(-2,4),
\qquad
X_1^T \sim \tfrac12\mathcal N(1,2)+\tfrac12\mathcal N(-1,2).
\]
For \(j=2,\ldots,d\), the remaining coordinates are generated independently from \(\mathcal N(0,1)\) in both domains and contain no predictive information. We consider \(d\in\{1,5,10\}\).

For classification, the source and target domains share the nonlinear conditional model
\[
P(Y=1\mid X=x)
=
\operatorname{sigmoid}\!\left(0.5+x_1-0.18x_1^2\right),
\]
while the downstream predictor is an ordinary linear logistic regression and therefore omits the quadratic term. For regression, we similarly generate
\[
Y=1.5X_1+0.10X_1^2+\varepsilon,
\qquad
\varepsilon\sim\mathcal N(0,1),
\]
and fit a linear regression model. Thus, in both cases, \(P(Y\mid X)\) is identical across source and target domains, but the fitted prediction model is mildly misspecified.

For each replicate, we generate \(n_S=300\) labeled source observations, \(n_T=300\) unlabeled target observations, and an independent clean target test set of size \(3000\). For contamination levels \(\alpha\in\{0,0.1,\ldots,0.5\}\), an \(\alpha\)-fraction of the unlabeled target sample is replaced by draws from \(\mathcal N(0,0.001^2I_d)\), while the target test set remains uncontaminated. We compare the source-only estimator, the oracle clean density ratio, KLIEP, uLSIF, RuLSIF, HellingerIEP, Direct-HellingerIEP, and NEDIEP. Downstream performance is evaluated using target accuracy for classification and target RMSE for regression, with results averaged over 100 Monte Carlo replicates.

\begin{figure}[ht]
    \centering

    \begin{subfigure}{0.32\textwidth}
        \centering
        \includegraphics[trim={0 0 0 0.7cm}, clip, width=\linewidth]{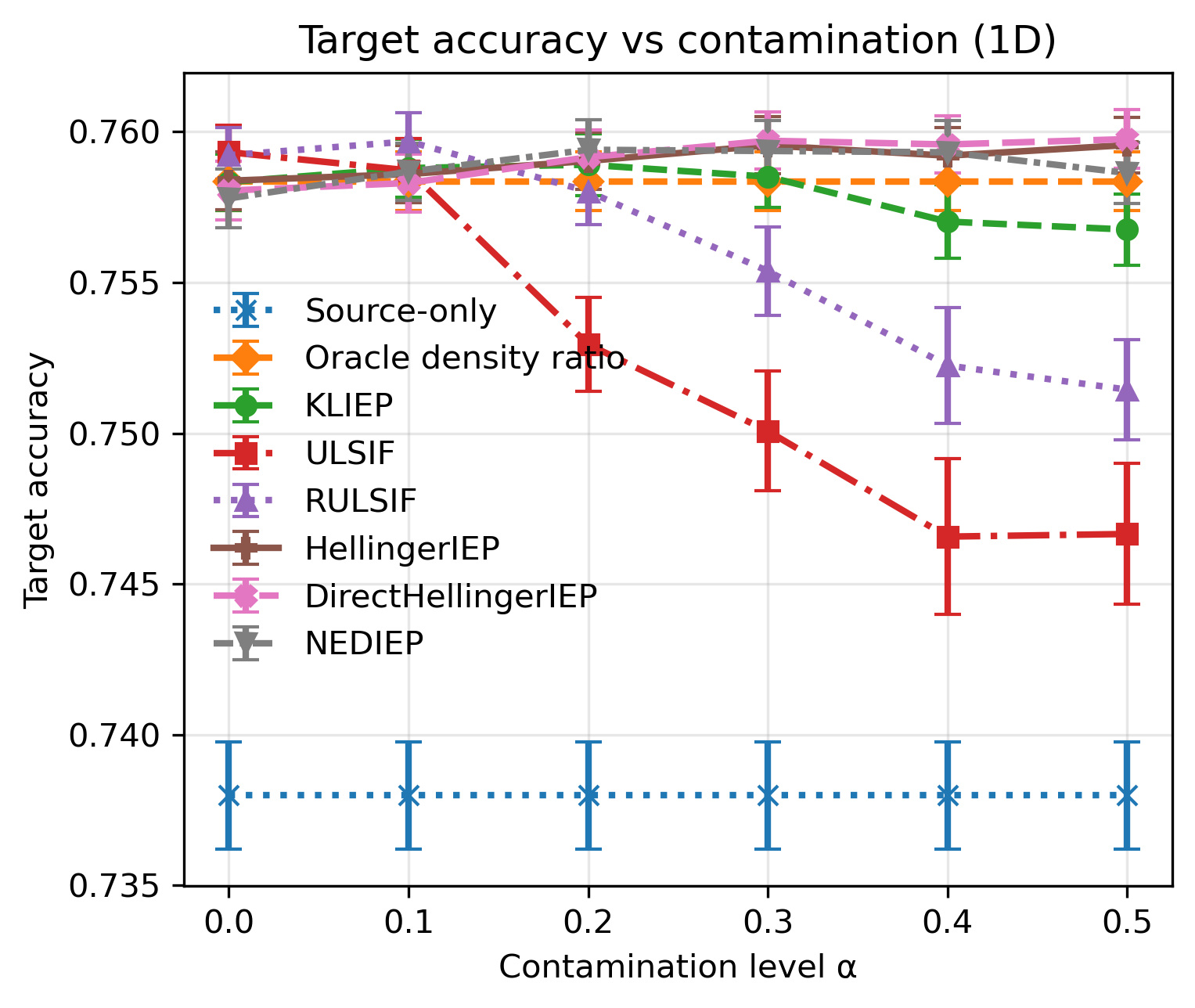}
        \caption{Classification, \(d=1\)}
    \end{subfigure}
    \begin{subfigure}{0.32\textwidth}
        \centering
        \includegraphics[trim={0 0 0 0.7cm}, clip,width=\linewidth]{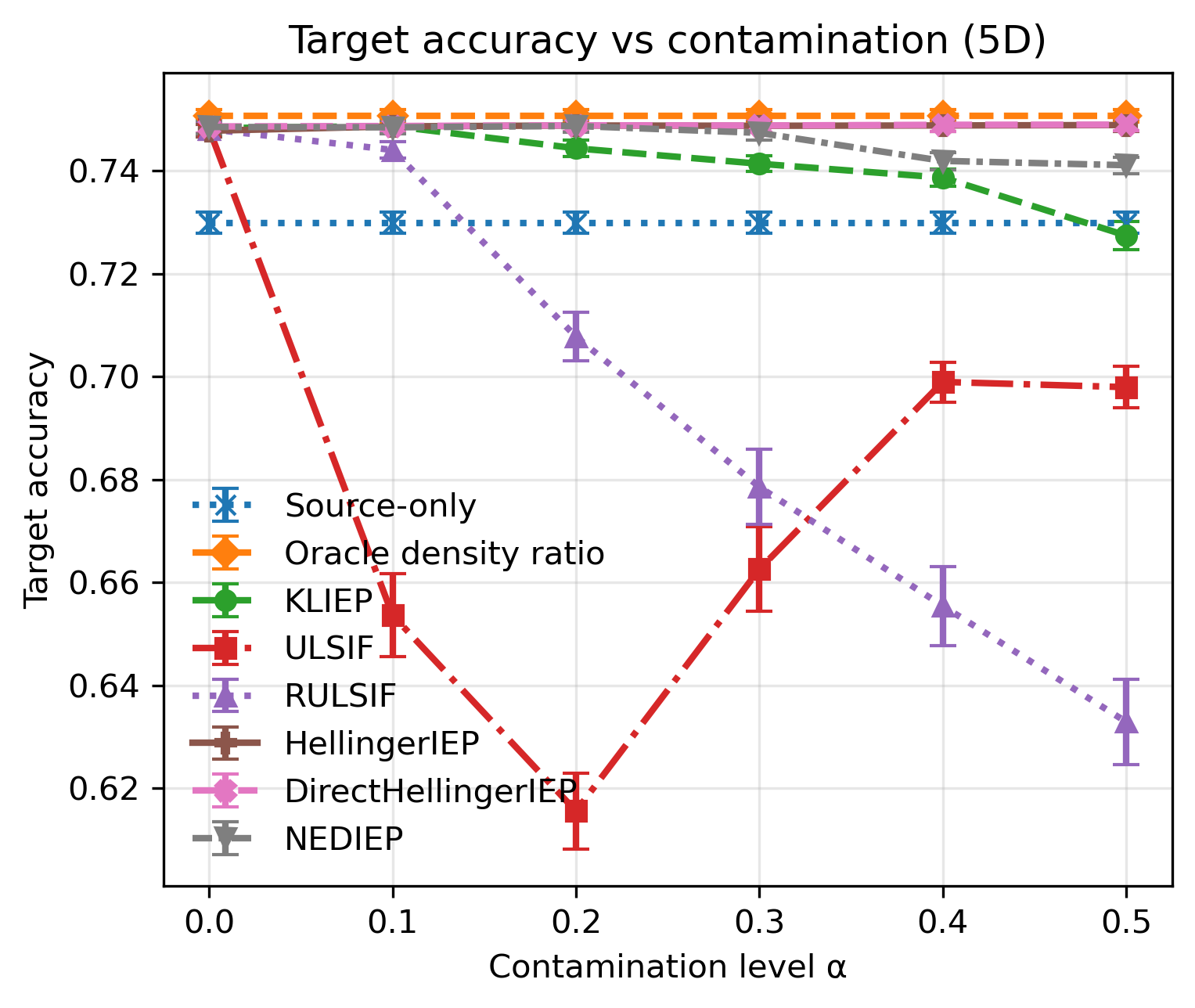}
        \caption{Classification, \(d=5\)}
    \end{subfigure}
    \begin{subfigure}{0.32\textwidth}
        \centering
        \includegraphics[trim={0 0 0 0.7cm}, clip,width=\linewidth]{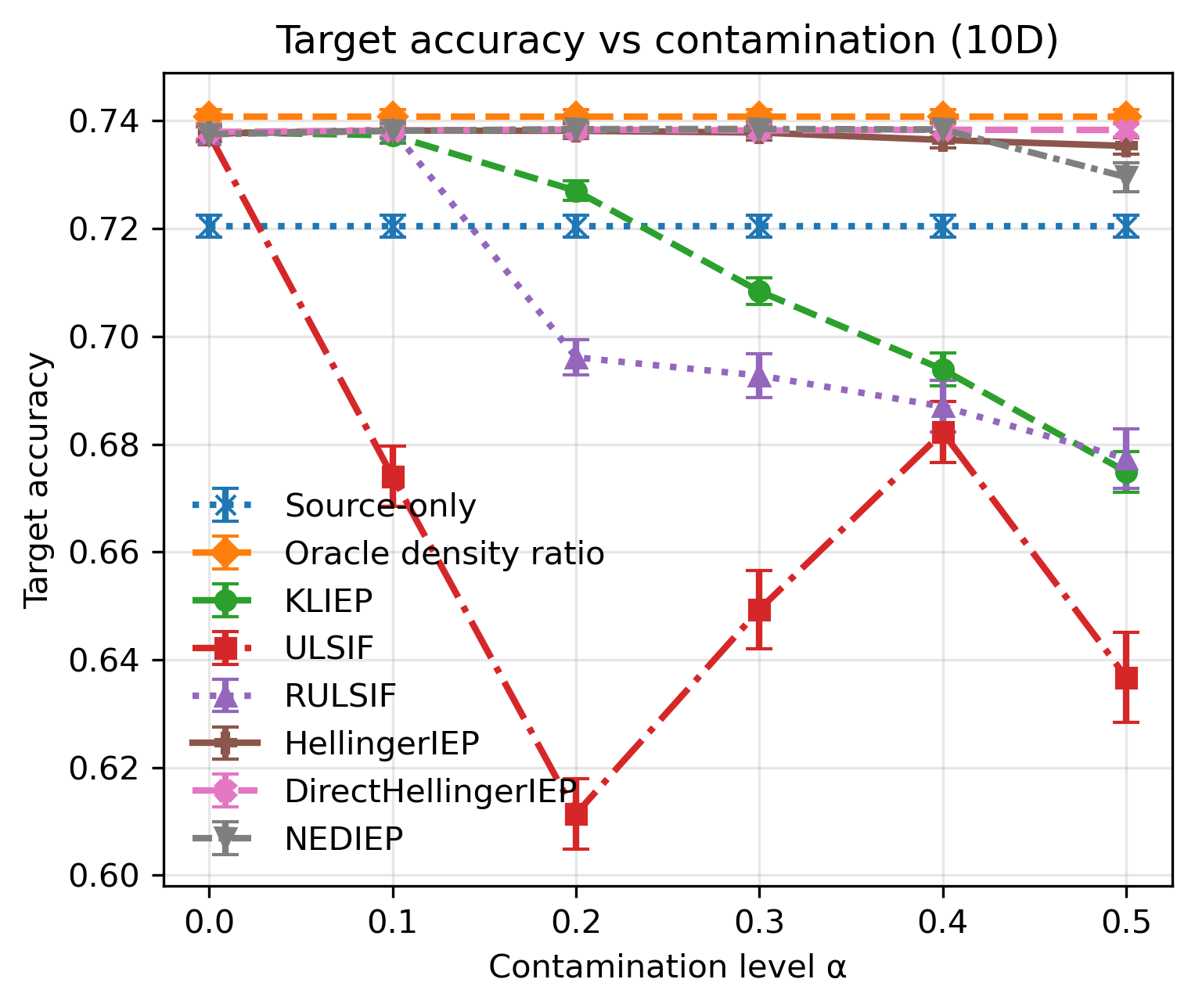}
        \caption{Classification, \(d=10\)}
    \end{subfigure}

    \vspace{0.4em}

    \begin{subfigure}{0.32\textwidth}
        \centering
        \includegraphics[trim={0 0 0 0.7cm}, clip,width=\linewidth]{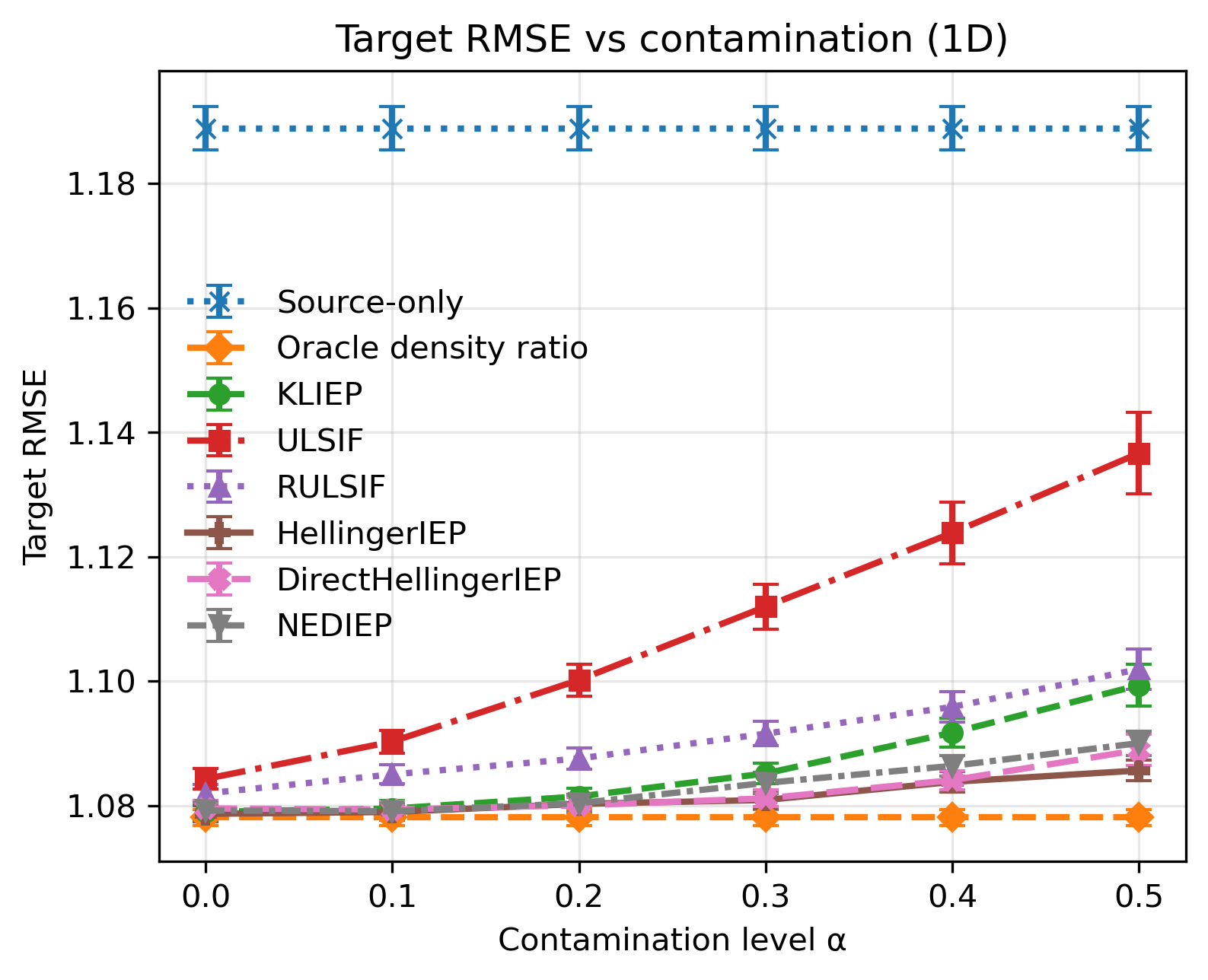}
        \caption{Regression, \(d=1\)}
    \end{subfigure}
    \begin{subfigure}{0.32\textwidth}
        \centering
        \includegraphics[trim={0 0 0 0.7cm}, clip,width=\linewidth]{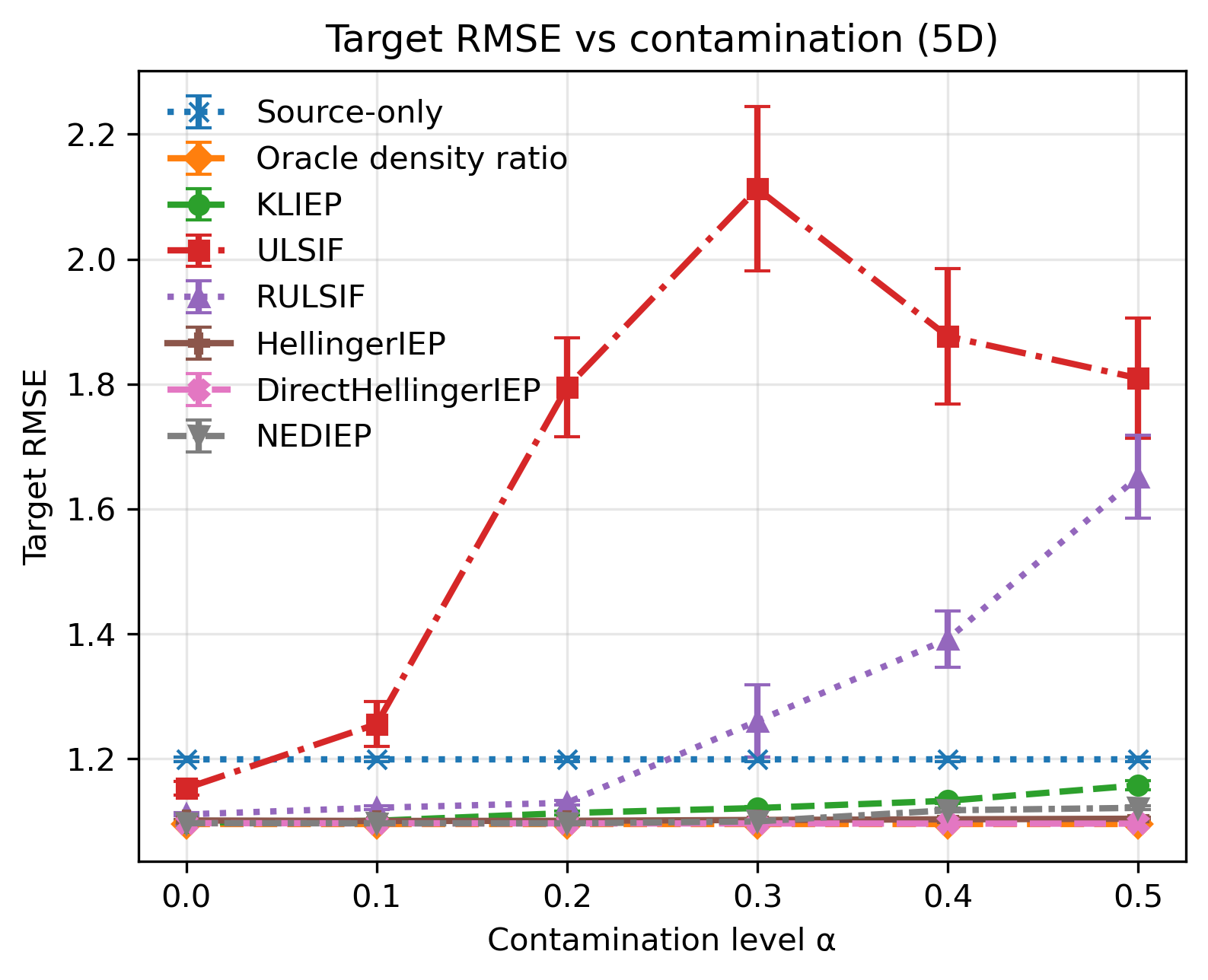}
        \caption{Regression, \(d=5\)}
    \end{subfigure}
    \begin{subfigure}{0.32\textwidth}
        \centering
        \includegraphics[trim={0 0 0 0.7cm}, clip,width=\linewidth]{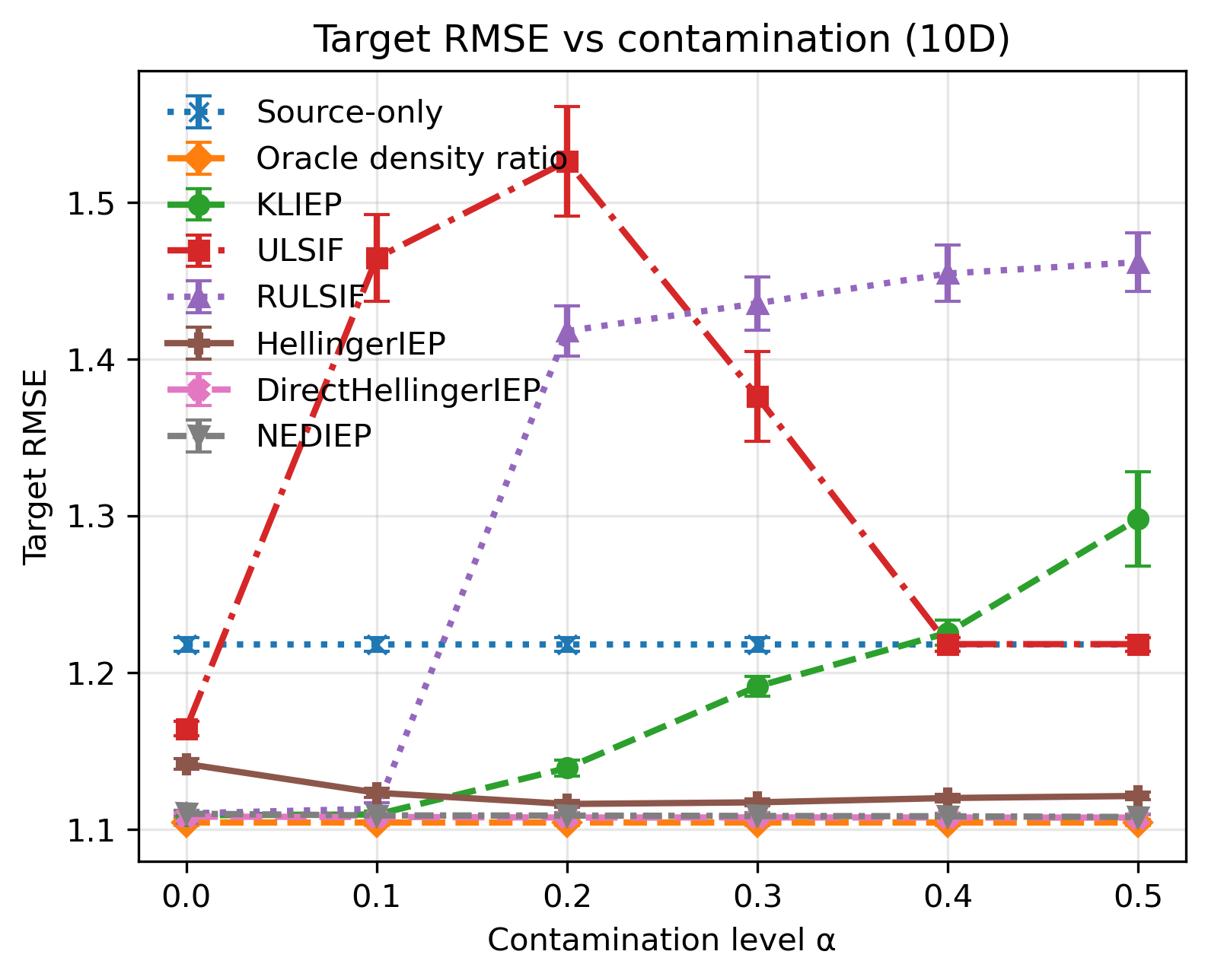}
        \caption{Regression, \(d=10\)}
    \end{subfigure}

    \caption{Downstream predictive performance under model misspecification for \(d\in\{1,5,10\}\). The top row reports target classification accuracy and the bottom row reports target regression RMSE as the contamination level increases. The covariate-shift assumption remains satisfied, but the downstream prediction model is deliberately misspecified. Points denote means and error bars denote standard errors over 100 Monte Carlo replicates.}
    \label{fig:model_misspecification}
\end{figure}

Figure~\ref{fig:model_misspecification} shows that the advantage of robust importance weighting persists when the downstream prediction model is misspecified. The oracle density ratio provides a benchmark for ideal importance weighting under the clean target distribution. The robust divergence-based methods, including HellingerIEP, Direct-HellingerIEP, and NEDIEP, remain close to this benchmark in both classification and regression. In contrast, KLIEP, uLSIF, and RuLSIF become increasingly unstable as contamination grows, with the deterioration becoming especially pronounced in \(d=5\) and \(d=10\). For regression at \(\alpha=0.5\), HellingerIEP recovers approximately \(93\%\), \(91\%\), and \(85\%\) of the improvement of oracle weighting over source-only in \(d=1,5,10\), respectively. These results indicate that the robustness of the Hellinger-based criterion is not limited to the well-specified downstream models considered in the main experiments, but continues to translate into stable target prediction when the fitted predictive model only approximates the true conditional relationship.

We also examine the stability of cross-validation under contamination in this experiment. All methods are tuned by cross-validation on the contaminated sample, with no oracle selection. For HellingerIEP, the selected bandwidth is stable as contamination increases. In \(d=5\), the most frequently selected value is the same at every contamination level and is chosen in at least 94 of 100 replicates. In \(d=1\) and \(d=10\), it moves by at most one grid step across contamination levels. For KLIEP and uLSIF, the most frequently selected value shifts by up to a factor of \(100\) (KLIEP in \(d=1\), uLSIF in \(d=5\) and \(d=10\)). Together with the downstream results in Figure~\ref{fig:model_misspecification}, this indicates that HellingerIEP selects a stable and effective configuration under contamination.

\section{Comparison with Additional Robust Density-Ratio Estimators}
\label{app:additional_robust_dre}

We supplement the main experiments with comparisons against Trimmed-KLIEP, WeightedDRE, and \(\gamma\)-DRE. These methods use log-linear density-ratio parameterizations and introduce additional robustness through trimming, observation weighting, or a robust divergence objective. These comparisons therefore provide a complementary evaluation of HellingerIEP against estimators specifically designed to mitigate the effects of contamination.

\subsection{Shared Experimental Setup}

Alongside HellingerIEP, we include a log-linear variant, denoted LL-HellingerIEP, with
\[
r_\theta(x)=\exp\{\theta^\top \phi(x)\},
\]
where \(\phi(x)=\bigl(K(x,c_1),\ldots,K(x,c_M)\bigr)^\top\) is the vector of RBF kernel features and \(\theta\in\mathbb R^M\) is unconstrained. This provides a comparison within the log-linear model class and helps distinguish the effects of the estimation objective from those of the ratio parameterization. All methods use RBF kernel features, with tunable hyperparameters selected separately by cross-validation using their corresponding density-ratio objectives.

For density-ratio estimation, we use the same Gaussian distribution-shift setting as in Section~\ref{sec:experiments} and report NMSE under both clean target samples and \(30\%\) target contamination. We consider two experimental designs. In the dimension experiment, we fix \(n_{S}=100\) and \(n_{T}=1000\) and vary
\[
d\in\{1,4,7,10,13,16,19\}.
\]
In the sample-size experiment, we fix \(d=10\) and \(n_{T}=1000\) and vary
\[
n_{S}\in\{50,70,90,110,130,150\}.
\]
Under contamination, \(30\%\) of the target observations are replaced by the same concentrated contamination component used in the corresponding main-text experiment. Density-ratio estimation accuracy is evaluated by NMSE relative to the oracle density ratio.

For downstream prediction, we use the same binary classification setting as in Section~\ref{sec:experiments}, with \(d\in\{1,5,10\}\), \(n_S=n_T=300\), and an independent clean target test set of size \(3000\). For each contamination level \(\alpha\in\{0,0.1,\ldots,0.5\}\), an \(\alpha\)-fraction of the unlabeled target covariates is replaced by draws from
\[
\mathcal N(0,0.001^2I_d).
\]
The contaminated target sample is used only to estimate the importance weights. For each method, a weighted logistic regression model is then fitted to the labeled source sample, and predictive performance is measured by classification accuracy on the clean target test set. Each configuration is repeated over 50 independent Monte Carlo replicates.

\subsection{Comparison with Trimmed-KLIEP}
\label{app:comparison_trimmed_kliep}

Trimmed-KLIEP applies trimming to a log-linear KLIEP objective. Its robustness depends on a user-specified retained target fraction \(\nu\), with trimming proportion \(1-\nu\). We compare HellingerIEP and LL-HellingerIEP with Trimmed-KLIEP over
\[
\nu\in\{1.0,0.9,0.8,0.7,0.6,0.5\}.
\]

\begin{figure}[!htbp]
    \centering
    \begin{subfigure}{0.44\textwidth}
        \centering
        \includegraphics[trim={0 0 0 2.1cm}, clip, width=6.5cm]{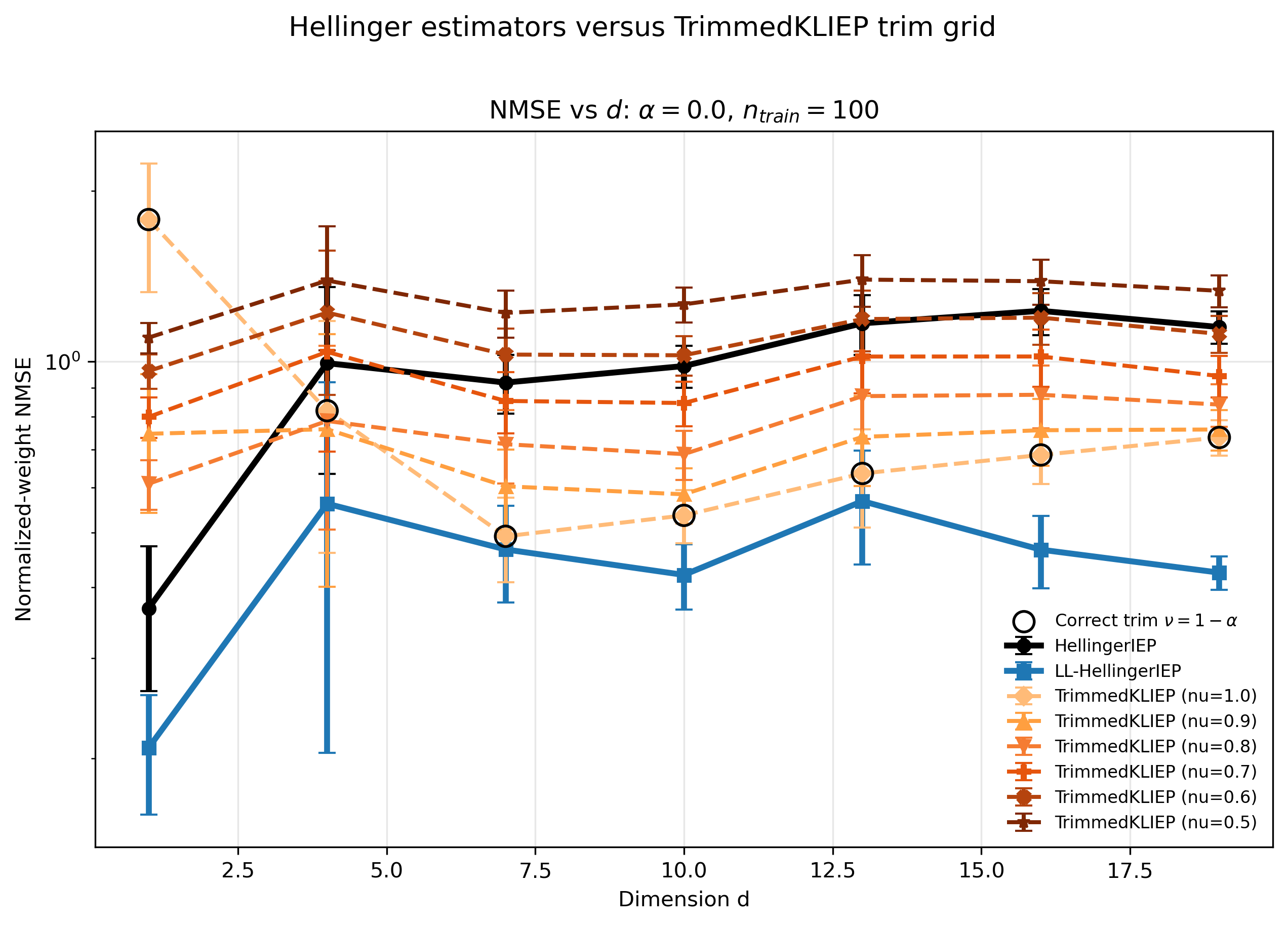}
        \caption{Varying \(d\) with no contamination.}
    \end{subfigure}
    \hspace{0.5cm}
    \begin{subfigure}{0.44\textwidth}
        \centering
        \includegraphics[trim={0 0 0 2.1cm}, clip, width=6.5cm]{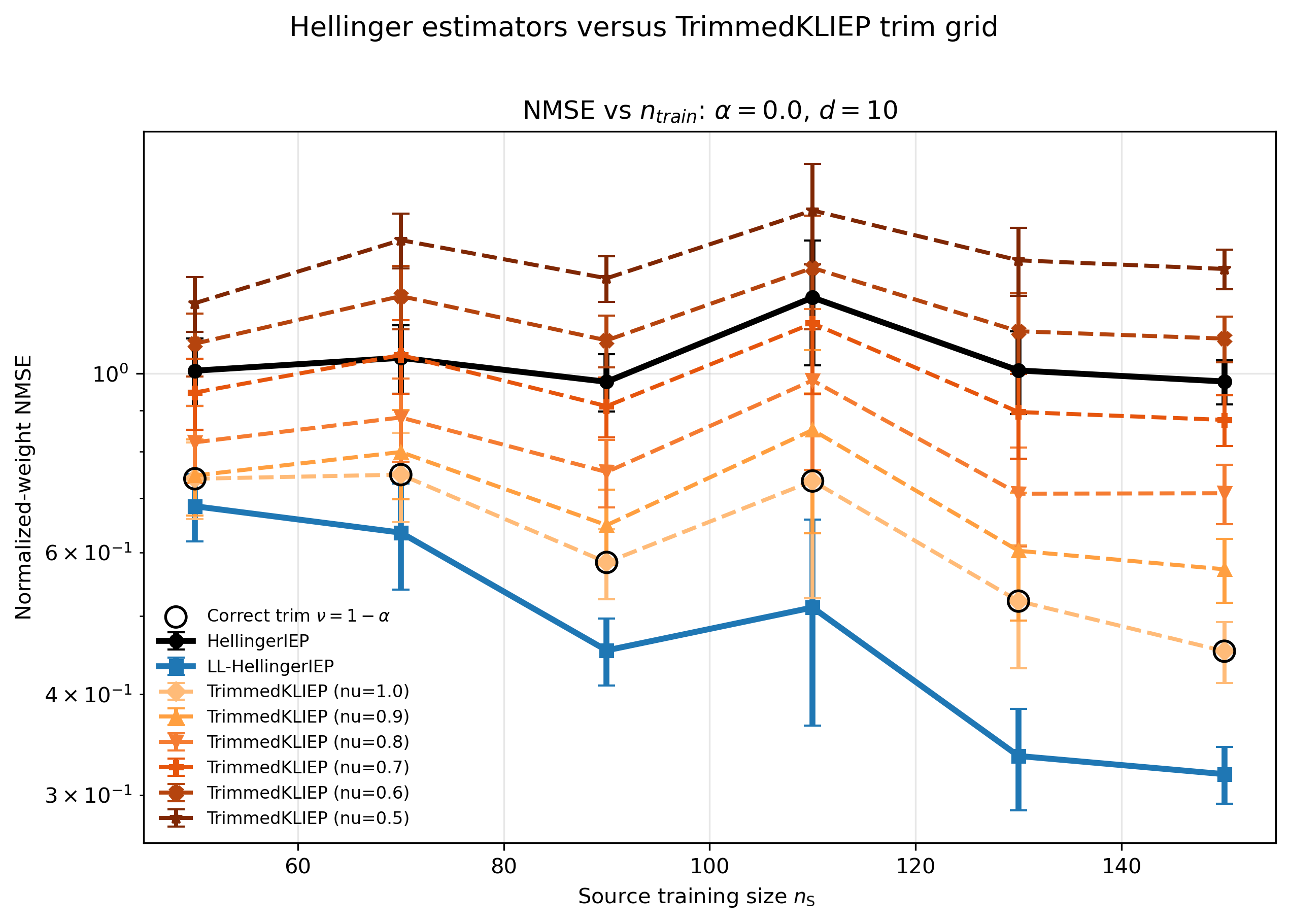}
        \caption{Varying \(n_{S}\) with no contamination.}
    \end{subfigure}

    \vspace{0.4em}

    \begin{subfigure}{0.44\textwidth}
        \centering
        \includegraphics[trim={0 0 0 2.1cm}, clip, width=6.5cm]{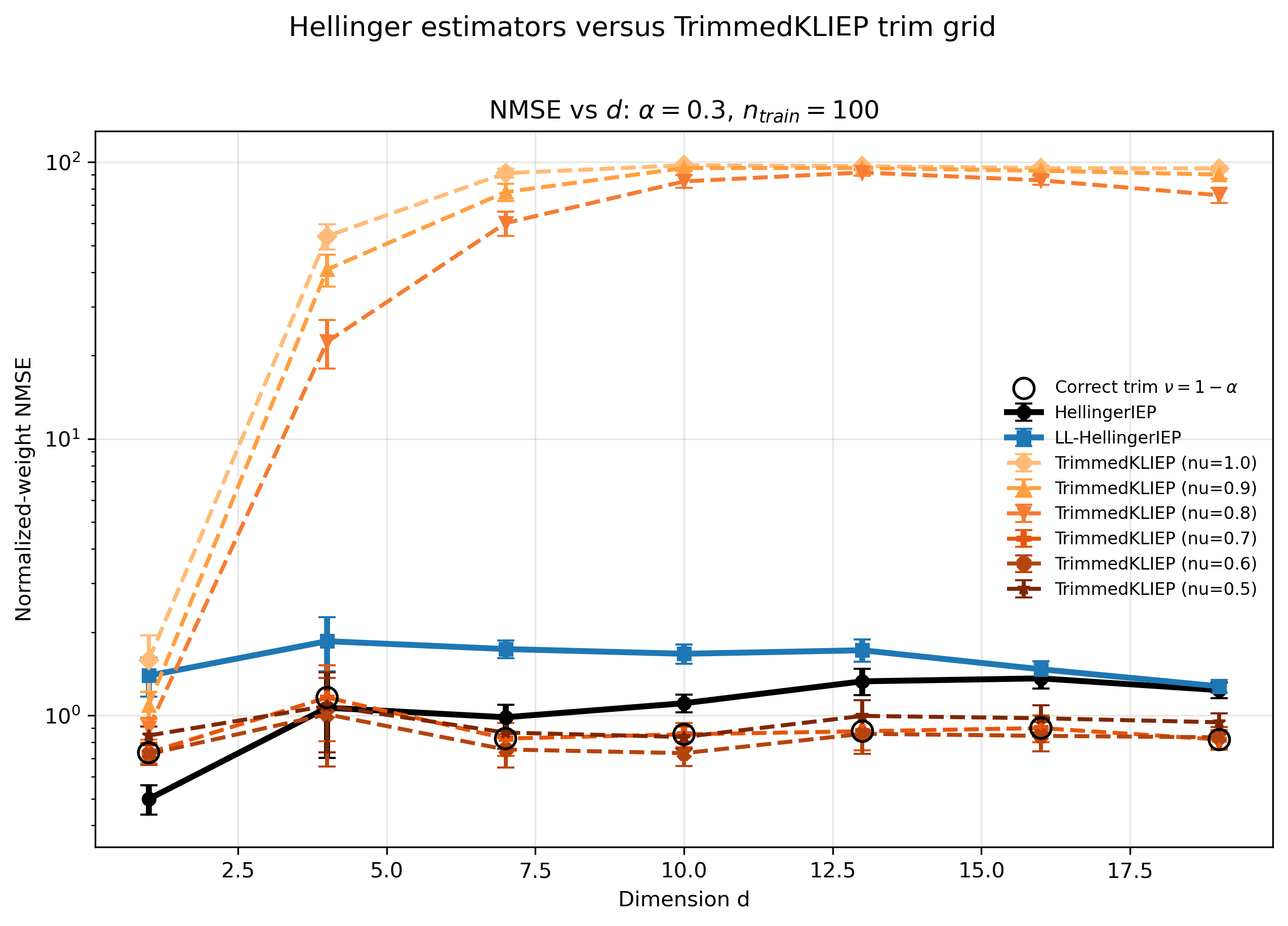}
        \caption{Varying \(d\) with \(30\%\) contamination.}
    \end{subfigure}
    \hspace{0.5cm}
    \begin{subfigure}{0.44\textwidth}
        \centering
        \includegraphics[trim={0 0 0 2.1cm}, clip, width=6.5cm]{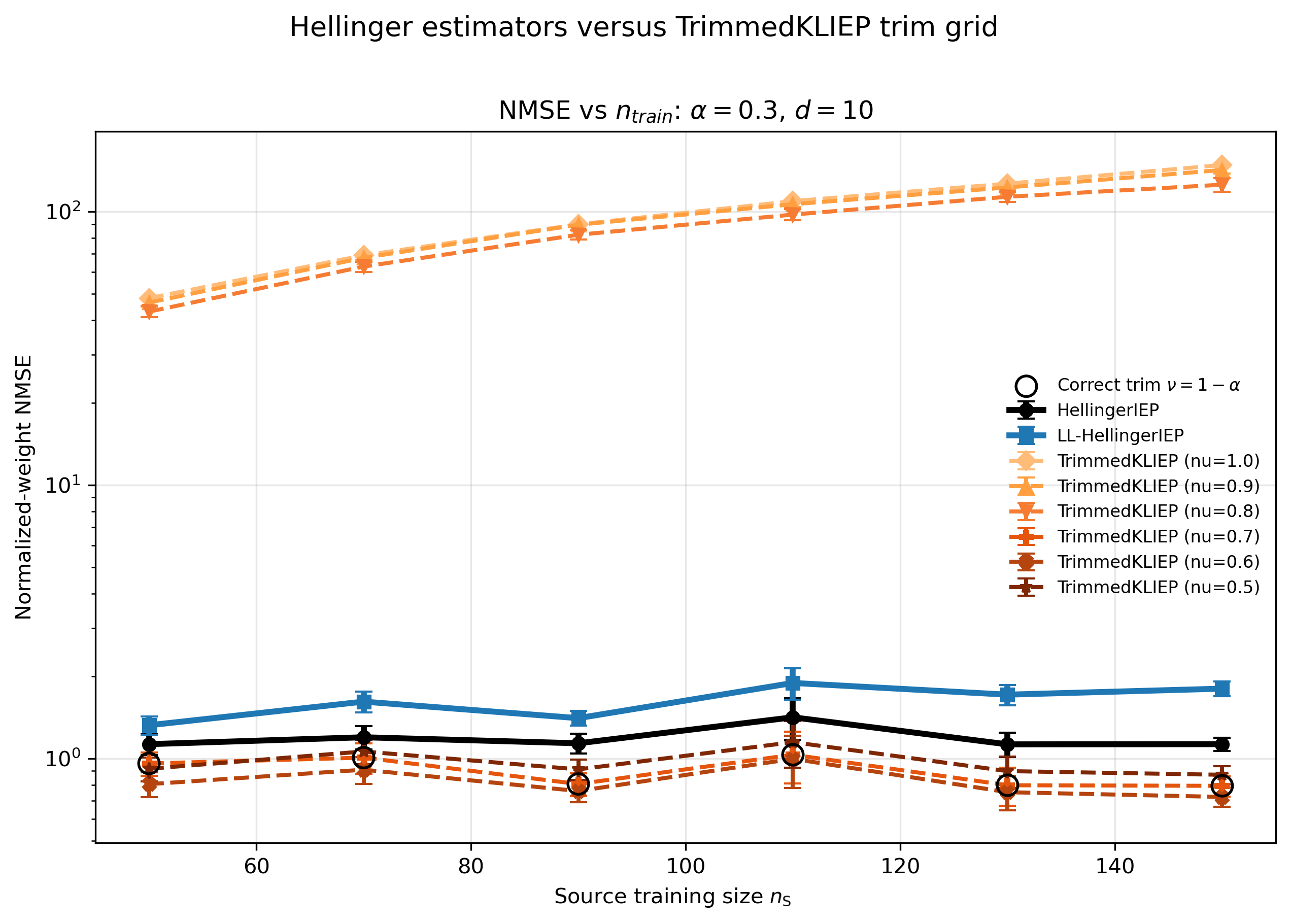}
        \caption{Varying \(n_{S}\) with \(30\%\) contamination.}
    \end{subfigure}
    \caption{Density-ratio estimation NMSE for HellingerIEP, LL-HellingerIEP, and Trimmed-KLIEP at different retained target fractions. The top row shows the clean setting, and the bottom row shows \(30\%\) target contamination.}
    \label{fig:trim_performance}
\end{figure}

\paragraph{Density-ratio estimation.}
Figure~\ref{fig:trim_performance} reports NMSE under the shared density-ratio estimation protocol. Trimmed-KLIEP can perform well when the retained fraction is appropriately chosen, but its performance depends on this tuning parameter. Insufficient trimming can leave contaminated observations influential. In contrast, HellingerIEP and LL-HellingerIEP remain stable across the settings considered without requiring a pre-specified trimming proportion.

\begin{figure}[!htbp]
    \centering
    \begin{subfigure}{0.32\textwidth}
        \centering
        \includegraphics[trim={0 0 0 2cm}, clip, width=\textwidth]{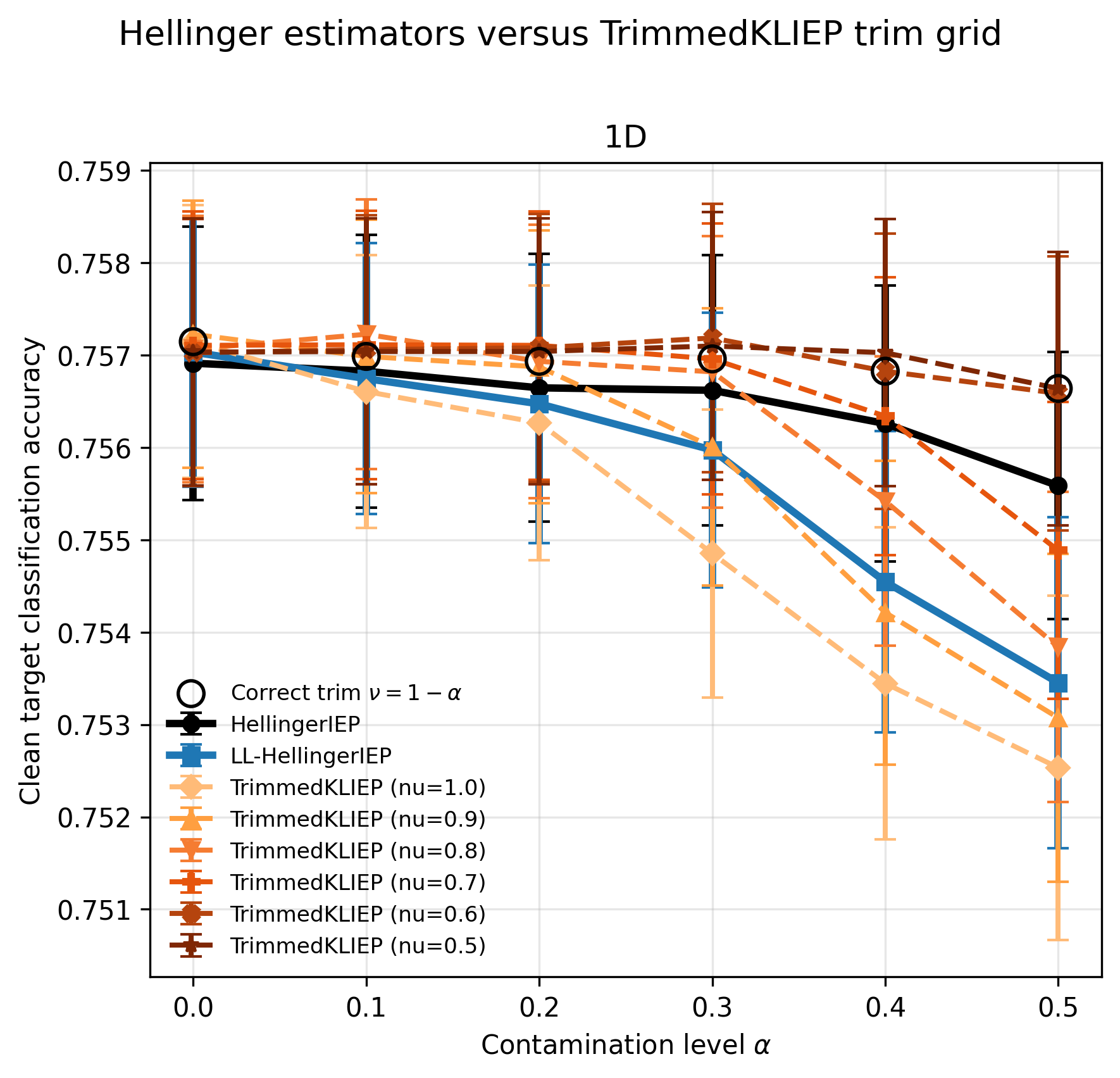}
        \caption{\(d=1\)}
    \end{subfigure}
    \hfill
    \begin{subfigure}{0.32\textwidth}
        \centering
        \includegraphics[trim={0 0 0 2cm}, clip, width=\textwidth]{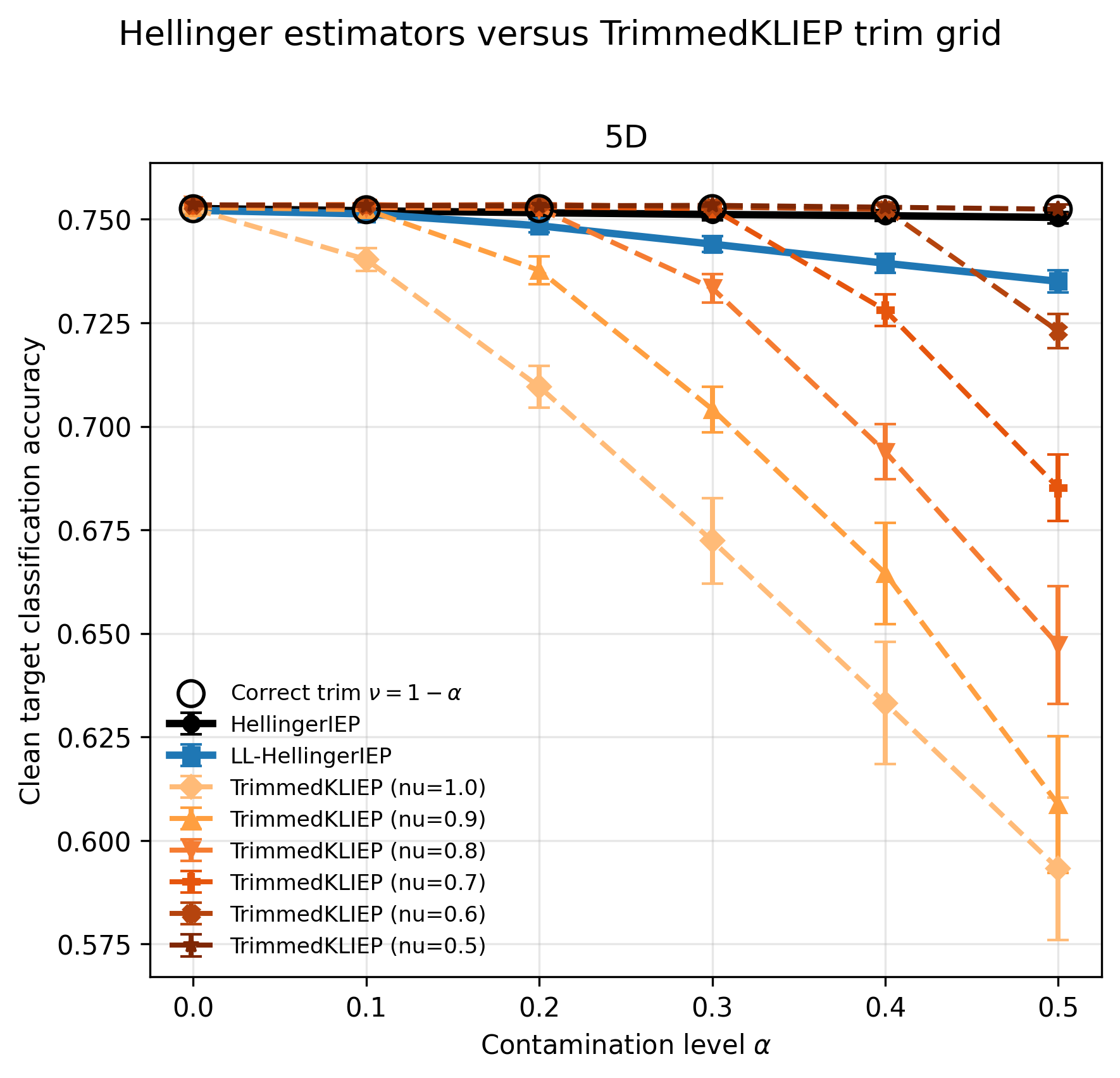}
        \caption{\(d=5\)}
    \end{subfigure}
    \hfill
    \begin{subfigure}{0.32\textwidth}
        \centering
        \includegraphics[trim={0 0 0 2cm}, clip, width=\textwidth]{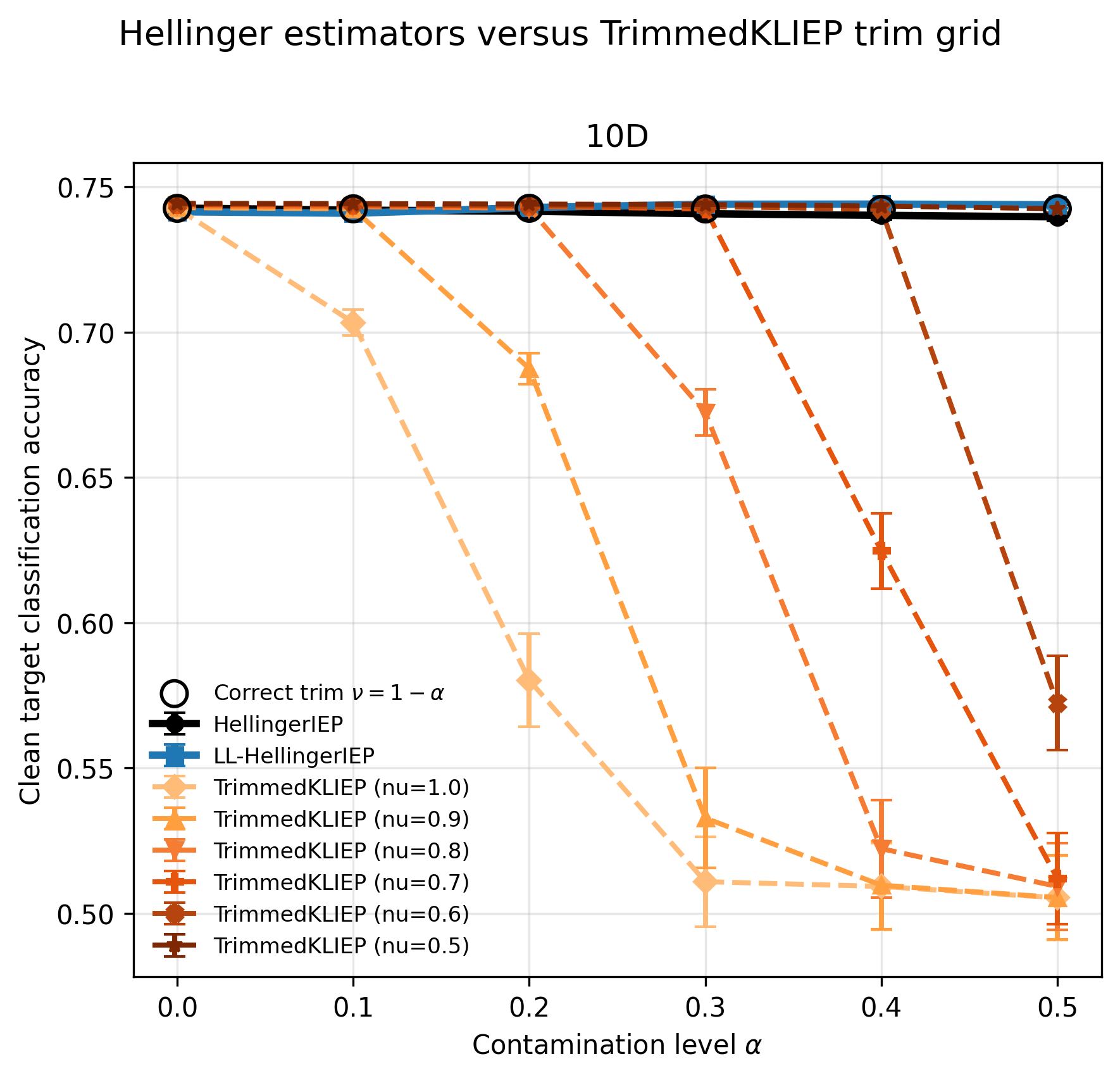}
        \caption{\(d=10\)}
    \end{subfigure}
    \caption{Target classification accuracy for HellingerIEP, LL-HellingerIEP, and Trimmed-KLIEP under increasing target contamination. Trimmed-KLIEP uses retained fractions \(\nu\in\{1.0,0.9,0.8,0.7,0.6,0.5\}\), with the contamination-matched choice \(\nu=1-\alpha\) indicated separately. Points denote means and error bars denote standard errors over 50 Monte Carlo replicates.}
    \label{fig:trim_downstream}
\end{figure}

\paragraph{Downstream predictive performance.}
Figure~\ref{fig:trim_downstream} reports target classification accuracy under the shared downstream protocol. We show the full retained-fraction grid and separately indicate the contamination-matched choice \(\nu=1-\alpha\), allowing us to assess the sensitivity of Trimmed-KLIEP to the trimming proportion.

Across all three dimensions, HellingerIEP and LL-HellingerIEP remain relatively stable as the contamination level increases. In \(d=1\), the methods perform similarly and the choice of retained fraction has little effect. The differences become more pronounced in \(d=5\) and \(d=10\). Trimmed-KLIEP performs competitively when the retained fraction is well calibrated to the contamination level, but its performance can deteriorate when \(\nu\) is misspecified, particularly in higher dimensions. HellingerIEP, in contrast, does not require specification of a trimming proportion or prior knowledge of the contamination level.

\subsection{Comparison with WeightedDRE and \texorpdfstring{\(\gamma\)-DRE}{gamma-DRE}}
\label{app:comparison_weighteddre}

WeightedDRE and \(\gamma\)-DRE \citep{doublerobust} use log-linear density-ratio models together with the observation weight
\[
\omega_\tau(x)
=
\exp\left\{
-\frac{1}{\tau}
\left\|
\frac{x-\operatorname{Med}}{\operatorname{MADN}}
\right\|_4^4
\right\},
\]
where \(\operatorname{Med}\) and \(\operatorname{MADN}\) denote the coordinatewise median and normalized median absolute deviation computed from the pooled source and target covariates. This weighting scheme downweights observations that lie far from the center of the pooled covariate distribution, with smaller values of \(\tau\) producing more aggressive downweighting. WeightedDRE incorporates these weights into a weighted KL-based criterion, whereas \(\gamma\)-DRE combines them with a \(\gamma\)-divergence objective.

We compare WeightedDRE and \(\gamma\)-DRE with HellingerIEP and LL-HellingerIEP under the shared experimental protocols described above. For both methods, we consider
\[
\tau\in\{5,10,50,100\},
\]
and fix the divergence parameter of \(\gamma\)-DRE at \(\gamma=0.01\), following the settings considered in \citet{doublerobust}. Results are reported separately for each value of \(\tau\), rather than selecting \(\tau\) based on test performance. 

\begin{figure}[!htbp]
    \centering
    \setlength{\tabcolsep}{2.5pt}
    \renewcommand{\arraystretch}{0.9}
    \begin{tabular}{@{}c c c@{}}
        & {\footnotesize Varying dimension \(d\)}
        & {\footnotesize Varying source sample size \(n_{S}\)}
        \\[0.35em]
        \rotatebox{90}{\hspace{0.5cm}\scriptsize \textbf{WeightedDRE} \quad \(\alpha=0\)}
        & \includegraphics[trim={0 0 0 2.1cm}, clip, width=0.415\textwidth]{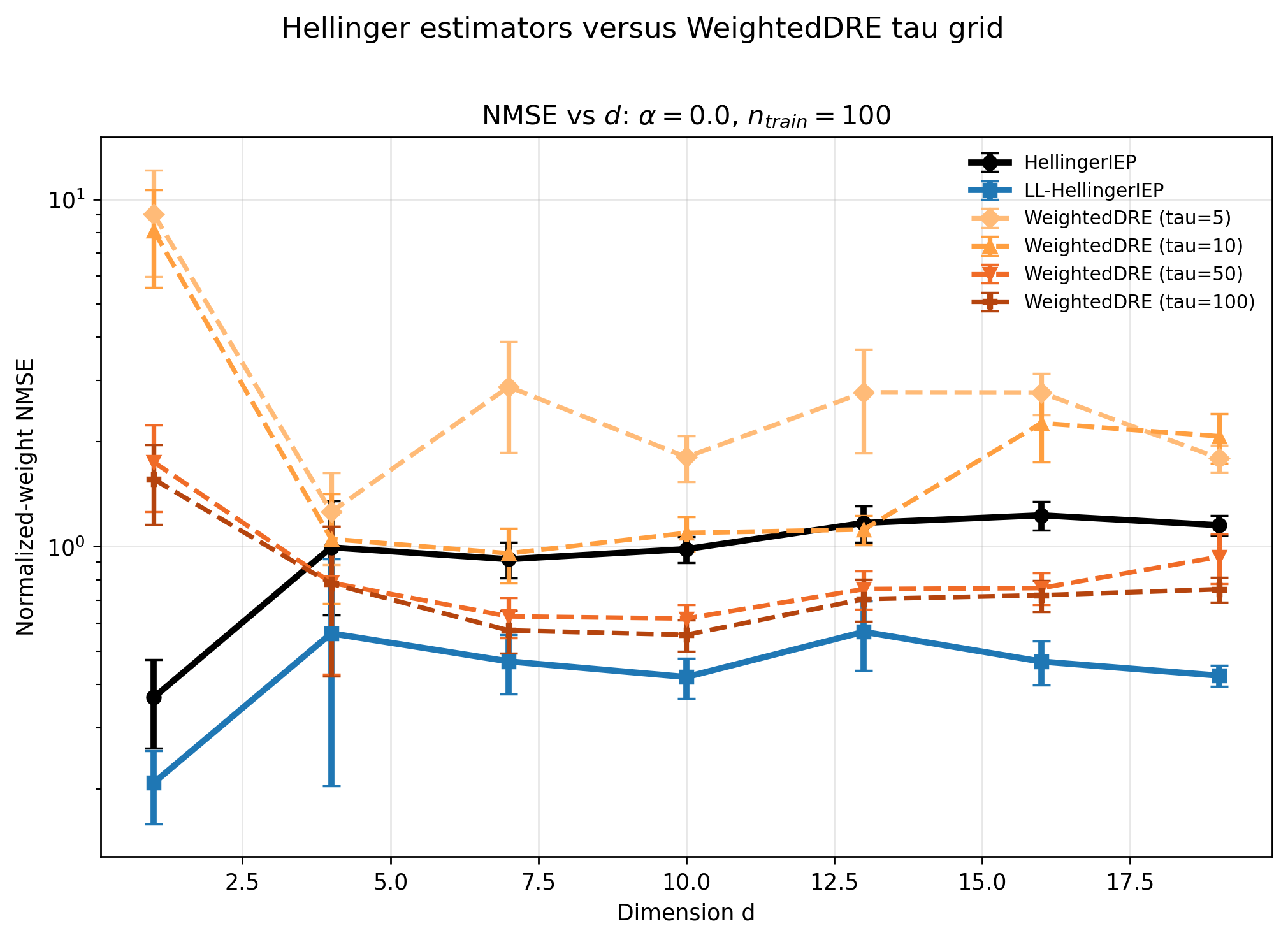}
        & \includegraphics[trim={0 0 0 2.1cm}, clip, width=0.415\textwidth]{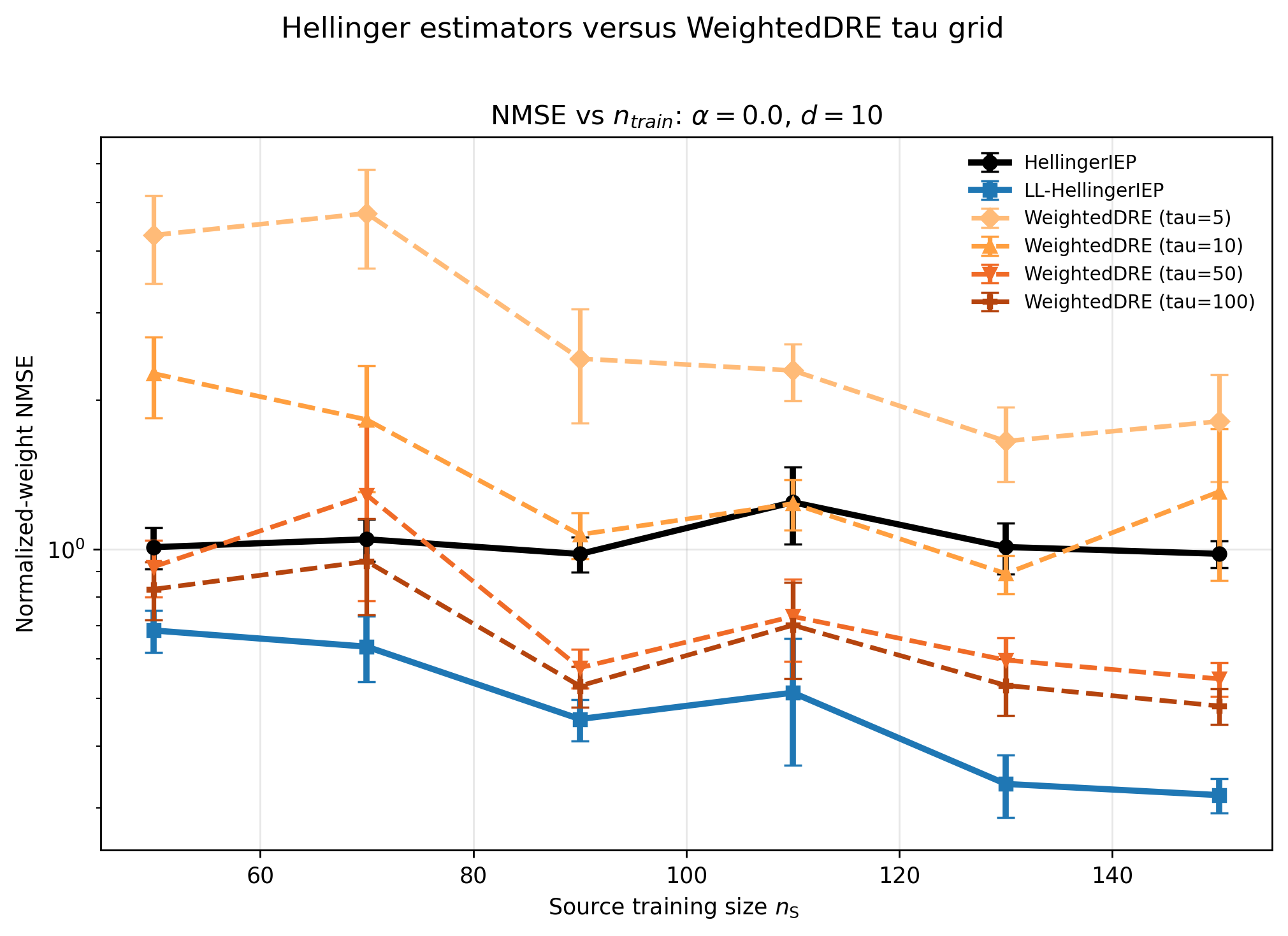}
        \\[-0.15em]
        \rotatebox{90}{\hspace{0.5cm}\scriptsize \textbf{WeightedDRE} \quad \(\alpha=0.3\)}
        & \includegraphics[trim={0 0 0 2.1cm}, clip, width=0.415\textwidth]{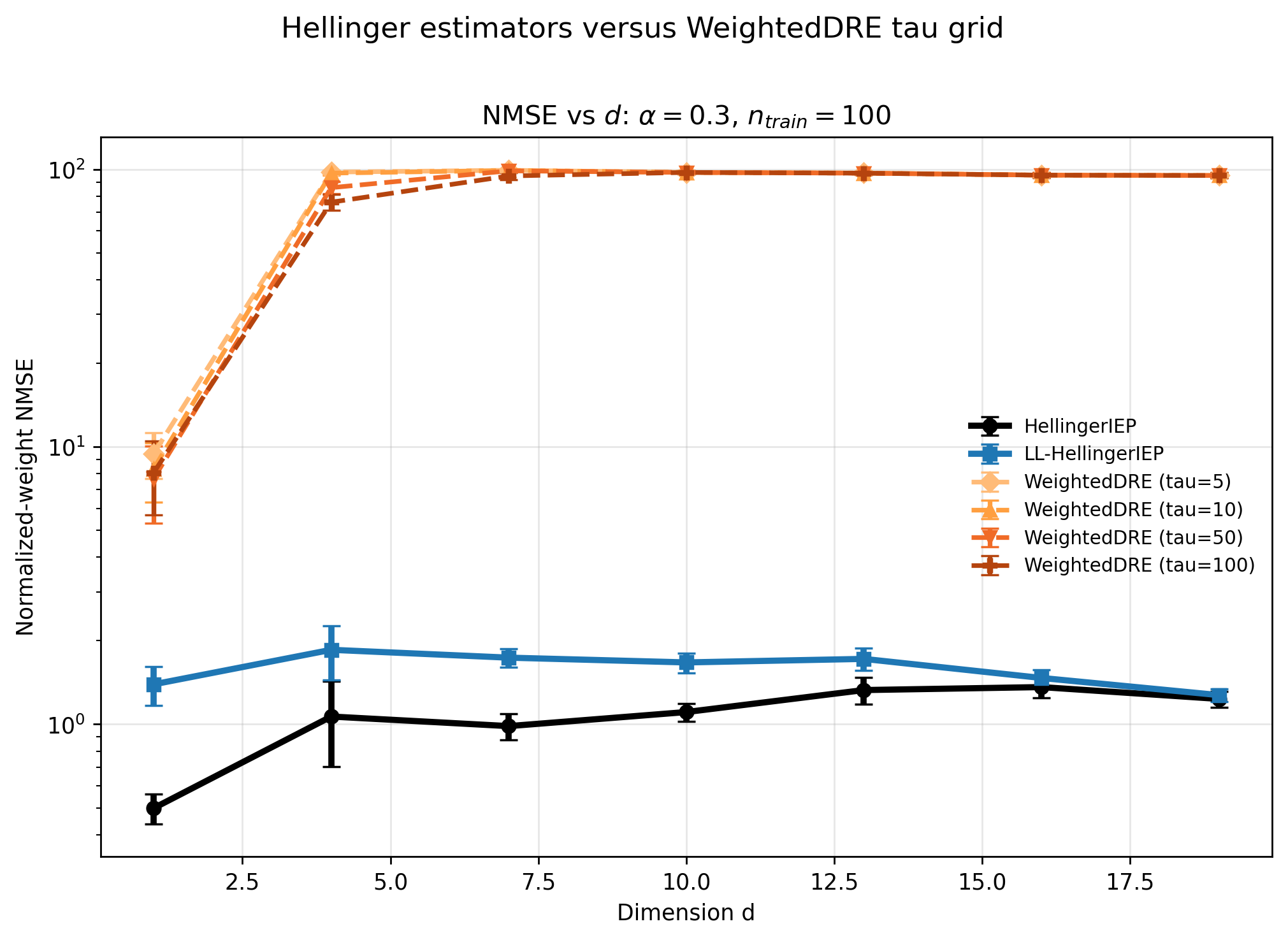}
        & \includegraphics[trim={0 0 0 2.1cm}, clip, width=0.415\textwidth]{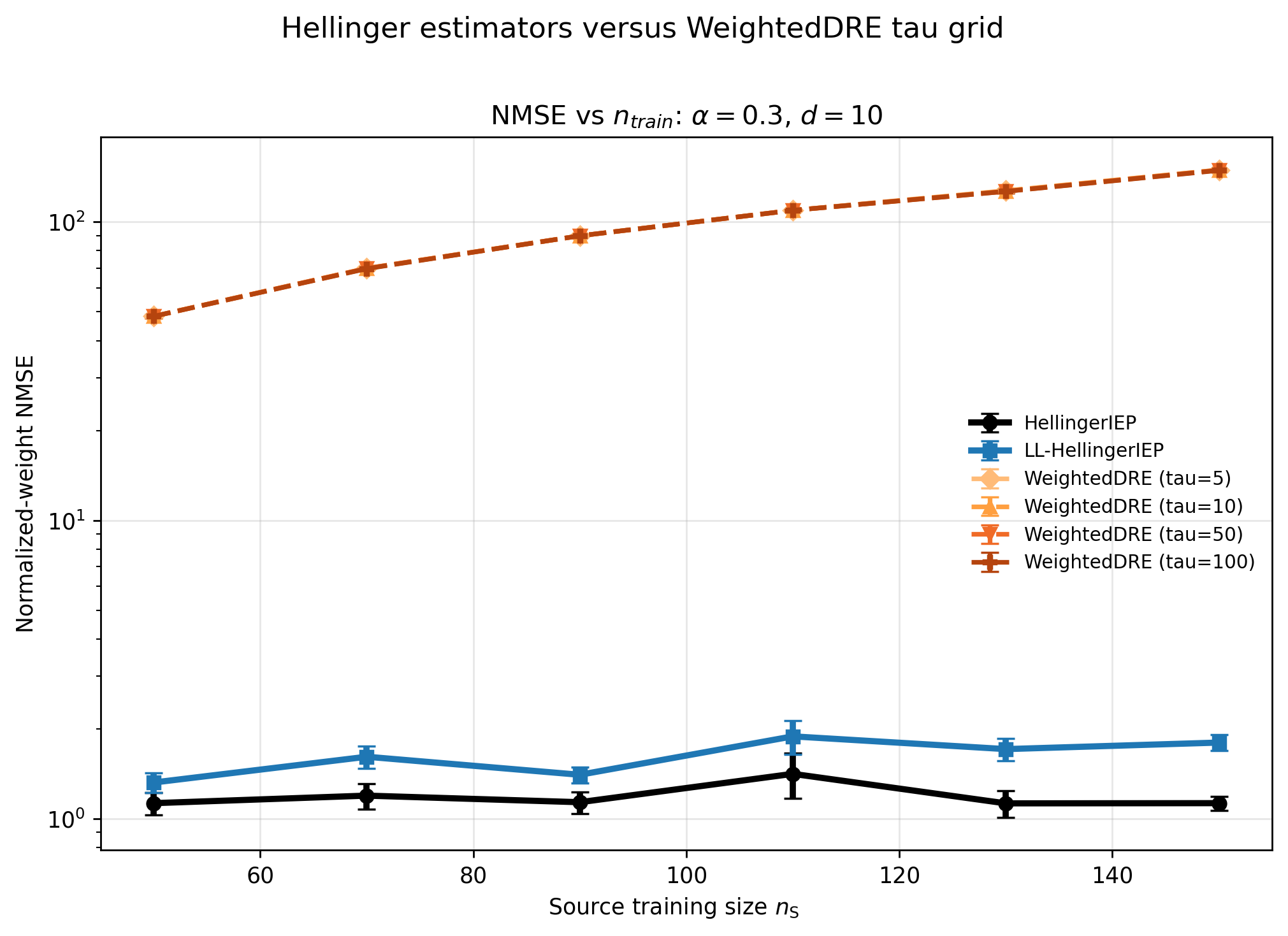}
        \\[0.45em]
        \rotatebox{90}{\hspace{1cm}\scriptsize \textbf{\(\gamma\)-DRE} \quad \(\alpha=0\)}
        & \includegraphics[trim={0 0 0 2.2cm}, clip, width=0.415\textwidth]{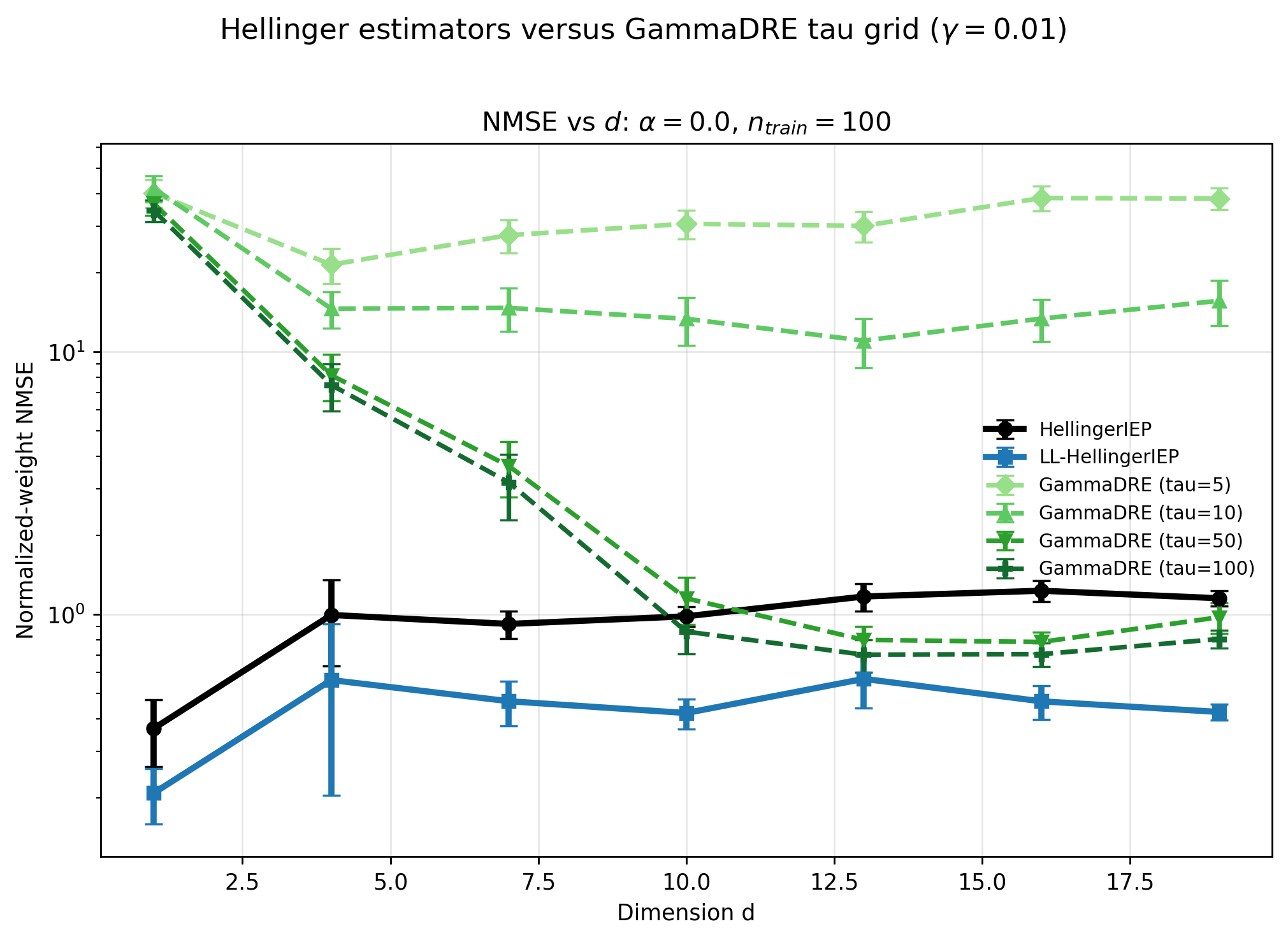}
        & \includegraphics[trim={0 0 0 2.2cm}, clip, width=0.415\textwidth]{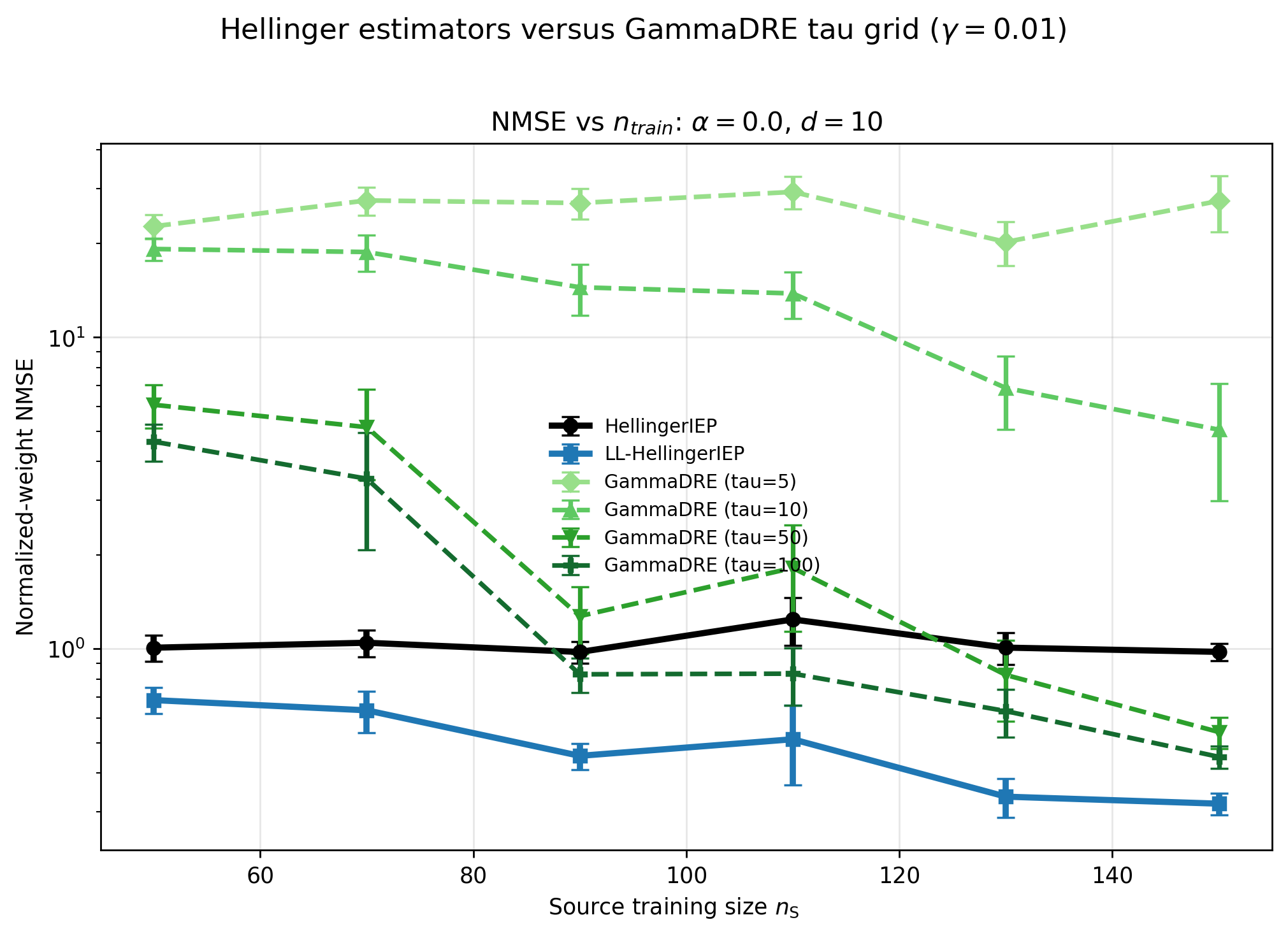}
        \\[-0.15em]
        \rotatebox{90}{\hspace{1cm}\scriptsize \textbf{\(\gamma\)-DRE} \quad \(\alpha=0.3\)}
        & \includegraphics[trim={0 0 0 2.2cm}, clip, width=0.415\textwidth]{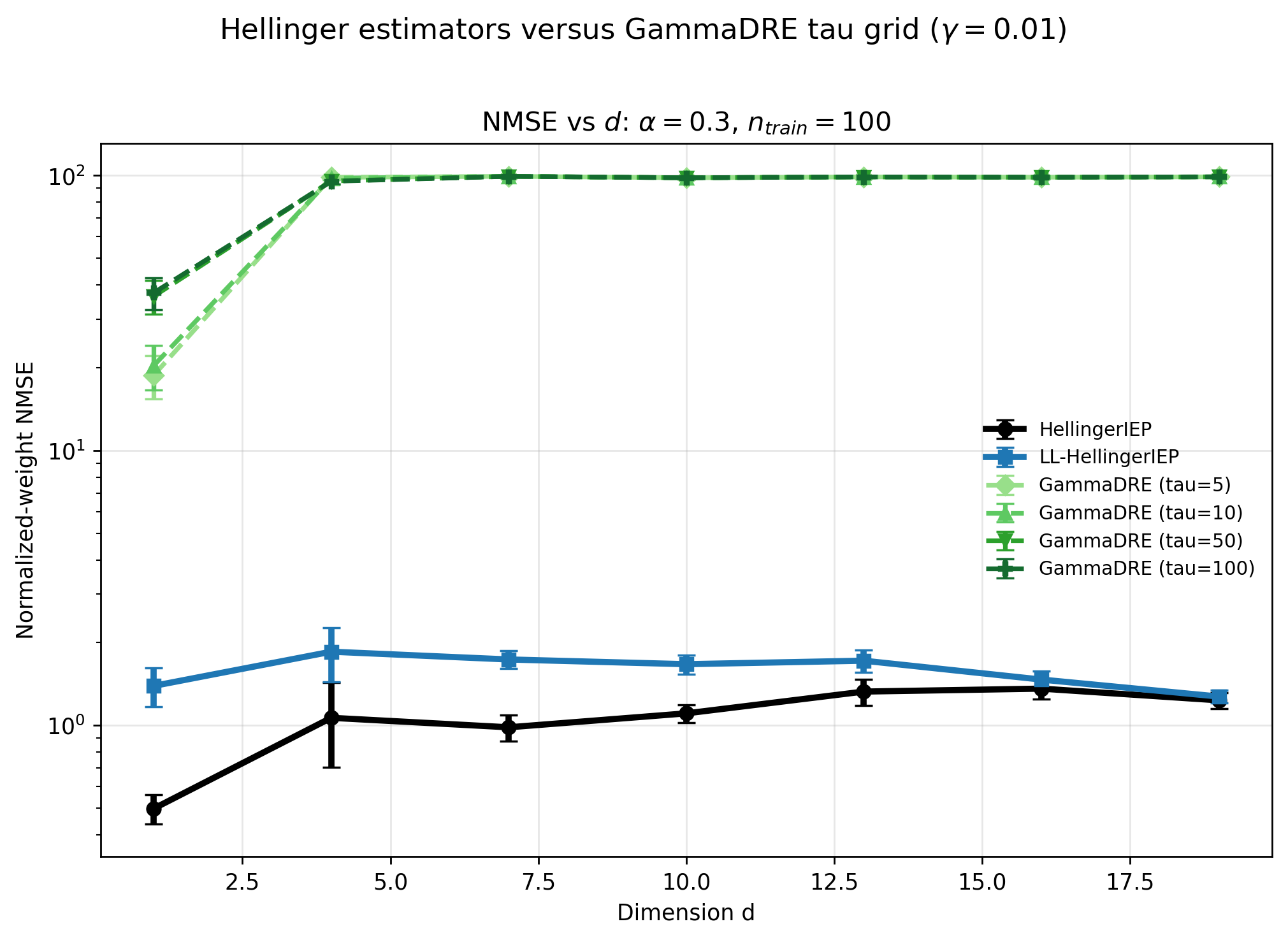}
        & \includegraphics[trim={0 0 0 2.2cm}, clip, width=0.415\textwidth]{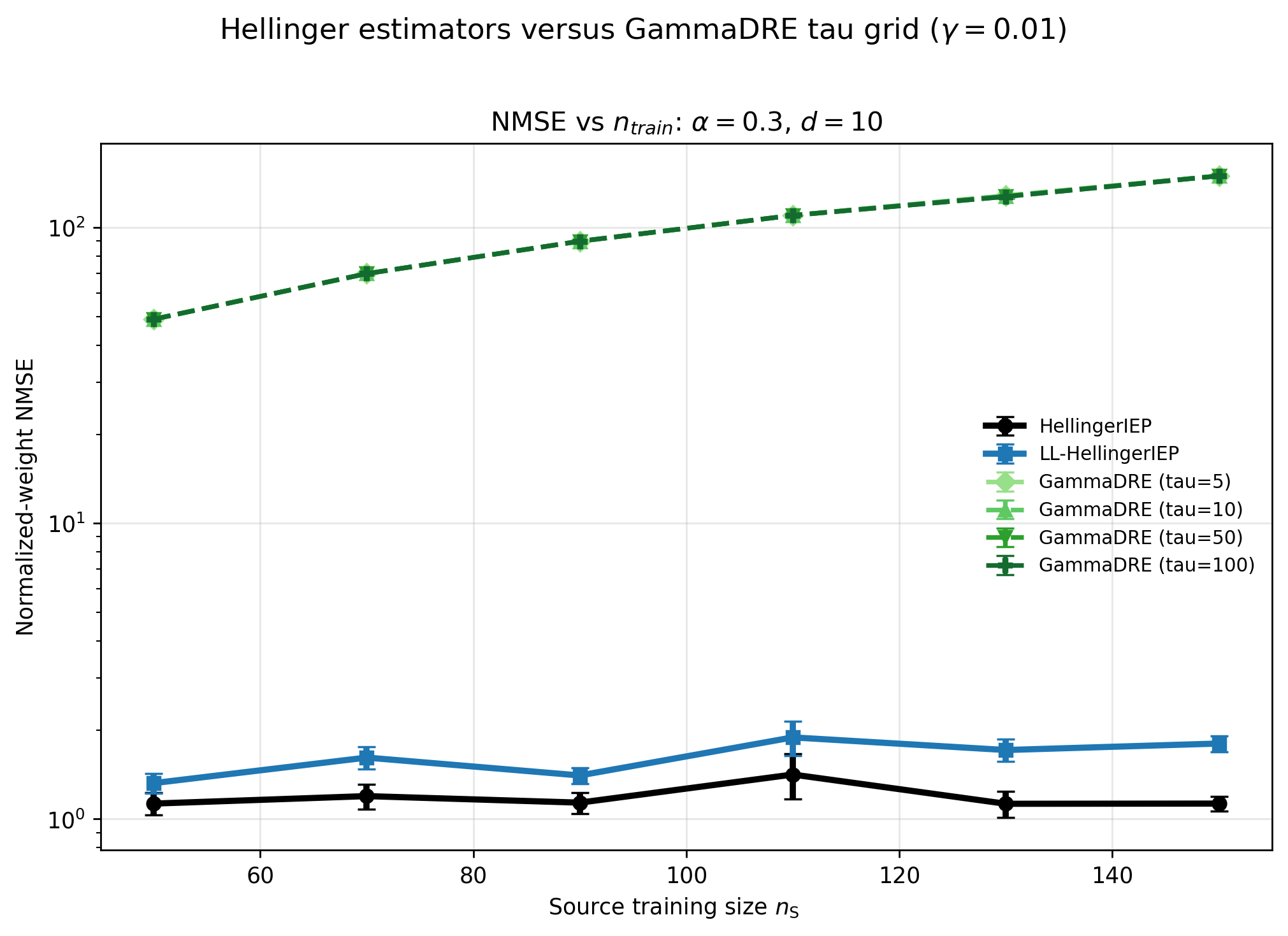}
    \end{tabular}
    \caption{Density-ratio estimation NMSE for HellingerIEP, LL-HellingerIEP, WeightedDRE, and \(\gamma\)-DRE at \(\tau\in\{5,10,50,100\}\), with divergence parameter \(\gamma=0.01\). Columns distinguish varying dimension and varying source sample size; rows distinguish the comparison method and contamination level.}
    \label{fig:weighted_and_gamma_dre_nmse}
\end{figure}

\paragraph{Density-ratio estimation.}
Figure~\ref{fig:weighted_and_gamma_dre_nmse} reports NMSE under the shared density-ratio estimation experiment protocol. In the clean setting, HellingerIEP and LL-HellingerIEP perform comparably to WeightedDRE and \(\gamma\)-DRE and achieve lower NMSE in several configurations. Under \(30\%\) target contamination, HellingerIEP and LL-HellingerIEP remain stable across the dimensions and source sample sizes considered, whereas WeightedDRE and \(\gamma\)-DRE exhibit greater degradation under contamination.

\begin{figure}[!htbp]
    \centering

    \begin{subfigure}{0.32\textwidth}
        \centering
        \includegraphics[trim={0 0 0 2.1cm}, clip, width=\linewidth]{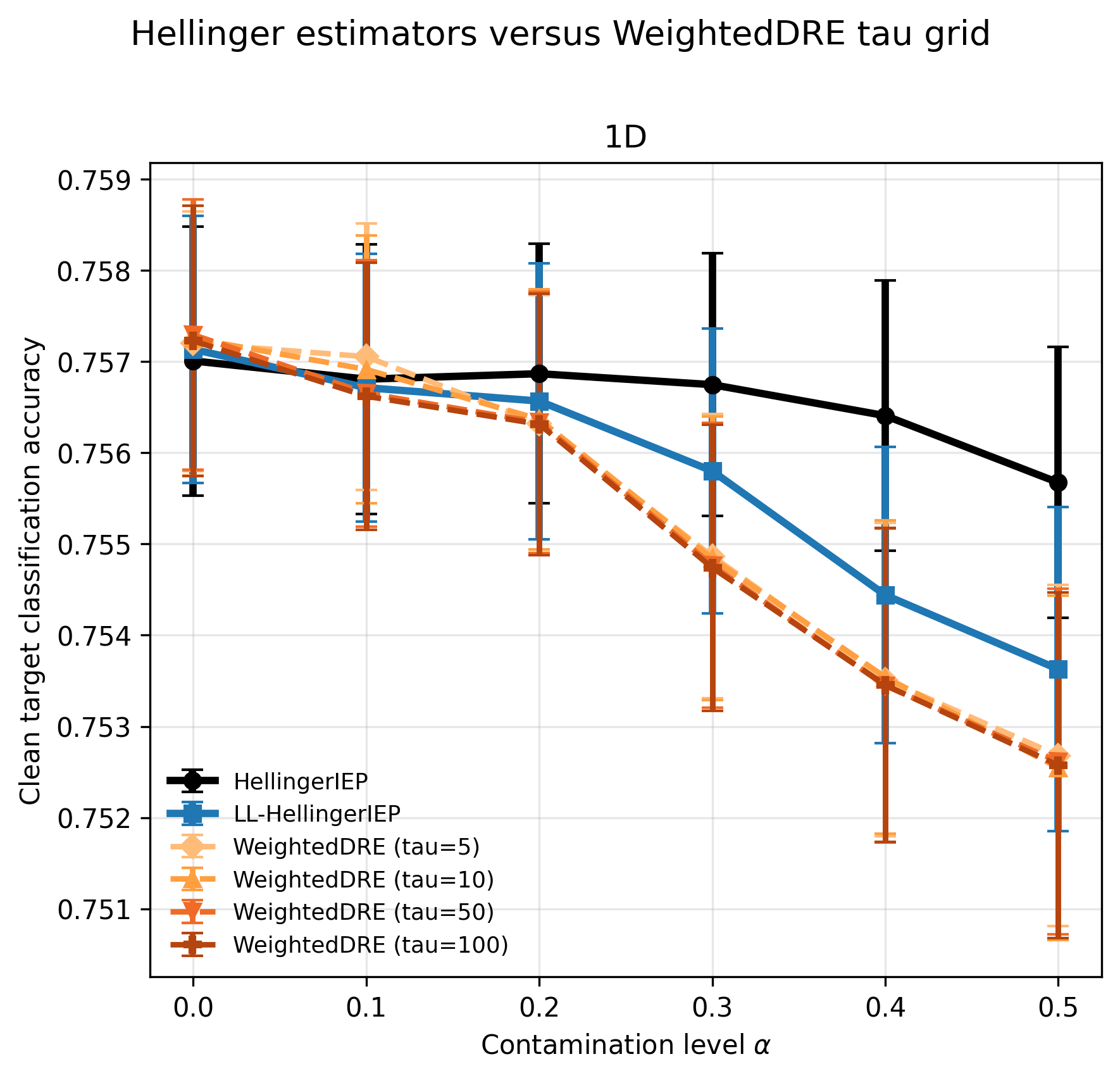}
        \caption{WeightedDRE, \(d=1\)}
    \end{subfigure}
    \begin{subfigure}{0.32\textwidth}
        \centering
        \includegraphics[trim={0 0 0 2.1cm}, clip, width=\linewidth]{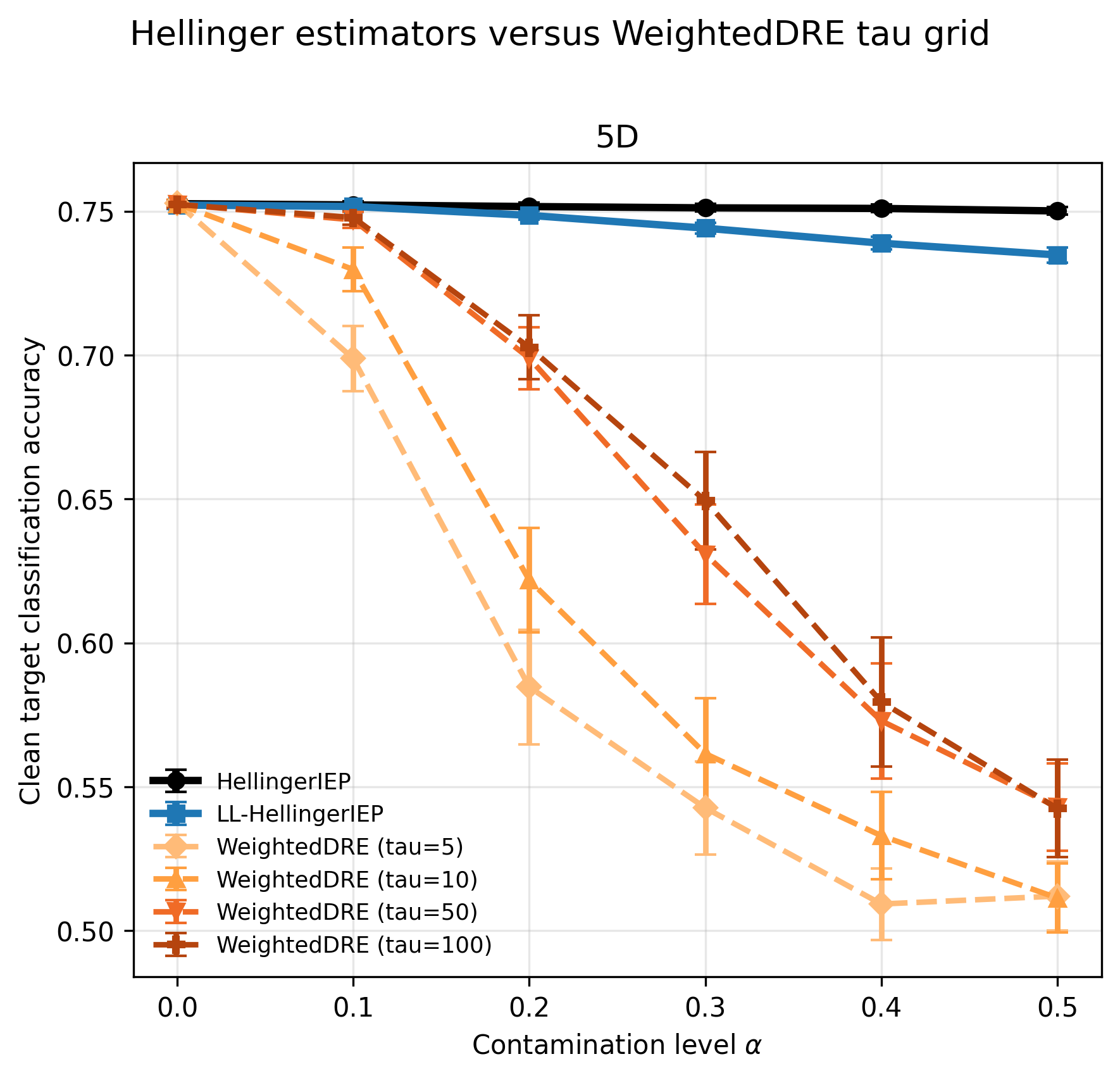}
        \caption{WeightedDRE, \(d=5\)}
    \end{subfigure}
    \begin{subfigure}{0.32\textwidth}
        \centering
        \includegraphics[trim={0 0 0 2.1cm}, clip, width=\linewidth]{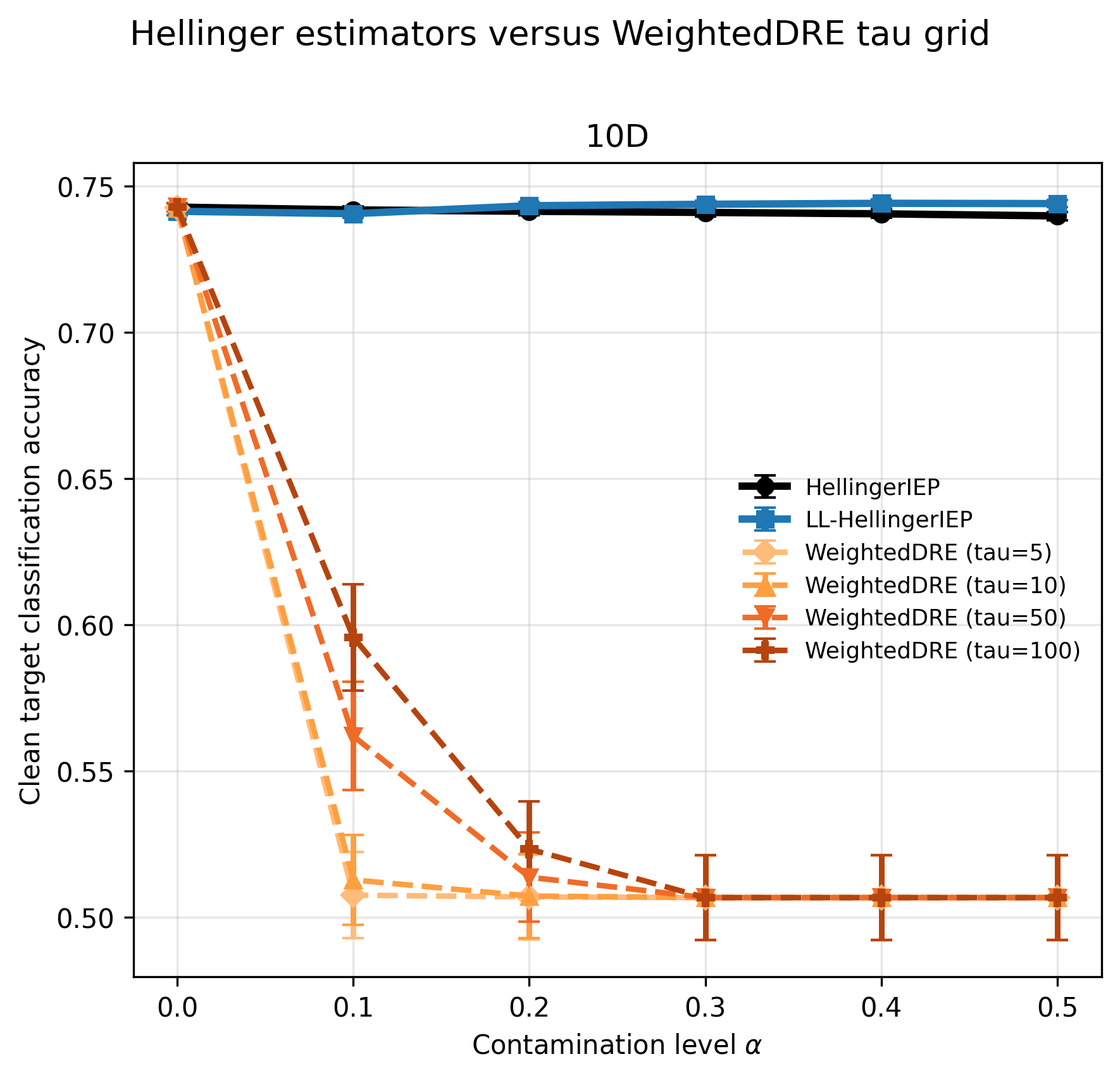}
        \caption{WeightedDRE, \(d=10\)}
    \end{subfigure}

    \vspace{0.4em}

    \begin{subfigure}{0.32\textwidth}
        \centering
        \includegraphics[trim={0 0 0 2.2cm}, clip, width=\linewidth]{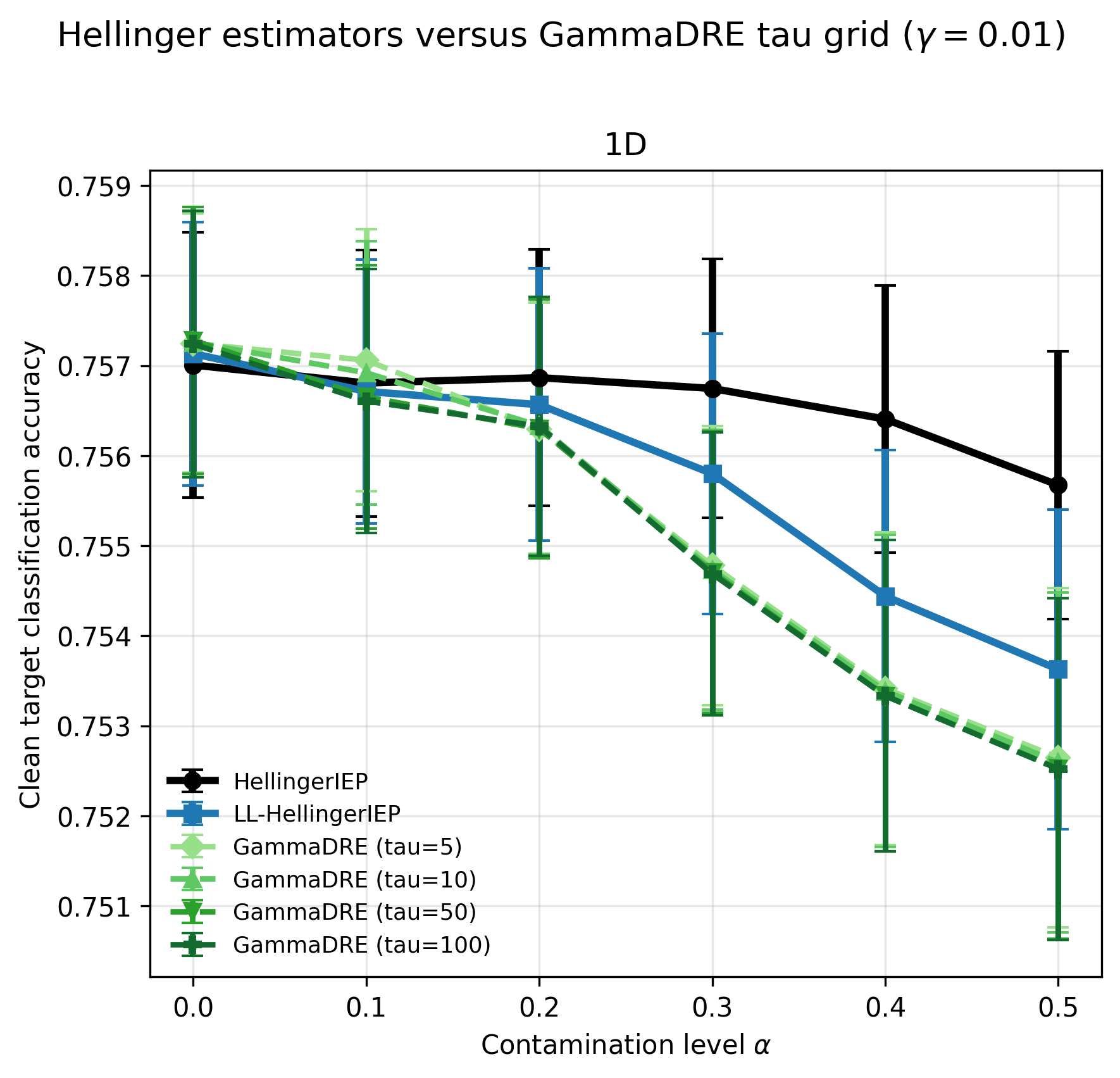}
        \caption{\(\gamma\)-DRE, \(d=1\)}
    \end{subfigure}
    \begin{subfigure}{0.32\textwidth}
        \centering
        \includegraphics[trim={0 0 0 2.2cm}, clip, width=\linewidth]{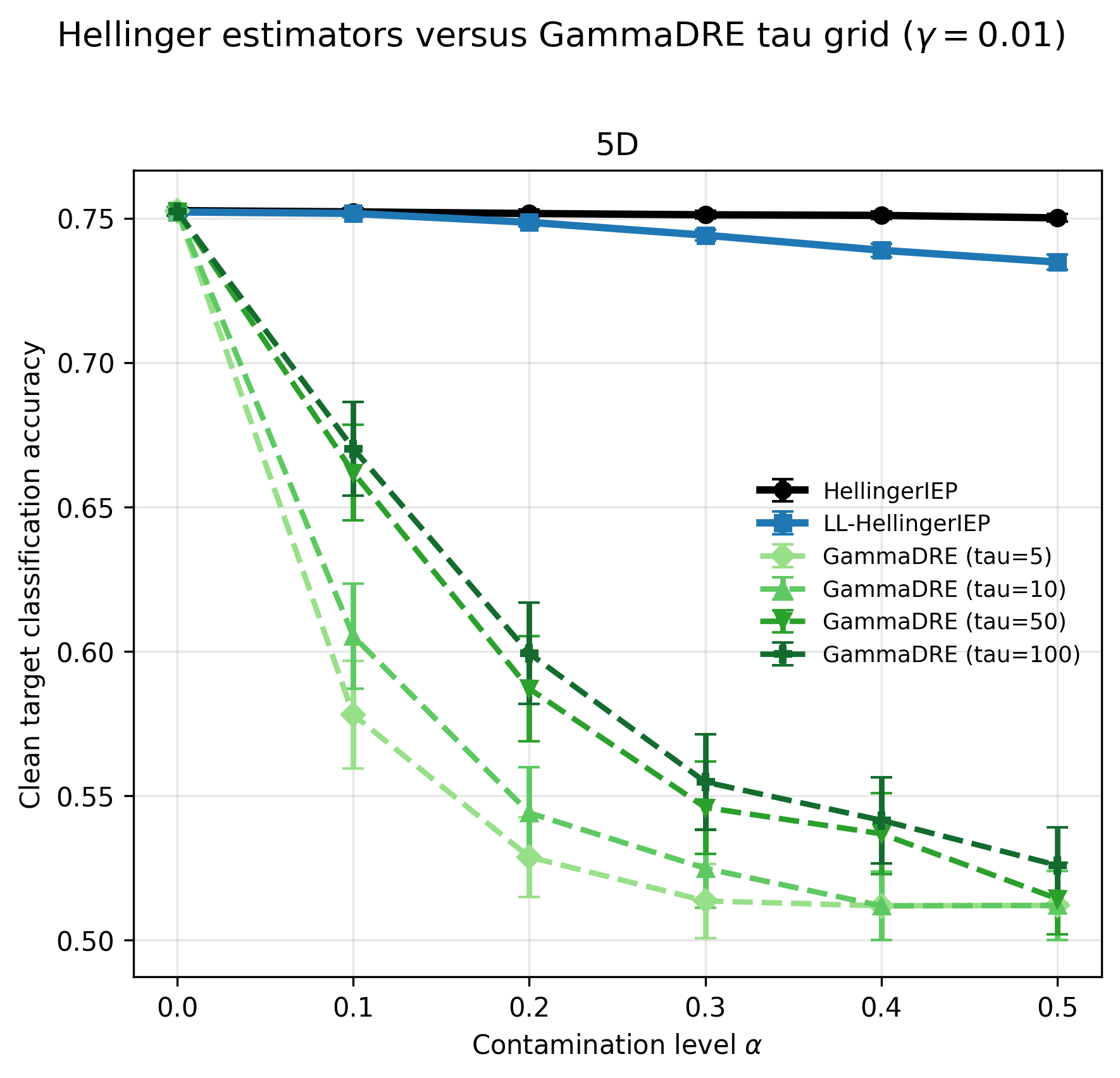}
        \caption{\(\gamma\)-DRE, \(d=5\)}
    \end{subfigure}
    \begin{subfigure}{0.32\textwidth}
        \centering
        \includegraphics[trim={0 0 0 2.2cm}, clip, width=\linewidth]{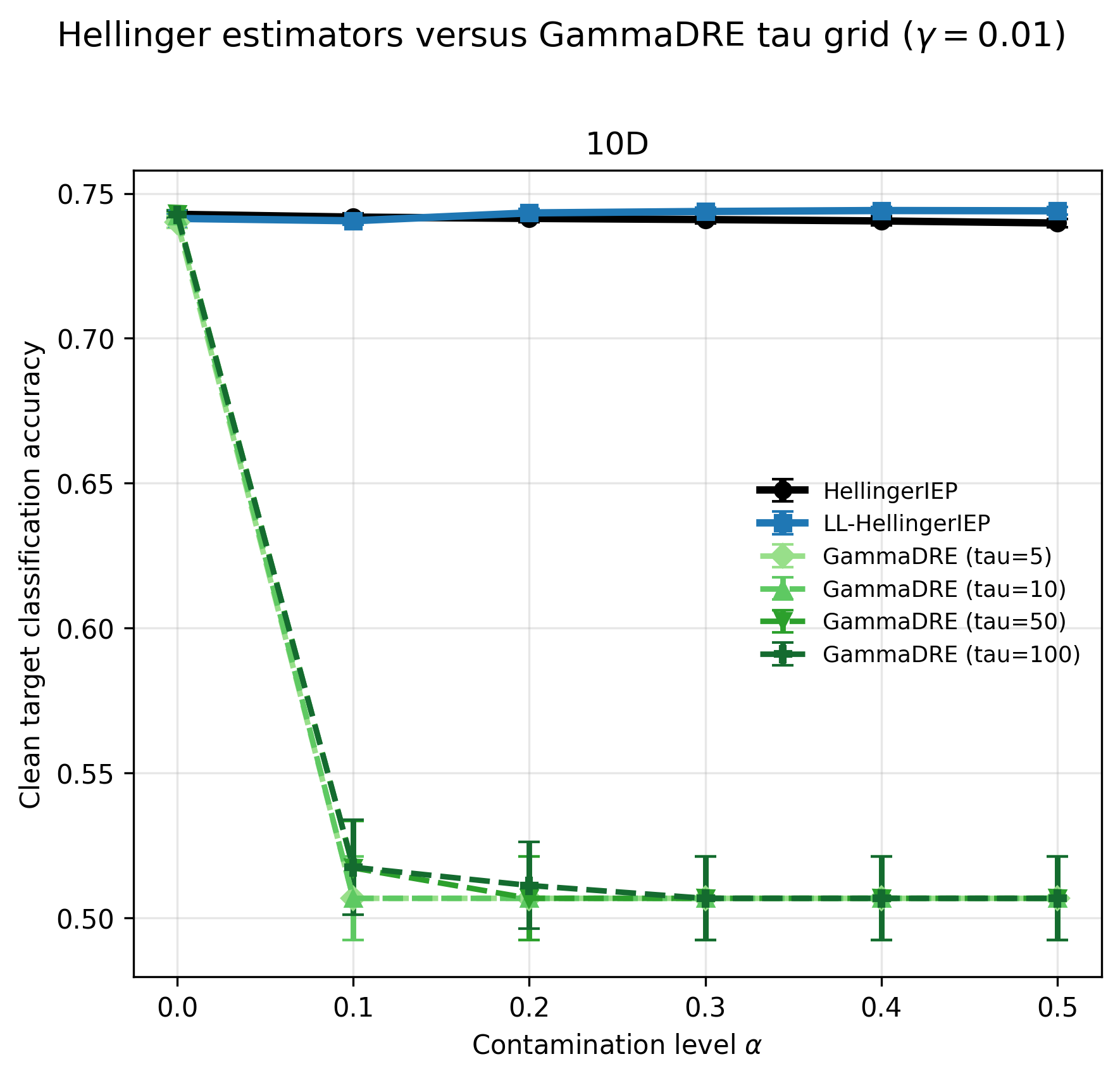}
        \caption{\(\gamma\)-DRE, \(d=10\)}
    \end{subfigure}

    \caption{Target classification accuracy for HellingerIEP, LL-HellingerIEP, WeightedDRE, and \(\gamma\)-DRE under increasing target contamination. The top row compares HellingerIEP and LL-HellingerIEP with WeightedDRE, and the bottom row compares them with \(\gamma\)-DRE. WeightedDRE and \(\gamma\)-DRE use \(\tau\in\{5,10,50,100\}\), with the divergence parameter of \(\gamma\)-DRE fixed at \(\gamma=0.01\). Points denote means and error bars denote standard errors over 50 Monte Carlo replicates.}
    \label{fig:weighted_gamma_downstream}
\end{figure}

\paragraph{Downstream predictive performance.}
Figure~\ref{fig:weighted_gamma_downstream} reports target classification accuracy under the shared downstream protocol. WeightedDRE and \(\gamma\)-DRE deteriorate more rapidly as contamination increases, particularly in higher dimensions. This may be because their weights mainly downweight observations far from the center of the pooled covariate distribution, whereas the contamination considered here lies within the bulk of the data. The contaminated observations therefore receive little downweighting yet still distort the estimated density ratio.

\section{Choice of the Hellinger Divergence within the Power-Divergence Family}
\label{app:divergence_choice}

We briefly discuss why we focus on the Hellinger divergence in our density-ratio objective. The Hellinger divergence is a member of the broader power-divergence family, which provides a one-parameter class of \(f\)-divergences. Let \(r(x)=p(x)/q(x)\). Under the convention used here, the power-divergence is indexed by \(\eta\) and can be written as
\begin{align*}
D_{\eta}(P\|Q) = \frac{1}{\eta(\eta-1)} \mathbb E_Q \left[ r(X)^{\eta} - \eta r(X) + \eta - 1 \right], \qquad \eta \neq 0,1,
\end{align*}
with the cases \(\eta=0\) and \(\eta=1\) obtained by continuity. Different choices of \(\eta\) recover familiar divergences, including forward KL, reverse KL, and \(\chi^2\)-type divergences. In this parameterization, the Hellinger divergence corresponds to the intermediate value \(\eta=1/2\), up to a constant scaling.

\begin{figure}[!htbp]
    \centering
    \includegraphics[trim={0 0 0 0.8cm}, clip, width=0.55\linewidth]{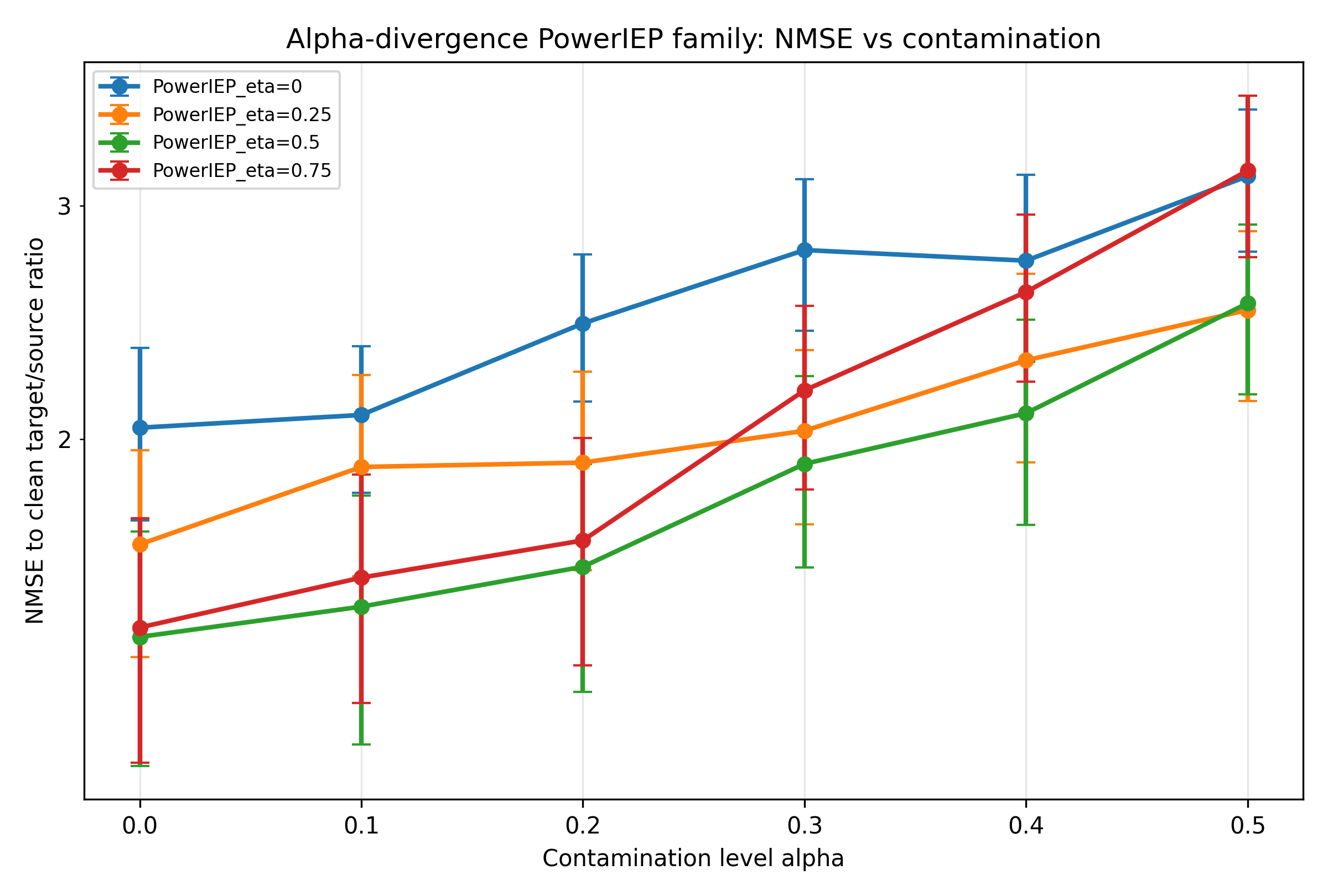}
    \caption{Comparison of power-divergence IEP estimators in the one-dimensional Gaussian density-ratio estimation experiment under target contamination. The parameter \(\eta\) controls the divergence geometry, with \(\eta=1/2\) corresponding to the Hellinger divergence up to constant scaling. The Hellinger choice provides competitive clean-sample performance and remains stable as target contamination increases.}
    \label{fig:power_div}
\end{figure}

This perspective gives a natural ablation study: it lets us ask whether the robustness of HellingerIEP is specific to the Hellinger geometry or is simply a generic consequence of using a power-divergence objective. To examine this question, we use the same one-dimensional Gaussian density-ratio estimation setup as in the main experiment and compare IEP estimators obtained from several choices of \(\eta\), using a common direct kernel parameterization. Figure~\ref{fig:power_div} reports the resulting NMSE under different levels of target contamination.

The results show that the choice of divergence has a substantial effect on robustness. More aggressive choices of \(\eta\) can improve performance under severe contamination but may sacrifice accuracy in clean samples, whereas less robust choices behave more similarly to KL-type objectives and remain sensitive to contaminated target covariates. In this experiment, the Hellinger choice \(\eta=1/2\) provides a balanced trade-off between clean-sample performance and robustness across contamination levels, motivating our focus on HellingerIEP in the main paper.

\section{Dictionary Ablation}
\label{app:dictionary_ablation}

In the main experiments, the kernel centers \(\{c_m\}_{m=1}^M\) are selected from the unlabeled target sample. When this sample is contaminated, some of the selected centers may therefore correspond to contaminated observations. To examine whether the performance of HellingerIEP depends on this choice, we repeat the downstream regression experiment using centers selected from the target sample, the source sample, and a combination of the two.

We use the misspecified regression setting of Appendix~\ref{app:model_misspecification}, where the first covariate follows
\[
X_1^S \sim \tfrac12\mathcal N(2,4)+\tfrac12\mathcal N(-2,4),
\qquad
X_1^T \sim \tfrac12\mathcal N(1,2)+\tfrac12\mathcal N(-1,2).
\]
The remaining covariates satisfy \(X_j^S,X_j^T\overset{\mathrm{i.i.d.}}{\sim}\mathcal N(0,1)\) for \(j=2,\ldots,d\), and the response is generated in both domains according to
\[
Y=1.5X_1+0.10X_1^2+\varepsilon,
\qquad
\varepsilon\sim\mathcal N(0,1).
\]
The downstream predictor is a weighted linear regression model that omits the quadratic term. For each replicate, we generate \(n_S=300\) labeled source observations, \(n_T=300\) unlabeled target observations, and an independent clean target test set of size \(3000\), with \(d\in\{1,5,10\}\).

In addition to the clean setting, we consider target contamination at two locations. We replace \(30\%\) of the unlabeled target covariate vectors with draws from \(\mathcal N(z e_1,0.001^2I_d)\), where \(e_1\) is the first standard basis vector. The location \(z=0\) lies near the center of both distributions, whereas \(z=6\) lies in a region where the clean target density is negligible and the source density is small but nonzero. The source, clean target, and test samples are shared across the two contamination locations within each replicate.

Each dictionary contains \(M=100\) centers. The target dictionary uses centers drawn from the observed, possibly contaminated, target sample; the source dictionary uses centers drawn from the source sample; and the pooled dictionary uses \(50\) centers from each sample. Within each replicate and dictionary construction, all methods receive the same candidate centers, although KLIEP retains its screening of centers with negligible source kernel mass. Each method selects its bandwidth and regularization parameter (where applicable) by its own cross-validation criterion over a common grid. We compare HellingerIEP, KLIEP, uLSIF, and RuLSIF, together with the source-only predictor and the predictor weighted by the oracle clean density ratio. Each configuration is repeated over 100 Monte Carlo replicates.

\begin{figure}[!htbp]
    \centering
    \includegraphics[width=0.9\textwidth]{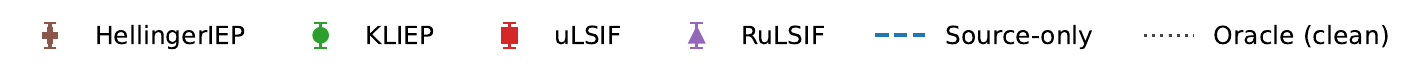}

    \vspace{0.3em}

    \begin{subfigure}{0.32\textwidth}
      \centering
      \includegraphics[width=\linewidth]{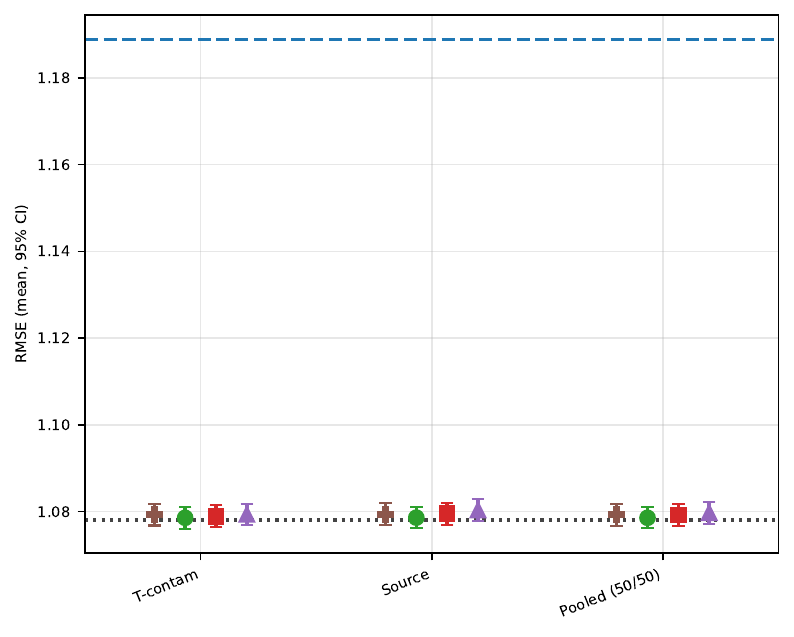}
      \caption{Clean (\(\alpha=0\)), \(d=1\)}
    \end{subfigure}
    \hfill
    \begin{subfigure}{0.32\textwidth}
      \centering
      \includegraphics[width=\linewidth]{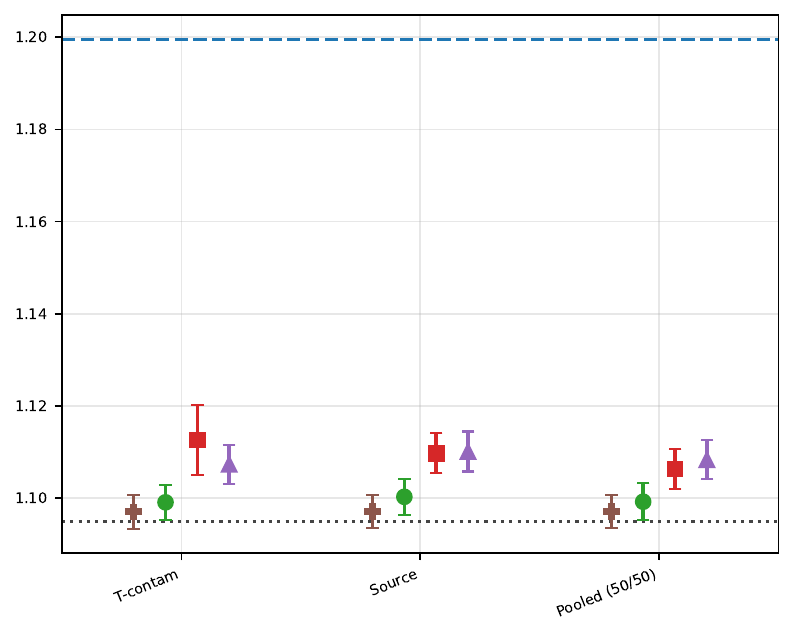}
      \caption{Clean (\(\alpha=0\)), \(d=5\)}
    \end{subfigure}
    \hfill
    \begin{subfigure}{0.32\textwidth}
      \centering
      \includegraphics[width=\linewidth]{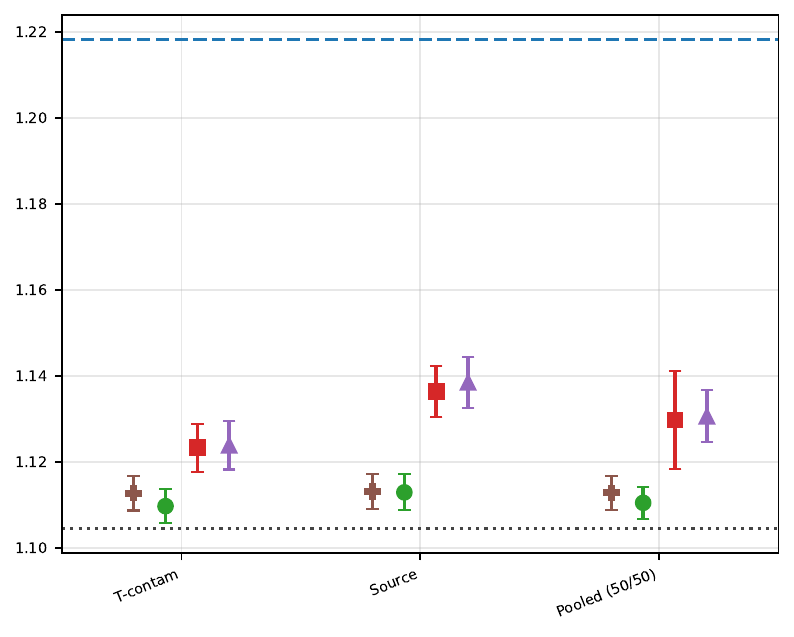}
      \caption{Clean (\(\alpha=0\)), \(d=10\)}
    \end{subfigure}

    \vspace{0.5em}

    \begin{subfigure}{0.32\textwidth}
      \centering
      \includegraphics[width=\linewidth]{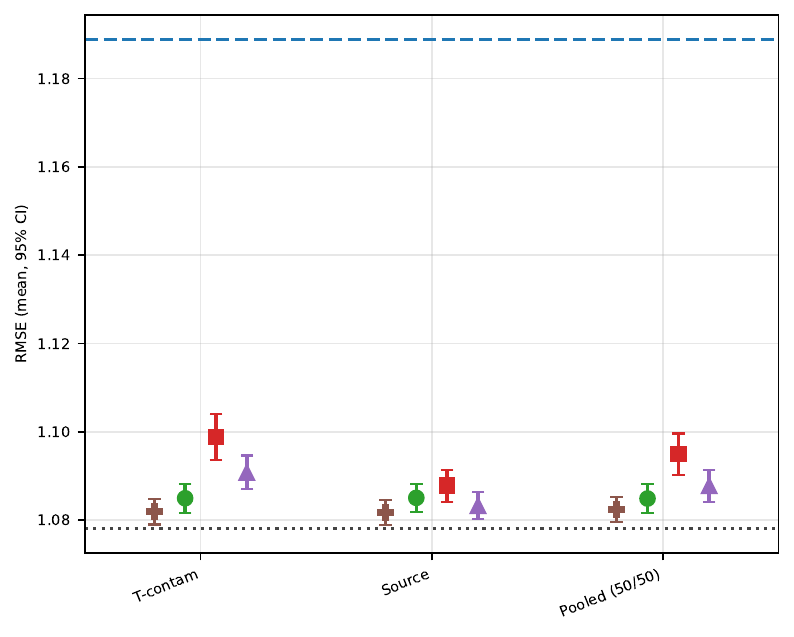}
      \caption{\(z=0\), \(\alpha=0.3\), \(d=1\)}
    \end{subfigure}
    \hfill
    \begin{subfigure}{0.32\textwidth}
      \centering
      \includegraphics[width=\linewidth]{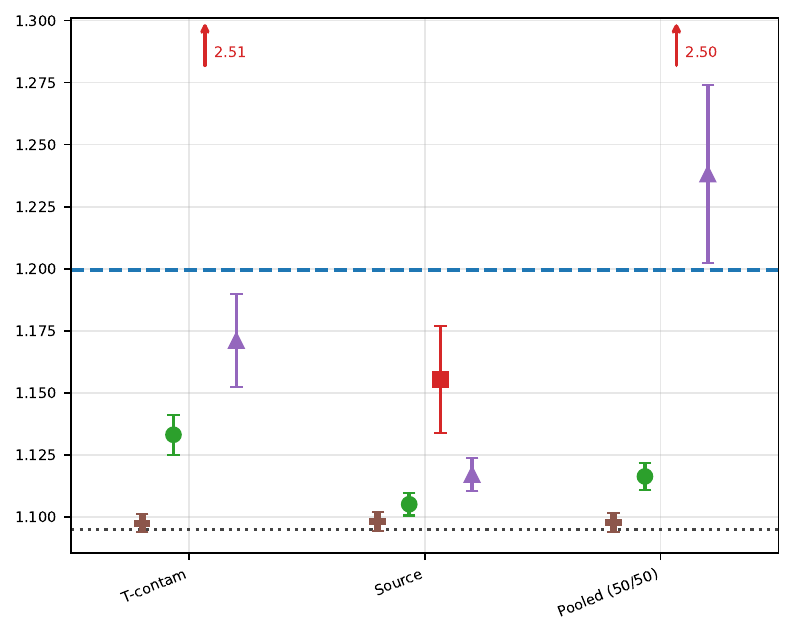}
      \caption{\(z=0\), \(\alpha=0.3\), \(d=5\)}
    \end{subfigure}
    \hfill
    \begin{subfigure}{0.32\textwidth}
      \centering
      \includegraphics[width=\linewidth]{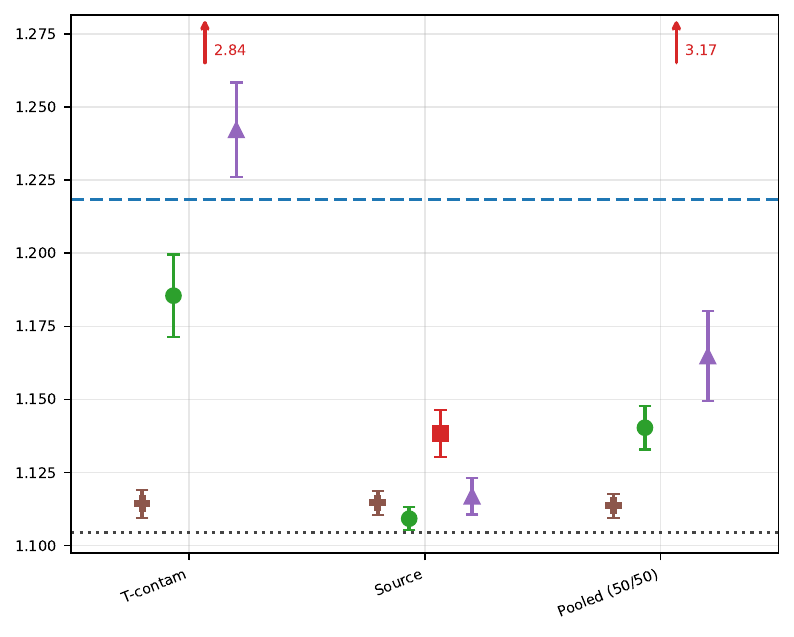}
      \caption{\(z=0\), \(\alpha=0.3\), \(d=10\)}
    \end{subfigure}

    \vspace{0.5em}

    \begin{subfigure}{0.32\textwidth}
      \centering
      \includegraphics[width=\linewidth]{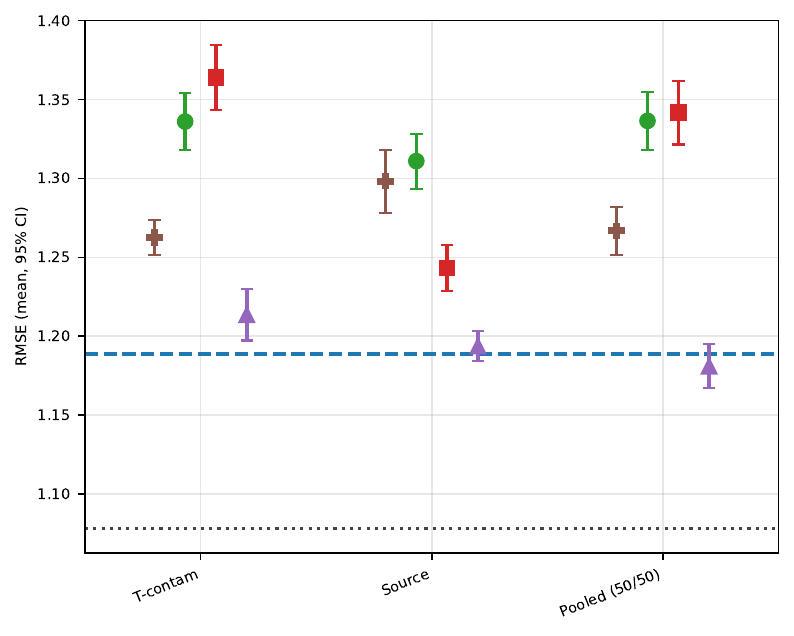}
      \caption{\(z=6\), \(\alpha=0.3\), \(d=1\)}
    \end{subfigure}
    \hfill
    \begin{subfigure}{0.32\textwidth}
      \centering
      \includegraphics[width=\linewidth]{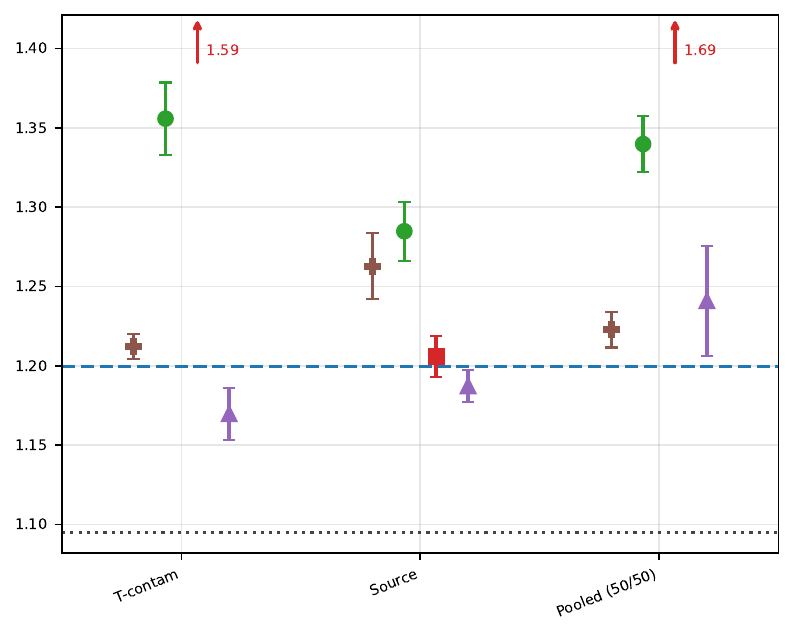}
      \caption{\(z=6\), \(\alpha=0.3\), \(d=5\)}
    \end{subfigure}
    \hfill
    \begin{subfigure}{0.32\textwidth}
      \centering
      \includegraphics[width=\linewidth]{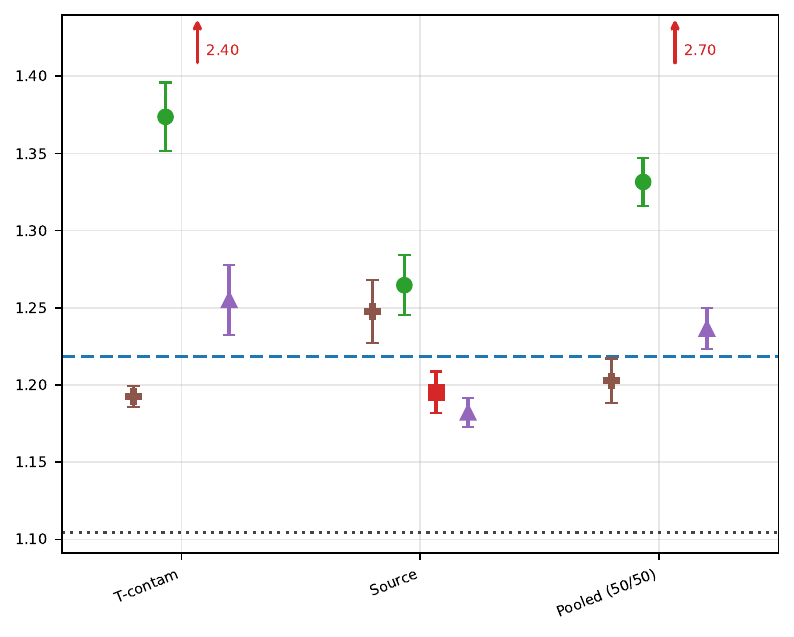}
      \caption{\(z=6\), \(\alpha=0.3\), \(d=10\)}
    \end{subfigure}

    \caption{Downstream target RMSE using target, source, and pooled kernel dictionaries for \(d\in\{1,5,10\}\). The top row shows the clean setting, and the middle and bottom rows show \(30\%\) target contamination at \(z=0\) and \(z=6\), respectively. The horizontal axis indicates the dictionary construction. Dashed and dotted lines indicate the source-only and oracle-weighted predictors, respectively. Points denote means and error bars denote \(95\%\) confidence intervals over 100 Monte Carlo replicates.}
    \label{fig:dictionary_ablation}
\end{figure}

Figure~\ref{fig:dictionary_ablation} shows that the choice of dictionary has relatively little effect in the clean setting. Under contamination at \(z=0\), HellingerIEP achieves the lowest RMSE across the dictionaries and dimensions considered, remaining close to the oracle-weighted predictor. Its performance also changes little across dictionary constructions, whereas the competing methods are more sensitive to the choice of centers. These results indicate that the advantage of HellingerIEP in this setting does not depend on selecting centers from the contaminated target sample.

The comparison changes when contamination is located at \(z=6\). HellingerIEP continues to outperform KLIEP and uLSIF, but RuLSIF achieves lower RMSE in some configurations, and no method consistently improves on the source-only predictor. In regions with little source probability mass, contamination is difficult to distinguish from a genuine increase in target probability mass, potentially producing large fitted ratios for nearby source observations. This highlights a trade-off between adaptation and stability. RuLSIF's relative-ratio construction may offer an advantage in this setting, as its relative ratio is bounded above by \(10\) when the relative-density-ratio parameter is fixed at \(0.1\). However, this bound comes at the cost of changing the weighting target, and RuLSIF exhibits higher RMSE in the clean setting.

\paragraph{Sensitivity to the choice of centers.}
To quantify the sensitivity to dictionary construction, we compute the coefficient of variation of downstream RMSE across the three dictionaries within each replicate:
\[
\mathrm{CV}_{s,m,r}
=
\frac{
\operatorname{SD}_{c\in\mathcal C}
\left(\mathrm{RMSE}_{s,m,c,r}\right)
}{
\frac{1}{3}\sum_{c\in\mathcal C}\mathrm{RMSE}_{s,m,c,r}
},
\]
where \(\mathcal C\) contains the target, source, and pooled dictionaries, and \(s\), \(m\), and \(r\) index the experimental setting, method, and replicate, respectively. The standard deviation is computed across the three dictionaries. For each contamination regime, we average these coefficients over \(d\in\{1,5,10\}\) within each replicate, and then report the mean and \(95\%\) confidence interval across the 100 replicates. Each method is re-tuned for every dictionary construction. Five KLIEP fits failed to converge (four in the clean setting with \(d=10\) and one at \(z=0\) with \(d=1\)); the corresponding settings are excluded from the affected replicate averages.

Table~\ref{tab:cv-centering-by-regime} confirms the stability observed in Figure~\ref{fig:dictionary_ablation}. HellingerIEP has the lowest variation across dictionary constructions in all three regimes. In the clean setting, its average coefficient of variation is only \(0.07\%\), compared with \(0.23\%\) for KLIEP, \(0.59\%\) for uLSIF, and \(0.38\%\) for RuLSIF. Under contamination at \(z=0\), HellingerIEP remains stable at \(0.18\%\), whereas the corresponding variation increases to \(1.77\%\) for KLIEP, \(26.47\%\) for uLSIF, and \(3.98\%\) for RuLSIF. At \(z=6\), the variation of HellingerIEP increases to \(3.00\%\), but remains below that of the competing methods. Thus, even in settings where HellingerIEP does not achieve the lowest RMSE, its downstream performance is less sensitive to the choice of kernel centers.

\begin{table}[!htbp]
  \centering
  \caption{Coefficient of variation of downstream target RMSE across target, source, and pooled dictionaries, averaged over \(d\in\{1,5,10\}\) within each contamination regime. Entries are percentages, reported as means with \(95\%\) confidence intervals over 100 Monte Carlo replicates. Lower values indicate less sensitivity to dictionary construction; the lowest value in each column is in bold.}
  \label{tab:cv-centering-by-regime}
  \begin{tabular}{lccc}
    \toprule
    & Uncontaminated & \multicolumn{2}{c}{Contamination (\(\alpha=0.3\))} \\
    \cmidrule(lr){3-4}
    Method & \(\alpha=0\) & \(z=0\) & \(z=6\) \\
    \midrule
    HellingerIEP
      & \textbf{0.07} [0.05, 0.08]
      & \textbf{0.18} [0.14, 0.22]
      & \textbf{3.00} [2.60, 3.40] \\
    KLIEP
      & 0.23 [0.19, 0.27]
      & 1.77 [1.54, 1.99]
      & 4.49 [4.05, 4.92] \\
    uLSIF
      & 0.59 [0.41, 0.76]
      & 26.47 [25.31, 27.62]
      & 20.02 [19.02, 21.02] \\
    RuLSIF
      & 0.38 [0.32, 0.45]
      & 3.98 [3.49, 4.46]
      & 3.94 [3.49, 4.39] \\
    \bottomrule
  \end{tabular}
\end{table}

\section{Sensitivity of the Fitted Density Ratio}
\label{app:fitted_ratio_sensitivity}

Proposition~\ref{prop:estimator_sensitivity} describes how the target-score contribution depends on the fitted density ratio. The sensitivity of the estimator also depends on the centering term, the constraints, and the curvature of the estimation criterion. We therefore examine the perturbation of the fitted density ratio directly, accounting for these additional components.

For a fixed kernel dictionary and fixed hyperparameters, let \(\widehat\beta_\varepsilon\) denote the fitted coefficients when the empirical target distribution \(P_{n,T}\) is replaced by \((1-\varepsilon)P_{n,T}+\varepsilon\Delta_z\). Let \(F=\{m:\widehat\beta_m>0\}\) denote the free coordinates; if the fitted solution is interior, then \(F=\{1,\ldots,M\}\). Under local active-set stability, for example under strict complementarity, the derivative is obtained by restricting the score and Hessian to \(F\), while the active coordinates have zero derivative. Under the conditions of Proposition~\ref{prop:estimator_sensitivity}, the derivative on the free coordinates is
\[
\dot\beta_F(z)=-A_{FF}^{-1}\bigl\{\psi(z)-P_{n,T}\psi\bigr\}_F,
\]
where \(A\) is the Hessian of the empirical criterion. For KLIEP, we differentiate the corresponding reduced KKT system, including the source-normalization constraint.

Since the coefficient parameterizations differ across methods, we compare their effects on the fitted density ratio. Let \(\tilde w=w/P_{n,S}w\) denote the normalized ratio. Here \(P_{n,S}\) denotes the empirical source distribution, so that \(\tilde w\) has mean one over the source sample and the \(L_2(P_{n,S})\) norm is computed over the source observations. We measure its local sensitivity by
\[
\mathcal I(z)=\left\|\left.\frac{\mathrm d\tilde w}{\mathrm d\varepsilon}\right|_{\varepsilon=0}\right\|_{L_2(P_{n,S})}.
\]
We also add one target observation at \(z\), refit the estimator with the same dictionary and hyperparameters, and compute
\[
\mathcal I^{\mathrm{refit}}(z)=(n_T+1)\bigl\|\tilde w^{(z)}-\tilde w\bigr\|_{L_2(P_{n,S})},
\]
where \(\tilde w^{(z)}\) is the normalized ratio after refitting. The factor \(n_T+1\) accounts for the contamination proportion introduced by adding one observation. This provides a finite-perturbation comparison with the local derivative. Both calculations are conditional on the selected dictionary and hyperparameters, which are held fixed during differentiation; they measure the local fitted-ratio perturbation of the selected estimator, not the derivative of the complete center-selection and cross-validation pipeline.

We use the one-dimensional misspecified regression design of Appendix~\ref{app:model_misspecification}, with \(n_S=n_T=300\), and vary the contamination location \(z\) over \([-10,10]\). Each method first selects its bandwidth and regularization parameter (where applicable) by cross-validation, and these choices are then held fixed when computing the derivative and refit. The experiment is repeated over 20 Monte Carlo replicates. 

As a numerical check, the analytical derivative agrees with central finite differences, with a largest relative error of \(5.7\times10^{-6}\). It also agrees closely with the exact one-point refit for \(|z|\le4\), with median ratios between the two sensitivity measures ranging from \(0.999\) to \(1.008\) across methods.

\begin{figure}[!htbp]
    \centering
    \includegraphics[width=0.8\linewidth]{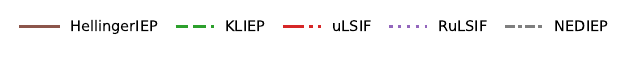}

    \vspace{0.3em}

    \begin{subfigure}{0.44\textwidth}
      \centering
      \includegraphics[width=\linewidth]{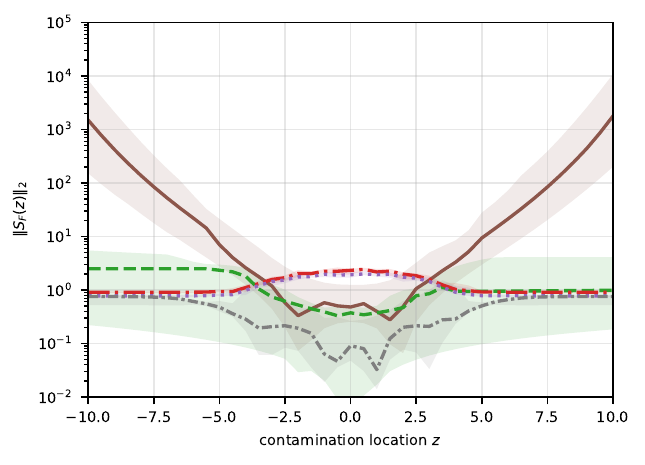}
      \caption{Centered score \(\|\{\psi(z)-P_{n,T}\psi\}_F\|_2\).}
    \end{subfigure}
    \hspace{0.5cm}
    \begin{subfigure}{0.44\textwidth}
      \centering
      \includegraphics[width=\linewidth]{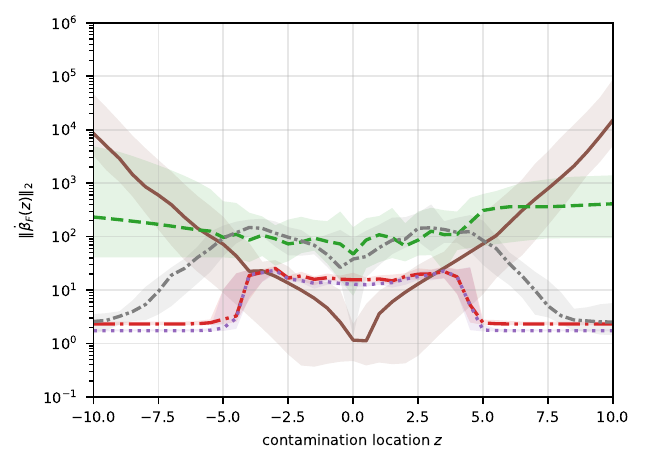}
      \caption{Coefficient perturbation \(\|\dot\beta_F(z)\|_2\).}
    \end{subfigure}

    \vspace{0.4em}

    \begin{subfigure}{0.44\textwidth}
      \centering
      \includegraphics[width=\linewidth]{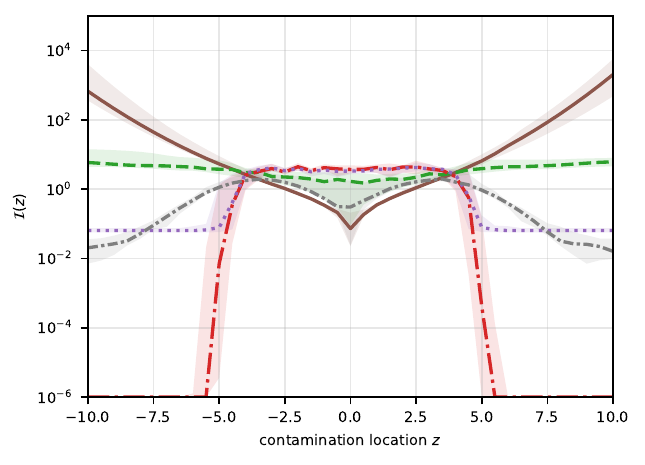}
      \caption{Fitted-ratio derivative \(\mathcal I(z)\).}
    \end{subfigure}
    \hspace{0.5cm}
    \begin{subfigure}{0.44\textwidth}
      \centering
      \includegraphics[width=\linewidth]{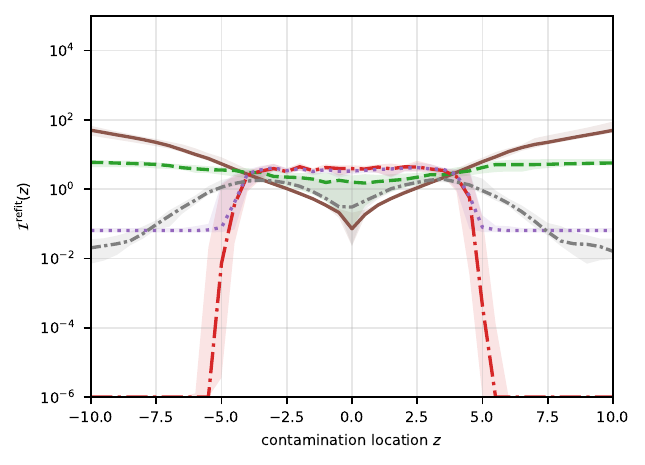}
      \caption{Exact one-point refit \(\mathcal I^{\mathrm{refit}}(z)\).}
    \end{subfigure}

 \caption{Sensitivity of the fitted density ratio as a function of the contamination location \(z\), with hyperparameters selected by cross-validation and held fixed during perturbation. The centered score and coefficient perturbation depend on the parameterization and are therefore not comparable across methods, whereas the fitted-ratio derivative and exact one-point refit permit comparison across methods. Lines denote medians and shaded bands denote interquartile ranges over 20 Monte Carlo replicates (lower is less sensitive).}
    \label{fig:fitted_ratio_sensitivity}
\end{figure}

Figure~\ref{fig:fitted_ratio_sensitivity} reports the centered score, coefficient perturbation, fitted-ratio derivative, and exact one-point refit for HellingerIEP, KLIEP, uLSIF, RuLSIF, and NEDIEP. The centered score and coefficient perturbation depend on the parameterization, so their magnitudes cannot be compared directly across methods. The fitted-ratio measures show that curvature substantially affects the size of the perturbation, confirming that the target-score contribution alone does not determine estimator sensitivity.

In this experiment, HellingerIEP is the least sensitive method near the center of the target distribution, where the clean density ratio is relatively large, and the most sensitive in regions where the ratio is small. Its fitted-ratio sensitivity grows rapidly as the contamination location moves into the tails, whereas that of NEDIEP remains bounded over the range considered. uLSIF shows the opposite pattern to HellingerIEP: it is highly sensitive to contamination near the target center and nearly insensitive to contamination outside the effective support of the source sample. KLIEP's sensitivity varies comparatively little with the contamination location. NEDIEP lies between HellingerIEP and uLSIF, combining moderate sensitivity near the center with bounded sensitivity in the tails. These results are consistent with the nonuniform score behavior discussed in Section~\ref{sec:theoretical}, while also showing the importance of curvature and hyperparameter selection in determining the sensitivity of the fitted estimator.

\section{Effect of Contamination Location and Type}
\label{app:contamination_location}

We next examine how the location and distribution of target contamination affect density-ratio estimation and downstream prediction. Section~\ref{sec:theoretical} shows that the Hellinger target score attenuates added-point contributions in high-ratio regions but has a singularity as the fitted ratio approaches zero. This suggests that its empirical performance may depend on where the contaminated observations occur. We investigate this dependence using localized contamination under correctly specified and misspecified regression models, followed by heavy-tailed contamination.

\subsection{Localized Contamination under a Correctly Specified Model}
\label{app:contamination_location_wellspecified}

We first use the one-dimensional regression setting of Appendix~\ref{app:downstream_reg}, with \(n_S=n_T=100\) and an independent clean target test set of size \(2000\). We replace \(30\%\) of the unlabeled target covariates with draws from \(\mathcal N(\mu,0.001^2)\) and vary \(\mu\) from \(-4\) to \(4\). For each contamination location, we evaluate density-ratio estimation using NMSE against the clean oracle weights and downstream prediction using target regression RMSE. 

\begin{figure}[ht]
    \centering
    \begin{subfigure}{0.48\textwidth}
      \centering
      \includegraphics[trim={0 0 0 1.2cm}, clip, width=6.5cm]{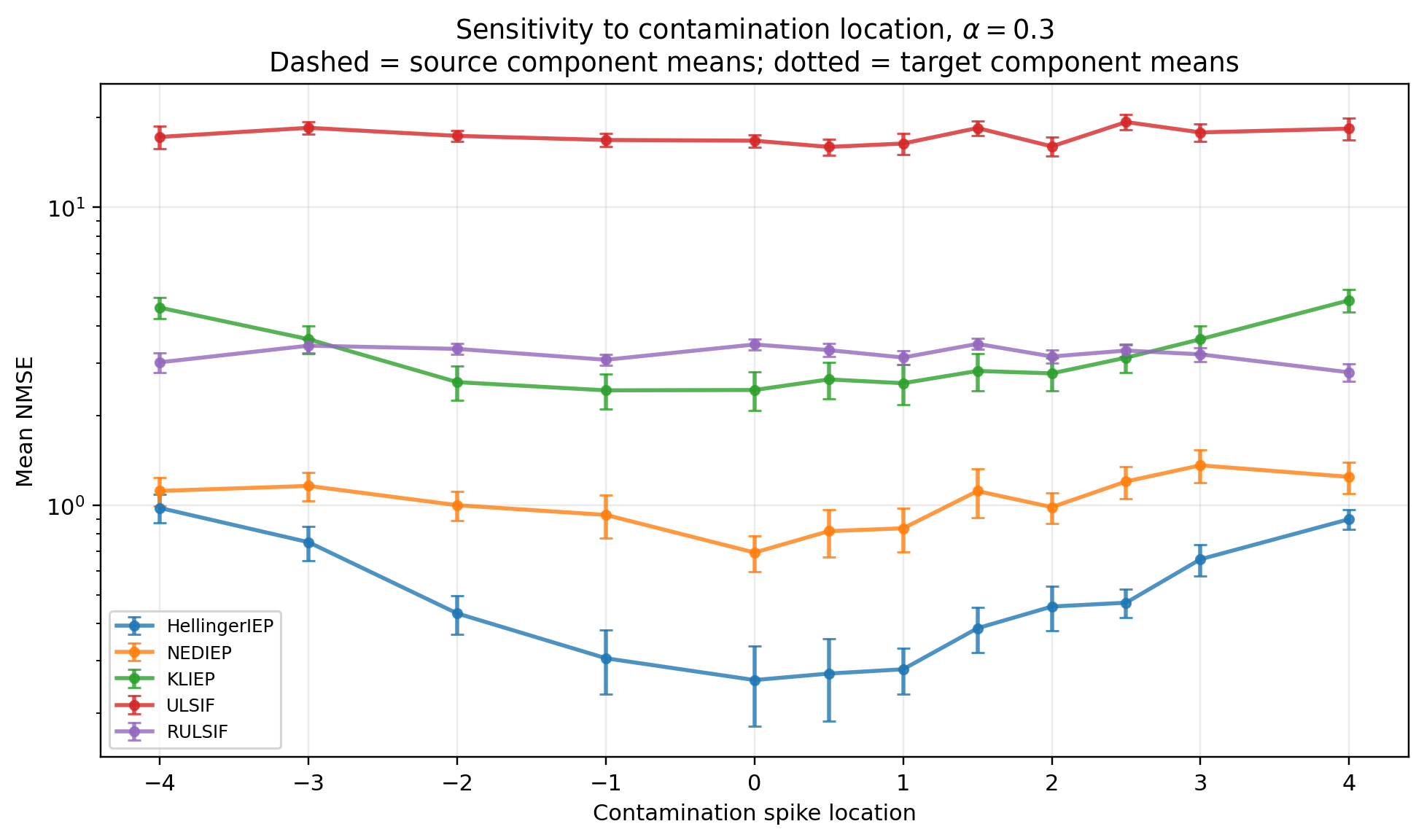}
      \caption{Density-ratio estimation NMSE.}
    \end{subfigure}
    \begin{subfigure}{0.48\textwidth}
      \centering
      \includegraphics[trim={0 0 0 1.2cm}, clip, width=6.5cm]{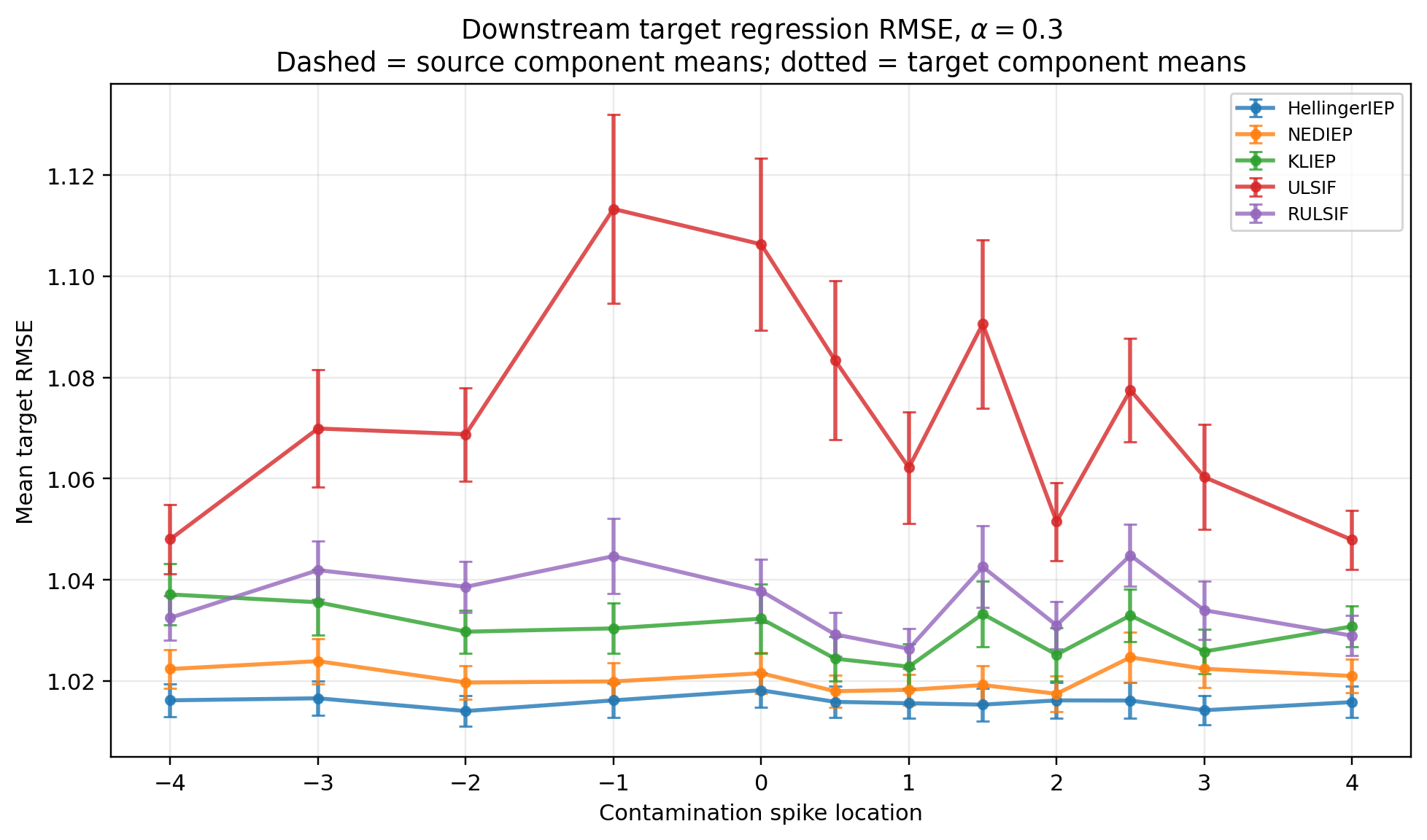}
      \caption{Downstream regression RMSE.}
    \end{subfigure}
    \caption{Effect of target contamination location on density-ratio estimation and downstream regression under a correctly specified model. We replace \(30\%\) of the target covariates with samples from \(\mathcal N(\mu,0.001^2)\) and vary \(\mu\) from \(-4\) to \(4\). Lower values indicate better performance for both metrics. Points denote means and error bars denote standard errors over 50 Monte Carlo replicates.}
    \label{fig:contam_loc}
\end{figure}

Figure~\ref{fig:contam_loc} shows that contamination near the center, where both domains place substantial probability mass, is more damaging than contamination in the tails over the range considered. Across the contamination locations considered, HellingerIEP maintains lower density-ratio NMSE and downstream RMSE than KLIEP, uLSIF, and RuLSIF. NEDIEP provides more stable density-ratio estimates when contamination occurs in regions of low source density, whereas HellingerIEP performs better near the center. The two methods have similar downstream performance, with a slight advantage for HellingerIEP in this experiment.

\subsection{Localized Contamination under Model Misspecification}
\label{app:contamination_location_misspecified}

We next consider the misspecified regression design of Appendix~\ref{app:model_misspecification} with \(d=1\), where the optimal linear predictors differ between the source and target domains. We extend the range of contamination locations to include regions where the clean density ratio is small. Specifically, we generate \(n_S=n_T=300\) observations and an independent clean target test set of size \(3000\), and replace \(30\%\) of the unlabeled target covariates with draws from \(\mathcal N(z,0.001^2)\) for \(z\in\{0,1,\ldots,10\}\). Each configuration is repeated over 50 Monte Carlo replicates. In this design, the clean density ratio decreases from \(r(0)\approx1.82\) to \(r(4)\approx0.25\) and \(r(6)\approx0.02\).

\begin{figure}[!htbp]
    \centering
    \includegraphics[width=0.75\textwidth]{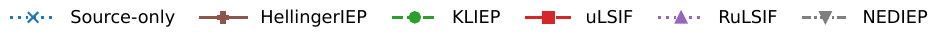}

    \vspace{0.3em}

    \begin{subfigure}{0.44\textwidth}
      \centering
      \includegraphics[width=\linewidth]{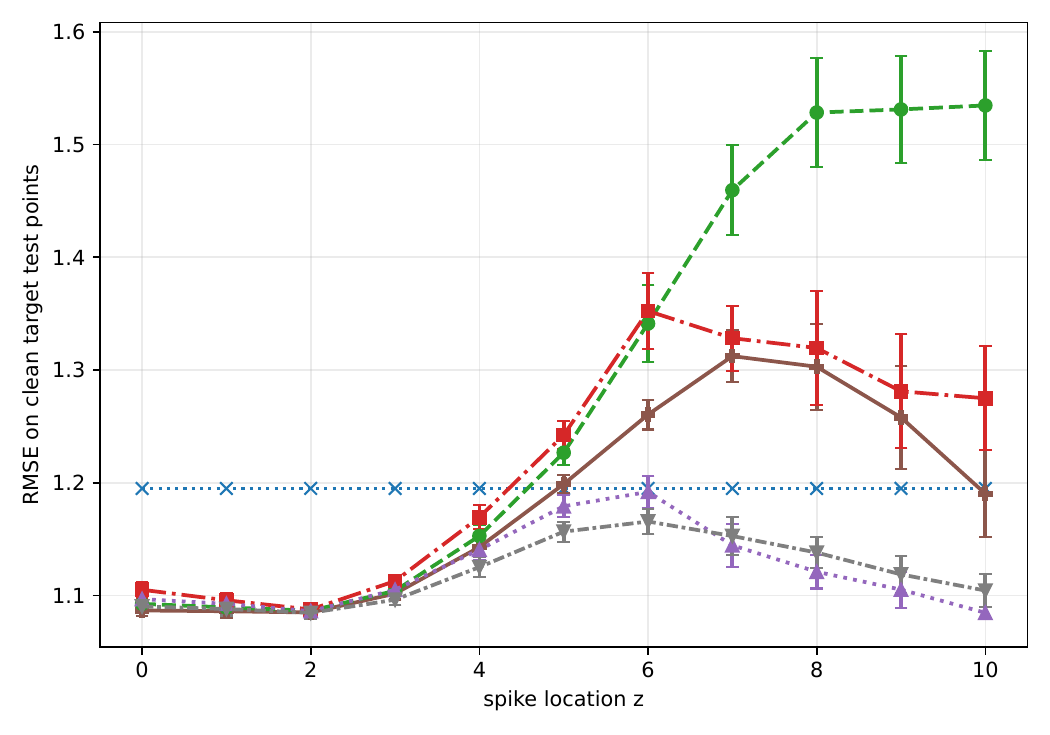}
      \caption{Downstream regression RMSE.}
    \end{subfigure}
    \hspace{0.5cm}
    \begin{subfigure}{0.44\textwidth}
      \centering
      \includegraphics[width=\linewidth]{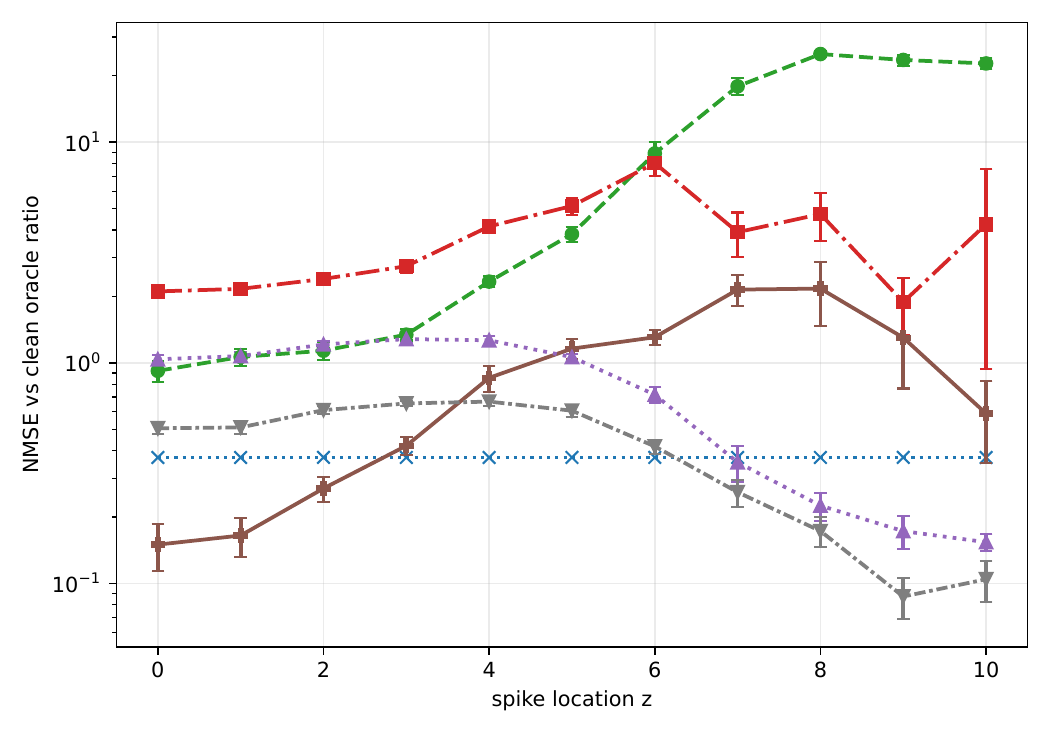}
      \caption{Density-ratio NMSE against the clean ratio.}
    \end{subfigure}

    \caption{Effect of target contamination location on downstream regression RMSE and density-ratio NMSE under model misspecification. We replace \(30\%\) of the target covariates with samples from \(\mathcal N(z,0.001^2)\) and vary \(z\) from \(0\) to \(10\). Points denote means and error bars denote standard errors over 50 Monte Carlo replicates (lower is better). The source-only NMSE is computed using uniform weights.}
    \label{fig:contam_loc_misspecified}
\end{figure}

Figure~\ref{fig:contam_loc_misspecified} reports density-ratio NMSE and downstream regression RMSE as the contamination location varies. When the contamination lies near the center of the target distribution (\(z\le2\)), HellingerIEP attains the lowest density-ratio NMSE and the lowest or near-lowest downstream RMSE. This advantage diminishes as the contamination moves into regions where the clean ratio is small. For \(z\gtrsim4\), NEDIEP and RuLSIF achieve lower downstream RMSE than HellingerIEP, whose RMSE can exceed that of the source-only predictor. RuLSIF compares more favorably here than in Appendix~\ref{app:contamination_location_wellspecified} because the present design uses a misspecified prediction model and a wider range of contamination locations.

This pattern reflects how strongly each criterion penalizes a small fitted ratio at a target point. In HellingerIEP, the target-side term is \(1/g\), with \(w=g^2\). This term diverges as \(g\to0\), so it strongly penalizes small fitted ratios at observed target points. When all target points are genuine, this coverage property is what produces HellingerIEP's accurate ratio estimates near the center of the target distribution. The same property cannot distinguish genuine target points from contaminated ones, however. When the contamination lies where the clean ratio is small, HellingerIEP must still raise the fitted ratio there, and the only source points available for that are the few in the source tail. Their weights become inflated, and the downstream fit degrades. NEDIEP's target-side term instead has a bounded derivative as the fitted ratio tends to zero. NEDIEP can therefore assign a small ratio to an isolated target cluster at a bounded cost, which makes it less sensitive to contamination in low-ratio regions. That same tolerance makes its estimates less precise when the data are clean and dense. RuLSIF's bounded relative ratio gives it a comparable tolerance. Accuracy near the center and stability under tail contamination are therefore two consequences of the same design choice, not independent properties. This agrees with the fitted-ratio sensitivity experiment in Appendix~\ref{app:fitted_ratio_sensitivity}, where the sensitivity of HellingerIEP's fitted ratio grows rapidly as the contamination location moves into the tail, while that of NEDIEP remains bounded.

Even in these low-ratio regions, HellingerIEP performs better than KLIEP and uLSIF, while achieving lower density-ratio NMSE than both methods at every location considered. These results show that the relative stability of HellingerIEP depends on the contamination location. The results are also consistent with the fitted-ratio sensitivity experiment.

\subsection{Heavy-tailed Cauchy Contamination}
\label{app:cauchy_contamination}

The preceding experiments concentrate contamination near a single location. We now consider a heavy-tailed contamination distribution that can produce observations far from the main concentration of either domain. We use the misspecified regression design of Appendix~\ref{app:model_misspecification}, with \(d\in\{1,5,10\}\), \(n_S=n_T=300\), and an independent clean target test set of size \(3000\). For each contamination level \(\alpha\in\{0,0.1,\ldots,0.5\}\), an \(\alpha\)-fraction of the target covariate vectors is replaced by vectors with independent \(\mathrm{Cauchy}(0,1)\) coordinates. Each configuration is repeated over 50 Monte Carlo replicates. We also include Direct-HellingerIEP to examine whether the behavior of HellingerIEP persists under a direct parameterization of the density ratio.

\begin{figure}[!htbp]
    \centering
    \includegraphics[width=\textwidth]{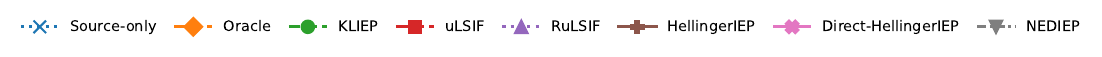}

    \vspace{0.3em}

    \begin{subfigure}{0.32\textwidth}
      \centering
      \includegraphics[width=\linewidth]{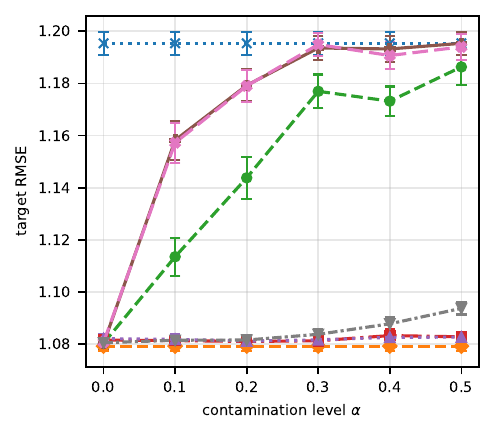}
      \caption{\(d=1\)}
    \end{subfigure}
    \hfill
    \begin{subfigure}{0.32\textwidth}
      \centering
      \includegraphics[width=\linewidth]{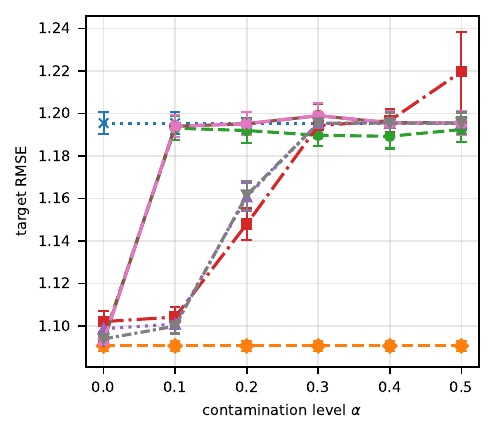}
      \caption{\(d=5\)}
    \end{subfigure}
    \hfill
    \begin{subfigure}{0.32\textwidth}
      \centering
      \includegraphics[width=\linewidth]{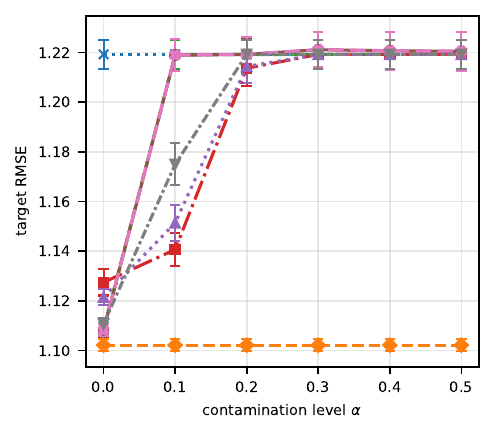}
      \caption{\(d=10\)}
    \end{subfigure}

    \caption{Downstream target regression RMSE under Cauchy contamination for \(d\in\{1,5,10\}\). Contaminated covariate vectors have independent \(\mathrm{Cauchy}(0,1)\) coordinates. Points denote means and error bars denote standard errors over 50 Monte Carlo replicates (lower is better).}
    \label{fig:cauchy}
\end{figure}

Figure~\ref{fig:cauchy} reports the downstream regression RMSE as the contamination level increases. In the clean setting, all methods achieve RMSE values close to those of the oracle-weighted predictor. Heavy-tailed contamination degrades all importance-weighting methods, and the degradation increases with dimension: for \(d\in\{5,10\}\), no method retains a clear improvement over source-only beyond contamination levels of approximately \(0.2\)--\(0.3\). This reflects an effective support mismatch: Cauchy draws can fall where the source density is negligible, so the density ratio at these observations cannot be estimated reliably from the source sample. HellingerIEP is the most sensitive to this mismatch, with its RMSE approaching the source-only level at the lowest contamination levels, while uLSIF, RuLSIF, and NEDIEP retain their benefit longest, remaining close to the oracle for \(d=1\) and improving on source-only at \(\alpha=0.1\) for \(d\in\{5,10\}\).

An explanation for the behavior of HellingerIEP is that the reciprocal target term in~\eqref{eq:hellinger_empirical_beta} is sensitive to isolated outliers. An isolated contaminated observation can have low kernel similarity to the selected centers, producing a small fitted value of \(g\) and a large contribution to this term. In these experiments, cross-validation selects very wide kernels, leading to nearly uniform importance weights. Direct-HellingerIEP exhibits similar behavior, suggesting that the loss of adaptation benefit is associated with the Hellinger criterion and is not removed by changing the parameterization.

These results identify heavy-tailed target contamination as a limitation of HellingerIEP. Its downstream performance remains close to that of the source-only predictor, but it loses the benefit of importance weighting. Together with the localized-contamination experiments, this shows that the stability of HellingerIEP depends on the contamination distribution and should not be interpreted as a uniform advantage over competing estimators. Improving its behavior for heavy-tailed target contamination is an interesting direction for future work.

\section{Genuine Target Subpopulation}
\label{app:genuine_subpopulation}

A large density ratio can arise from genuine changes in the target population as well as from contamination. This raises a natural question about the sensitivity comparison in Section~\ref{sec:theoretical}: does the attenuation of high-ratio target-score contributions limit the ability of HellingerIEP to adapt to a genuine target subpopulation? We examine this question in an uncontaminated mixture setting, where a component that is relatively uncommon in the source domain becomes more prevalent in the target domain.

The first covariate follows
\[
X_1^S\sim(1-\pi_S)\mathcal N(0,1)+\pi_S\mathcal N(3,1),
\qquad
X_1^T\sim(1-\pi_T)\mathcal N(0,1)+\pi_T\mathcal N(3,1),
\]
while the remaining coordinates are independent \(\mathcal N(0,1)\) in both domains. The \(\mathcal N(3,1)\) component represents the subpopulation whose prevalence increases in the target domain. We consider two configurations: a moderate shift with \((\pi_S,\pi_T)=(0.10,0.30)\) and \(n_S=n_T=300\), and a strong shift with \((\pi_S,\pi_T)=(0.05,0.35)\) and \(n_S=n_T=600\). The clean density ratio is bounded above by \(\pi_T/\pi_S\), giving bounds of \(3\) and \(7\), respectively. No contamination is introduced in either configuration.

We use the response model and misspecified linear predictor from Appendix~\ref{app:model_misspecification}, with \(d\in\{1,5,10\}\), an independent target test set of size \(3000\), and 100 Monte Carlo replicates. To assess both overall adaptation and performance within the subpopulation, we report the target RMSE over the full test set and separately over observations generated from the \(\mathcal N(3,1)\) component. We also report the mean normalized importance weight assigned to source observations from this component, with weights normalized to have mean one over the full source sample. We focus on regression because, in the corresponding classification experiment, even oracle weighting does not improve on the source-only classifier.

\begin{figure}[!htbp]
    \centering
    \includegraphics[width=0.85\textwidth]{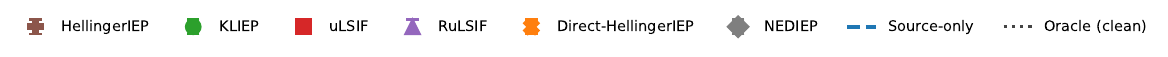}

    \vspace{0.3em}

    \begin{subfigure}{0.32\textwidth}
      \centering
      \includegraphics[width=\linewidth]{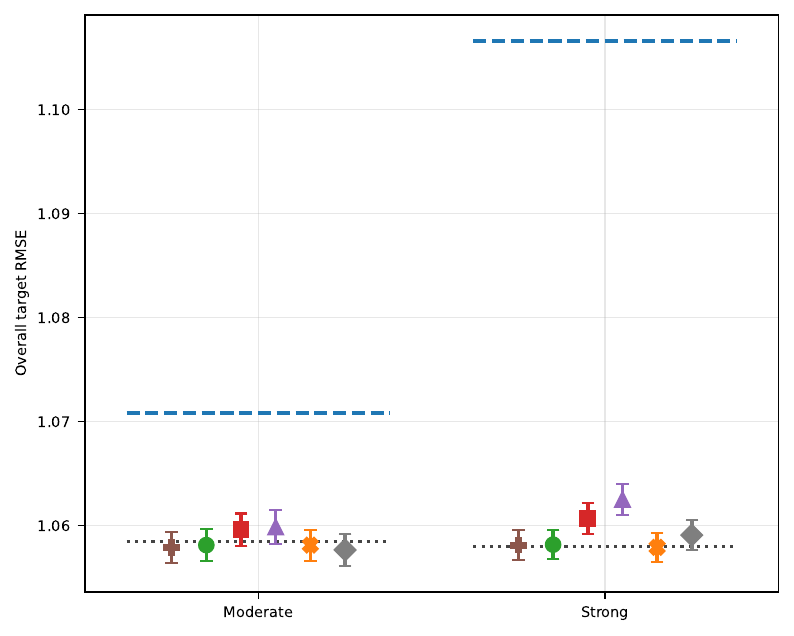}
      \caption{Overall RMSE, \(d=1\)}
    \end{subfigure}
    \hfill
    \begin{subfigure}{0.32\textwidth}
      \centering
      \includegraphics[width=\linewidth]{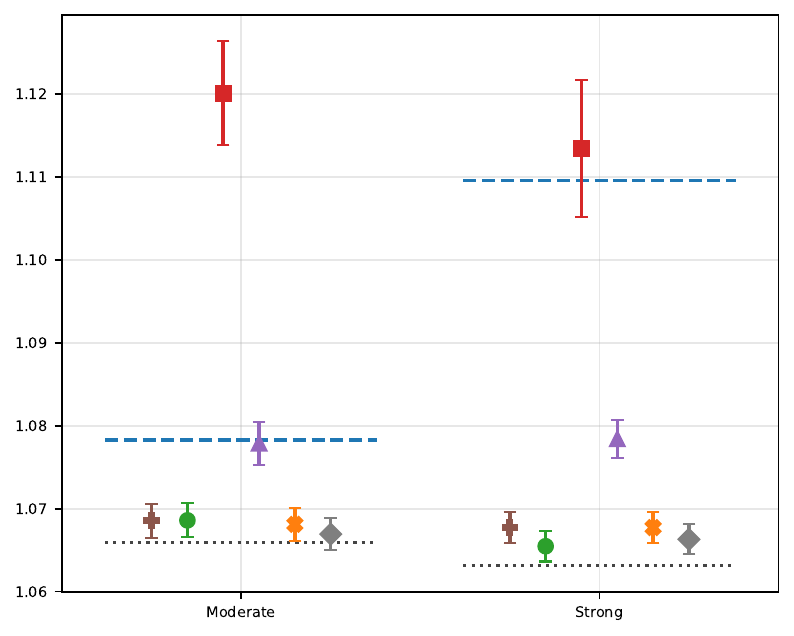}
      \caption{Overall RMSE, \(d=5\)}
    \end{subfigure}
    \hfill
    \begin{subfigure}{0.32\textwidth}
      \centering
      \includegraphics[width=\linewidth]{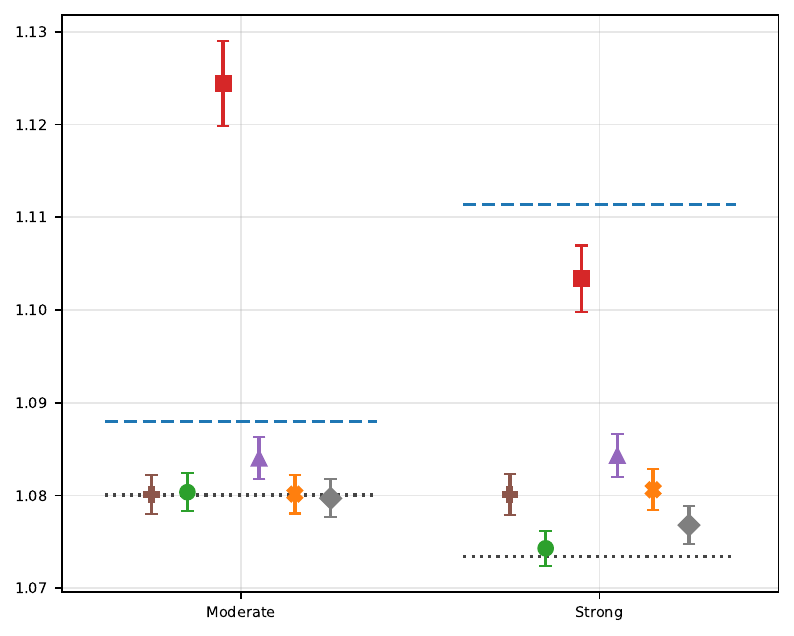}
      \caption{Overall RMSE, \(d=10\)}
    \end{subfigure}

    \vspace{0.5em}

    \begin{subfigure}{0.32\textwidth}
      \centering
      \includegraphics[width=\linewidth]{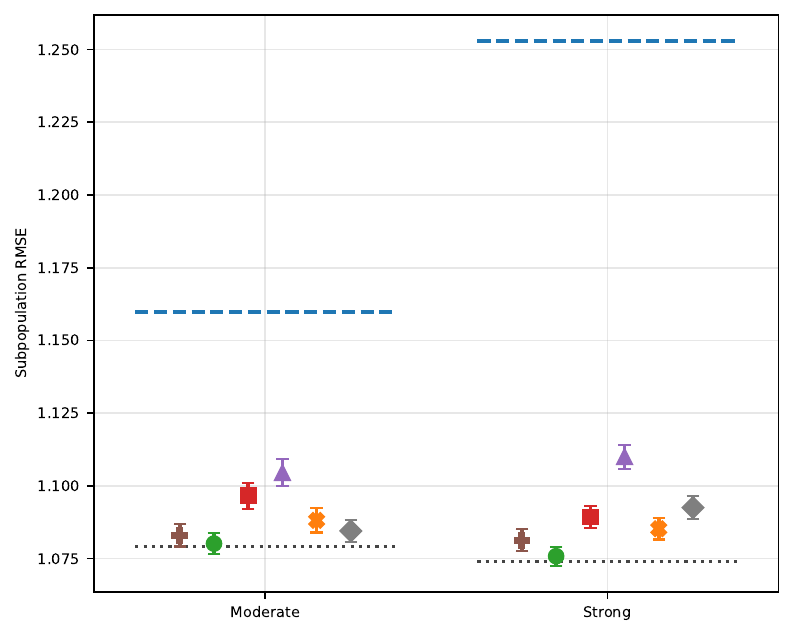}
      \caption{Subpopulation RMSE, \(d=1\)}
    \end{subfigure}
    \hfill
    \begin{subfigure}{0.32\textwidth}
      \centering
      \includegraphics[width=\linewidth]{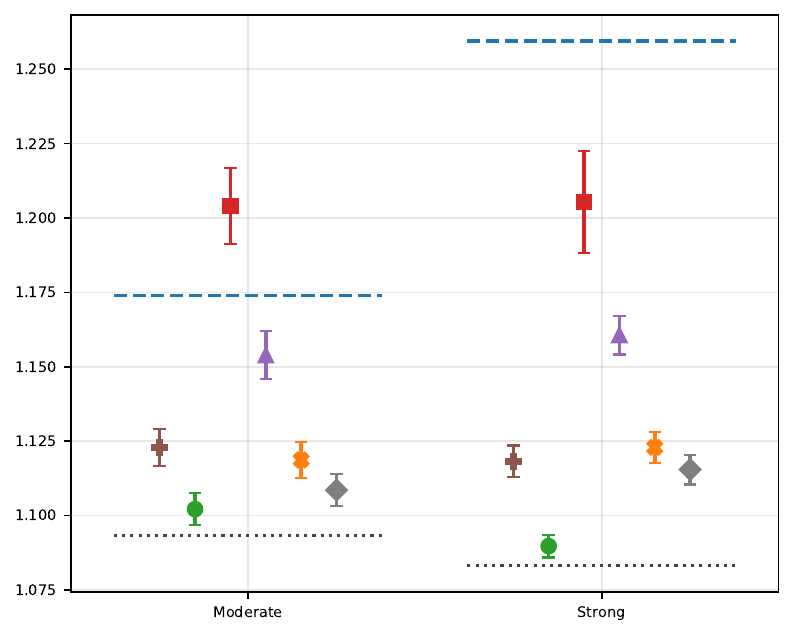}
      \caption{Subpopulation RMSE, \(d=5\)}
    \end{subfigure}
    \hfill
    \begin{subfigure}{0.32\textwidth}
      \centering
      \includegraphics[width=\linewidth]{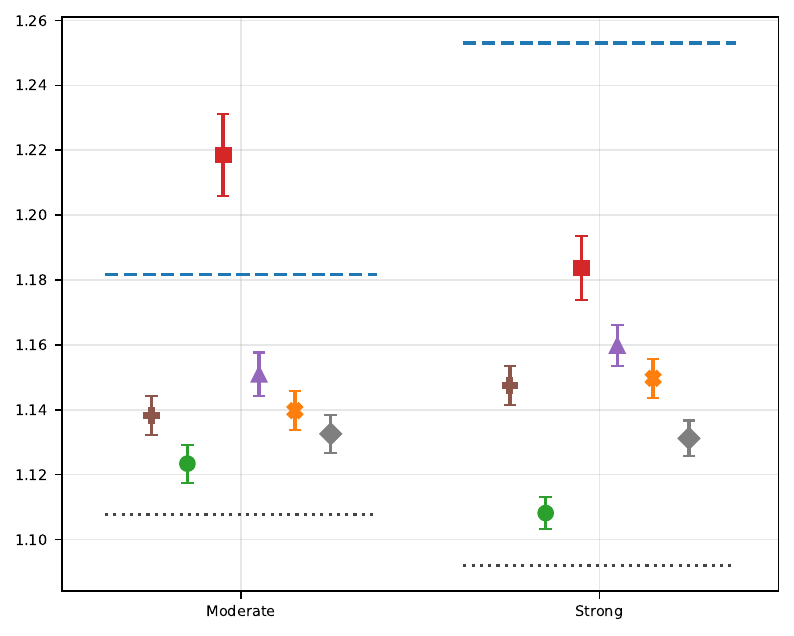}
      \caption{Subpopulation RMSE, \(d=10\)}
    \end{subfigure}

    \vspace{0.5em}

    \begin{subfigure}{0.32\textwidth}
      \centering
      \includegraphics[width=\linewidth]{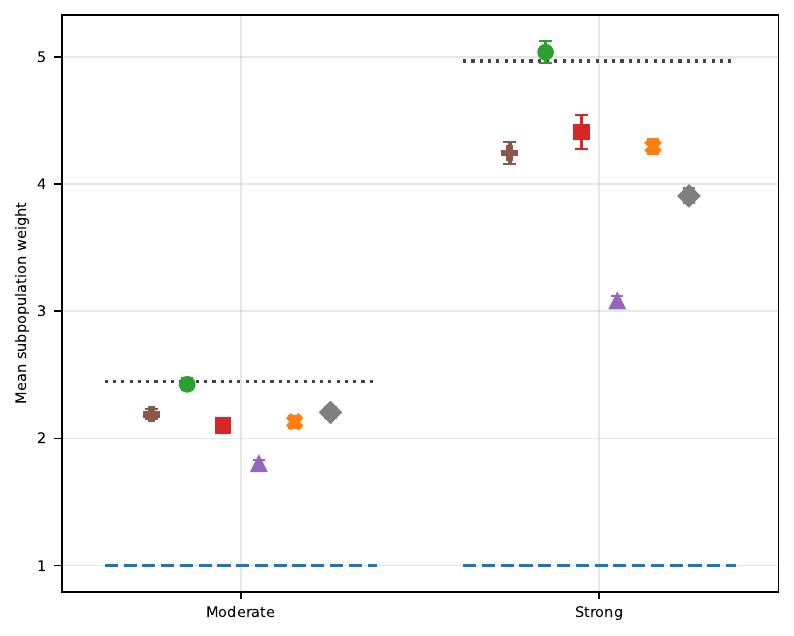}
      \caption{Subpopulation weight, \(d=1\)}
    \end{subfigure}
    \hfill
    \begin{subfigure}{0.32\textwidth}
      \centering
      \includegraphics[width=\linewidth]{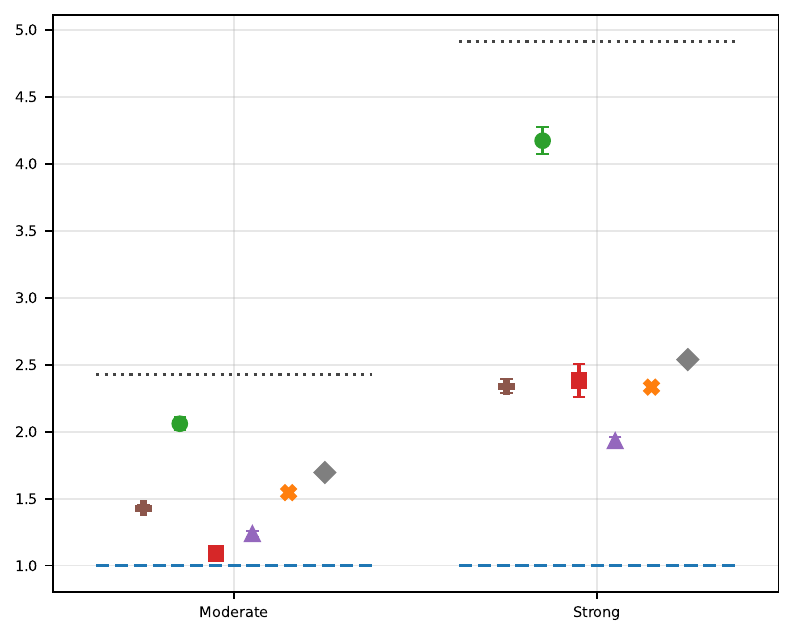}
      \caption{Subpopulation weight, \(d=5\)}
    \end{subfigure}
    \hfill
    \begin{subfigure}{0.32\textwidth}
      \centering
      \includegraphics[width=\linewidth]{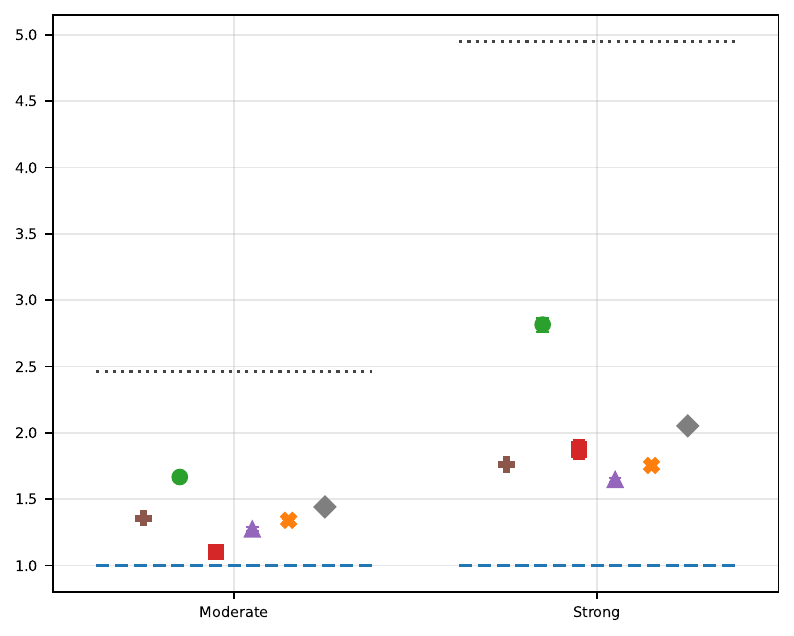}
      \caption{Subpopulation weight, \(d=10\)}
    \end{subfigure}

    \caption{Adaptation to a genuine target subpopulation without contamination, for \(d\in\{1,5,10\}\). The top row reports overall target RMSE, the middle row reports RMSE for target observations from the \(\mathcal N(3,1)\) component, and the bottom row reports the mean normalized weight assigned to source observations from that component. The horizontal axis distinguishes the moderate and strong shift configurations. Dashed and dotted segments indicate the source-only and oracle-weighted references, respectively. Points denote means and error bars denote standard errors over 100 Monte Carlo replicates.}
    \label{fig:genuine_subpopulation}
\end{figure}

Figure~\ref{fig:genuine_subpopulation} shows that HellingerIEP improves on the source-only predictor in every configuration considered. It reduces subpopulation RMSE by \(0.04\) to \(0.17\) (\(59\%\) to \(96\%\) of the reduction achieved by oracle weighting) and matches the oracle-weighted predictor when \(d=1\). HellingerIEP therefore adapts to a genuine increase in target probability mass, even though it attenuates high-ratio score contributions. The two observations are compatible. The local score calculation in Section~\ref{sec:theoretical} concerns the marginal contribution of a single added target observation, whereas a persistent target subpopulation changes the population criterion over an entire region and can raise the fitted ratio there substantially. Attenuating an individual point's score contribution is therefore not the same as clipping or bounding the fitted importance weight.

As the dimension increases, HellingerIEP assigns less weight to the subpopulation than oracle weighting. KLIEP assigns larger weights and achieves lower subpopulation RMSE for \(d=5\) and \(d=10\) (\(79\%\) to \(96\%\) of the oracle reduction, against \(59\%\) to \(80\%\) for HellingerIEP), while the two methods differ by at most \(0.006\) (\(0.5\%\)) in overall target RMSE. HellingerIEP outperforms RuLSIF in every configuration. These results reflect a stability--adaptation trade-off: HellingerIEP delivers most of the achievable gain on the genuine high-ratio subpopulation, with the remaining gap to oracle weighting widening in higher dimensions. This pattern is consistent with the local sensitivity analysis.

\section{Gas Sensor Array Drift Application}
\label{app:gas_sensor}

We evaluate the methods on a real-life domain-adaptation problem without injected contamination. The Gas Sensor Array Drift dataset \citep{vergara2012chemical,rodriguez2014calibration} contains 13{,}910 measurements of six gases from 16 metal-oxide sensors (128 features), recorded in 10 batches over 36 months, during which sensor drift shifts the feature distribution.

Because the observations are high dimensional, we estimate the density ratio on a lower-dimensional representation of the covariates. RBF-based density-ratio estimation becomes difficult as the dimension grows, since a finite set of centers may cover the relevant space poorly; this limitation affects KLIEP, uLSIF, and RuLSIF in the same way. The Hellinger criterion itself is not tied to the RBF expansion: the kernel features could be replaced by a representation suited to high-dimensional inputs, which we leave to future work. The following remark records what HellingerIEP then targets and when nothing is lost for prediction.

\begin{remark}[Dimension reduction]
\label{rem:dimension_reduction}
Let \(Z=\Pi(X)\) for a measurable map \(\Pi:\mathcal X\to\mathcal Z\), and let \(P_S^\Pi\) and \(P_T^\Pi\) denote the distributions of \(Z\) in the source and target domains. If \(P_T^X\ll P_S^X\), then \(P_T^\Pi\ll P_S^\Pi\), and the reduced-space density ratio \(r_\Pi=\d P_T^\Pi/\d P_S^\Pi\) satisfies
\[
r_\Pi(\Pi(X))=\mathbb E_{P_S}\!\left[r(X)\mid\Pi(X)\right]
\qquad P_S^X\text{-almost surely},
\]
since \(\mathbb E_{P_T}[f(Z)]=\mathbb E_{P_S}[r(X)f(\Pi(X))]\) for every bounded measurable \(f\). Applied to the reduced observations, HellingerIEP therefore has population target \(r_\Pi\), and the results of Section~\ref{sec:theoretical} apply on \(\mathcal Z\) whenever \(\Pi\) is fixed or constructed from an independent sample. Two cases deserve mention. If \(r(X)\) is measurable with respect to \(\Pi(X)\), then \(r_\Pi(\Pi(X))=r(X)\) almost surely and no density-ratio information is lost. If instead \(P(Y\mid X)=P(Y\mid\Pi(X))\) and the predictor depends on \(X\) only through \(\Pi(X)\), then
\[
R_T(h)=\mathbb E_{P_S}\!\left[r_\Pi(\Pi(X))\,\ell\{h(\Pi(X)),Y\}\right],
\]
so the importance-weighted target-risk identity is preserved exactly even when \(r_\Pi\neq r\). Outside these two cases, dimension reduction adds a representation error to the decomposition in~\eqref{eq:target_risk_decomposition}. In the application below, \(\Pi\) is a PCA projection fitted on the source training sample, so the representation is data dependent and the remark identifies the population target, not a finite-sample guarantee.
\end{remark}

\paragraph{Setup.}
We consider the nine adjacent-batch transfers \(k\to k+1\), \(k=1,\ldots,9\), using labeled batch \(k\) as the source and batch \(k+1\) as the target. Target covariates are used for adaptation and target labels only for evaluation. The raw sensor readings contain a small number of extreme values, which would otherwise distort the standardization, the PCA projection, and the bandwidth search grid shared by all methods. We therefore remove isolated observations from the training samples using the distance-based outlier criterion of \citet{ramaswamy2000efficient}, flagging points whose distance to their fifth nearest neighbor exceeds three times the 99th percentile of these distances. This label-free step is applied identically to all methods, removes fewer than \(0.3\%\) of the training observations, and is never applied to the evaluation sample. Features are then standardized and reduced by PCA. Both the standardization and the projection are fitted on the outlier-screened source batch and applied unchanged to the target batch, retaining \(99\%\) of the source variance (between 8 and 19 components across the nine transfers and 10 seeds). Each method selects its hyperparameters by its own cross-validation criterion, and the estimated weights are used in a weighted multinomial logistic regression. Target labels are used only for evaluation. We report the gain in target balanced accuracy over the source-only classifier across 10 random seeds.

\begin{figure}[!htbp]
    \centering
    \includegraphics[width=\textwidth]{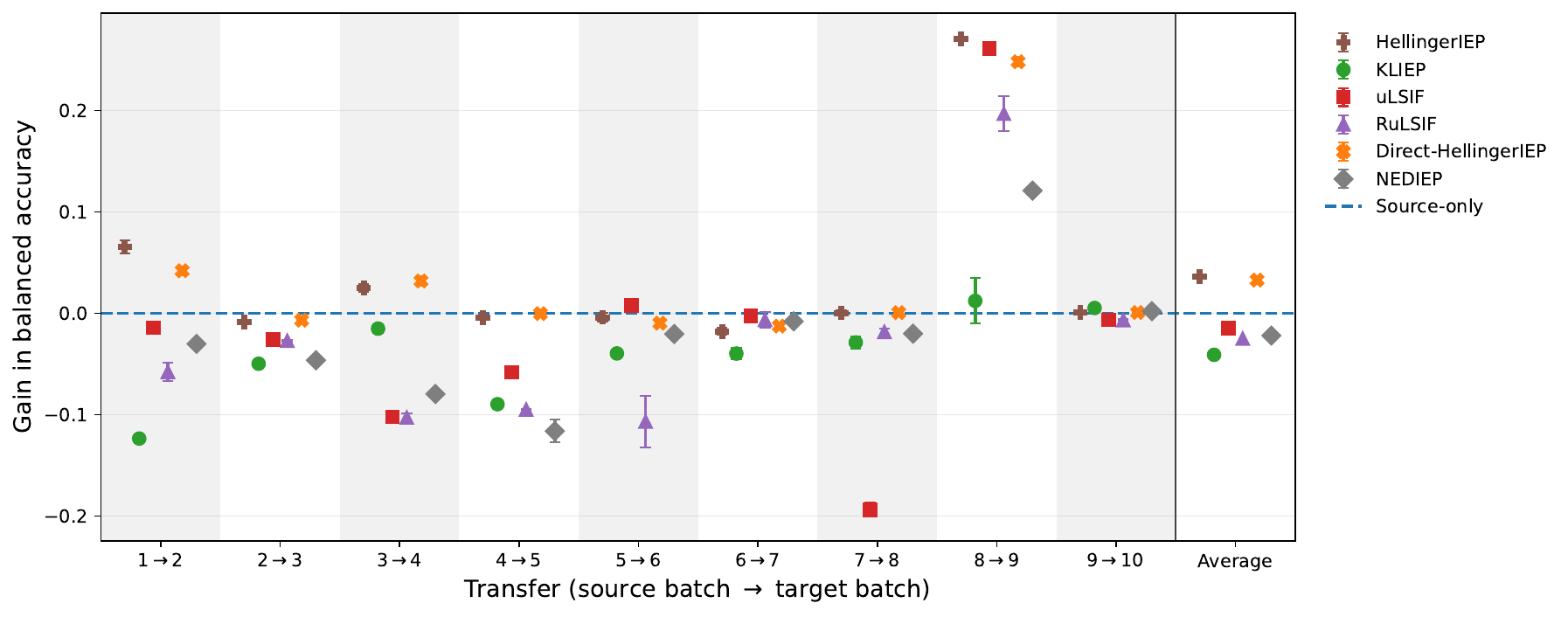}
    \caption{Gain in target balanced accuracy over the source-only classifier for the adjacent-batch transfers of the six-class Gas Sensor Array Drift task. The rightmost column reports the average over transfers. Points denote means and error bars denote standard errors over 10 random seeds.}
    \label{fig:gas_sensor}
\end{figure}

\paragraph{Results.}
Figure~\ref{fig:gas_sensor} shows that importance weighting provides limited and inconsistent benefit in this application. HellingerIEP attains the largest average gain over the source-only classifier (\(3.6\) percentage points), but this average is driven mainly by the \(8\to9\) transfer. Its largest loss on any transfer is below \(2\) points, whereas KLIEP, uLSIF, RuLSIF, and NEDIEP each reduce balanced accuracy by more than \(10\) points on at least one transfer. Direct-HellingerIEP is also comparatively stable. One likely reason for the limited gains is that sensor drift can alter the sensor response to a given gas, so the conditional distribution \(P(Y\mid X)\) may itself change across batches and the covariate-shift assumption need not hold. In this case, no reweighting of the source sample can fully correct the shift, and we therefore present the experiment as a natural-shift stress test. Within these limits, the results suggest that HellingerIEP is less likely than the competing estimators to degrade the source-only classifier under real sensor drift.
\end{document}